\documentclass{article}

\usepackage{iclr2027_conference,times}

\usepackage[utf8]{inputenc}
\usepackage[T1]{fontenc}
\usepackage[hidelinks]{hyperref}
\usepackage{url}
\usepackage{booktabs}
\usepackage{nicefrac}
\usepackage{microtype}
\usepackage[table]{xcolor}
\usepackage{multirow}
\usepackage{arydshln}
\usepackage{adjustbox}
\usepackage{array}
\usepackage{float}
\usepackage{wrapfig}
\usepackage{amsmath}
\usepackage{amssymb}
\usepackage{amsfonts}
\usepackage{caption}
\usepackage{enumitem}
\usepackage{subcaption}
\usepackage{tcolorbox}
\tcbuselibrary{skins,breakable}

\definecolor{svink}{HTML}{162F43}
\definecolor{tabInk}{HTML}{1B3245}
\definecolor{tabBlue}{HTML}{18577F}
\definecolor{tabPurple}{HTML}{514490}
\definecolor{tabGreen}{HTML}{006354}
\definecolor{tabOchre}{HTML}{91410F}
\definecolor{svmuted}{HTML}{516779}
\definecolor{svgray}{HTML}{F4F7F9}
\definecolor{svstripe}{HTML}{E9EFF3}
\definecolor{svsoftblue}{HTML}{E5F0F9}
\definecolor{svsoftgreen}{HTML}{DAF1EB}
\definecolor{svpeach}{HTML}{FFF1E4}
\definecolor{svbrightPeach}{HTML}{FBE5D1}
\definecolor{svmint}{HTML}{EEF9F5}
\definecolor{svsea}{HTML}{D4EFE6}
\definecolor{svrule}{HTML}{C5D3DB}
\newcommand{\svrunner}[1]{\leavevmode\hbox{\rlap{\raisebox{-1.35pt}[0pt][0pt]{\rule{\svwidthofnum}{.53pt}}}#1}}
\newlength{\svwidthofnum}
\newcommand{\svsecond}[1]{\settowidth{\svwidthofnum}{#1}\svrunner{#1}}
\newcommand{\svbest}[1]{\textbf{#1}}

\newcommand{\svcb}[3]{\multicolumn{2}{c}{\cellcolor{#1}\color{#2}\bfseries #3}}
\newcommand{\svsubrow}[3]{\multicolumn{12}{l}{\cellcolor{#1}\color{#2}\rule[-2.4pt]{0pt}{11pt}\textbf{\textit{#3}}}\\}

\colorlet{tabGray}{svgray}
\colorlet{tabSlate}{svstripe}
\colorlet{tabPeach}{svpeach}
\colorlet{tabSky}{svsoftblue}
\colorlet{tabSea}{svsoftgreen}
\newcommand{\svheader}[1]{\textcolor{svink}{\textbf{#1}}}
\newcommand{\svtotal}[1]{\cellcolor{svink}\textcolor{white}{\textbf{#1}}}
\newcommand{\svlabel}[2]{\textcolor{#1}{#2}}
\newcommand{\svtable}{\color{svink}\arrayrulecolor{svink}\setlength{\aboverulesep}{0pt}\setlength{\belowrulesep}{0pt}\setlength{\heavyrulewidth}{.58pt}\setlength{\lightrulewidth}{.28pt}}

\DeclareRobustCommand{\starvlwordmark}{\texorpdfstring{%
  \leavevmode\rlap{\pdfliteral page {BT 3 Tr ET}\normalfont\bfseries\resizebox{3.804em}{!}{STaR-VL}\pdfliteral page {BT 0 Tr ET}}%
  \raisebox{-.025em}[.79em][.025em]{\includegraphics[height=.745em]{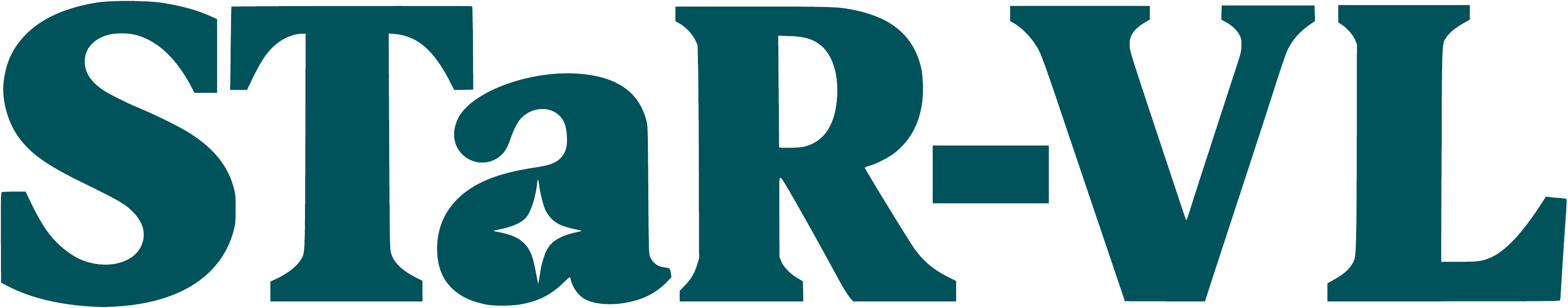}}}{STaR-VL}}
\title{\starvlwordmark: Capability-Aligned Reinforcement Learning for Visual-Temporal Memory}

\iclrfinalcopy
\author{Chih-Ting Liao$^{1}$\quad Zhikai Pan$^{1}$\quad Qinglong Zheng$^{2}$\quad Xin Cao$^{1}$\\[3pt]
\normalfont $^{1}$University of New South Wales, Australia\\
\normalfont $^{2}$University of Illinois at Urbana-Champaign, United States}
\hypersetup{pdftitle={STaR-VL: Capability-Aligned Reinforcement Learning for Visual-Temporal Memory},pdfauthor={Chih-Ting Liao, Zhikai Pan, Qinglong Zheng, Xin Cao}}

\begin{document}

\raggedbottom

\maketitle

\begin{abstract}
Vision-language models can recognize objects in individual images yet struggle to tell which objects have appeared or disappeared since an earlier observation. We introduce \textbf{STaR-VL}, a three-stage approach to visual-temporal memory that keeps the vision-language backbone frozen. Using low-rank adaptation (LoRA), we train separate adapters for single-frame perception, recurrent memory updates from symbolic observations, and reasoning over image sequences. Each stage combines supervised fine-tuning with reinforcement learning using a reward tailored to that stage. On SpaMEM, a benchmark of changing indoor scenes, STaR-VL outperforms joint rank-48 LoRA on all 13 backbones tested (2B--32B) when both methods train on the same houses. On Qwen2.5-VL-3B, the visual-history score (V-score) rises from $40.80$ to $47.60$. Detecting object additions and removals accounts for most of this gain, and the advantage on both tasks persists on two additional sets of held-out houses. At 32B, STaR-VL gains $7.4$ points over joint LoRA with visual histories and $4.7$ with symbolic histories. Beyond SpaMEM, the 3B and 7B models improve over their unadapted backbones on three of four benchmarks, with gains of $12.9$ and $13.1$ points on VSI-Bench, respectively.
\end{abstract}

\section{Introduction}
\label{sec:intro}
Visual-temporal memory requires a model to retain what it observed, update that representation as a scene changes, and retrieve relevant evidence for a later query. Accurate recognition in a single image provides only part of this capability. An object may disappear from view without leaving the scene, a relation may change between observations, and a cumulative query may require evidence distributed across several steps. These demands arise in embodied question answering (EQA) and video understanding, where an answer depends on the observation history rather than the final frame alone.

Our evaluation on SpaMEM~\citep{liao2026spamem} compares per-frame perception, visual-history reasoning, and symbolic-history reasoning. General-purpose vision-language models (VLMs) spanning several model families exhibit substantial differences across these input regimes. For example, Qwen3-VL-235B~\citep{qwen3vl2025} reaches $60.7$ with symbolic histories but $24.4$ with visual histories. Such comparisons identify a practical gap between information available in a scene and information a model can use from visual observations. We refer to this operational difference as the \emph{visual--symbolic performance gap}. To understand this gap, we vary how much visual history the model sees and compare explicit scene states with memory generated from images.

\begin{figure}[!t]
\centering
\includegraphics[width=\linewidth]{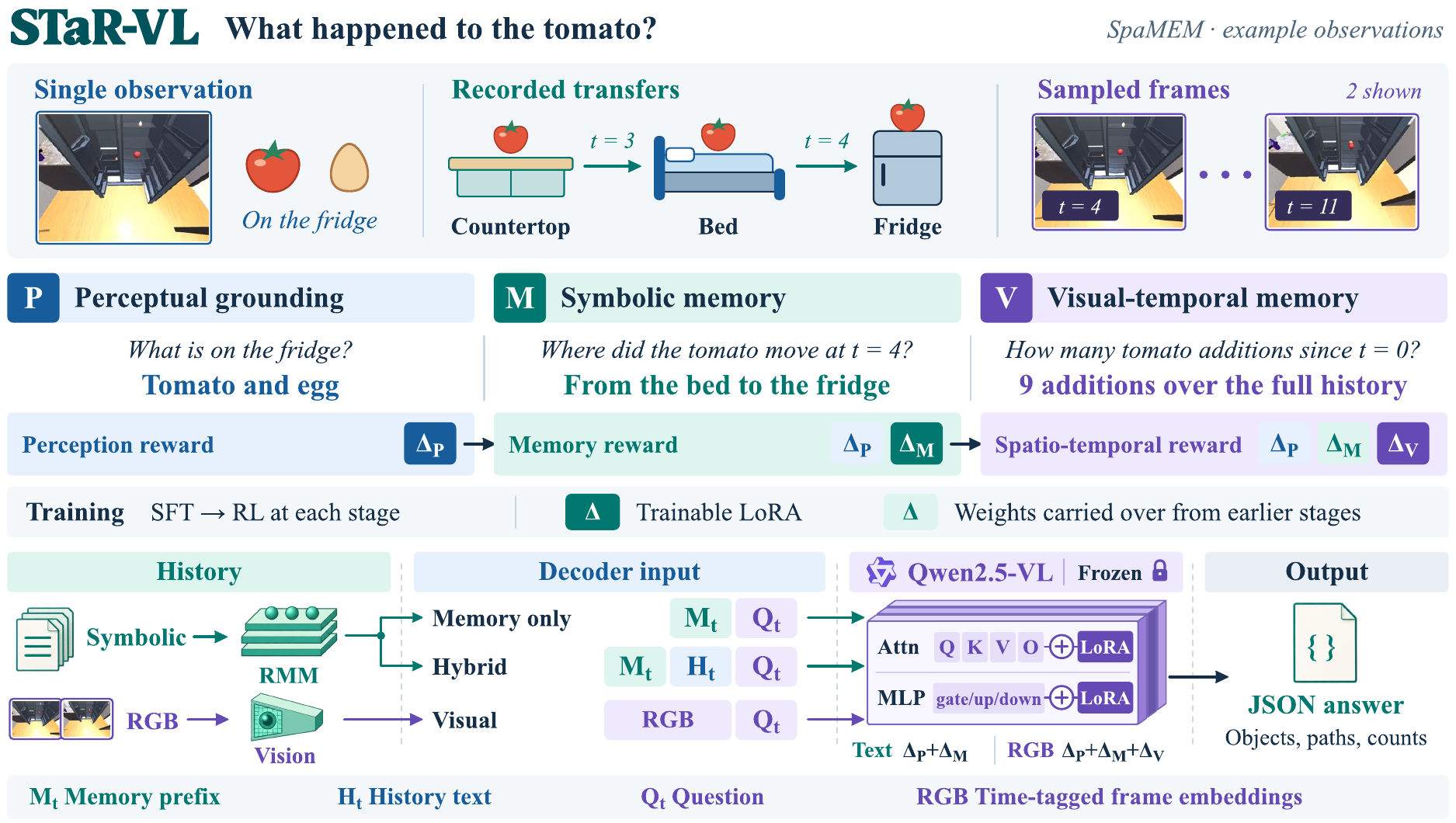}
\caption{\textbf{STaR-VL overview.} The example questions illustrate three tasks: recognizing objects in one frame, recovering a transfer between states, and counting changes over the full history (two frames shown). Each stage trains a new adapter with SFT followed by RL. Symbolic inference uses P and M; visual inference uses all three adapters.}
\label{fig:starvl}
\end{figure}

We propose \textbf{STaR-VL}, a post-training framework that keeps the vision-language backbone frozen (Figure~\ref{fig:starvl}). It learns three low-rank adaptation (LoRA) modules: perception (P), symbolic memory (M), and visual adaptation (V). The perception adapter establishes per-frame grounding; the memory adapter learns to summarize symbolic histories through a recurrent memory module (RMM); and the visual adapter transfers these skills to sequences of images. Each stage combines supervised fine-tuning (SFT) with reinforcement learning (RL) under a reward matched to its output capabilities.

On Qwen2.5-VL-3B, STaR-VL raises the visual-history score (V-score) from 21.85 to 47.60. How much of this gain comes from training on SpaMEM?

We compare complete training methods on the same backbone and training houses. Joint LoRA at rank 48 (Joint r48) scores 40.80 and adapted ReMEmbR~\citep{anwar2024remembr} with memory and frames scores 38.90. STaR-VL gains 6.80 and 8.70 points, respectively. Against Joint r48, the largest gains come from detecting additions and removals; Joint r48 scores higher on relational recall.

We test twelve 2B--10B backbones on five houses and eleven of them on two more sets of five. STaR-VL exceeds Joint r48 with both visual and symbolic histories on all eleven backbones across all three sets. At 32B, the gains on the first set are 7.4 visual and 4.7 symbolic points.

In a separate control with a shared adapter design and matched update budgets, staging improves V-score by 5.80 points across three seeds. Beyond SpaMEM, both the 3B and 7B models improve over their unadapted backbones on three of four benchmarks, most notably VSI-Bench.

\section{Related Work}
\label{sec:related_works}

\textbf{Embodied memory.} Embodied question answering~\citep{das2018embodiedqa,yu2019multitargeteqa,majumdar2024openeqa} requires gathering evidence under varied exploration and sensing conditions~\citep{cheng2024efficienteqa,wu2024noisyeqa,jiang2025destination,zhao2025cityeqa,park2025darkeqa,zhang2026fasteqa}. In changing scenes, agents must also track intermediate states~\citep{sarch2022tidee,yadav2025findingdory,liao2026spamem}. World models and memory systems represent or retrieve past observations~\citep{xiang2023lmwm,xiang2024pandora,anwar2024remembr,zhai2025memoryeqa,hu20253dllmmem,wang2025enact,dong2025uniwm,wang2026lmee,dorbala2026memctrl}. For example, Embodied VideoAgent~\citep{fan2025embodiedvideoagent} retrieves external memories without training. We ask how to train a model to use the evidence it retains: first to update a recurrent state from symbolic observations, then to recognize the same changes in images.

\textbf{Multimodal reinforcement learning.} Policy optimization with verifiable rewards~\citep{schulman2017ppo,deepseek2025r1,shao2024deepseekmath} extends to visual reasoning~\citep{huang2025visionr1,zhang2025r1vl} and embodied tasks~\citep{zhai2024decisionagentsrl,zhao2025embodiedr,kim2025robotr1,song2025maniplvmr1,ye2025vlar1}. Building on curriculum learning~\citep{bengio2009curriculum,chen2025era,wang2026vlathinker,lin2026panoenv,zhou2026egotoworld}, we match the reward to the output type and its baseline to the training stage. Appendix~\ref{app:related_works} discusses related approaches.

\section[STaR-VL]{\starvlwordmark}
\label{sec:method}

We train three LoRA adapters on the language model's attention and feed-forward projections (Figure~\ref{fig:starvl}). They learn to ground objects in single frames ($\Delta_{\mathrm P}$), update memory from symbolic states ($\Delta_{\mathrm M}$) and reason over RGB image sequences ($\Delta_{\mathrm V}$). Each stage inherits earlier weights and uses a reference policy to limit drift~\citep{laitinen2026mechanistic,kirkpatrick2017overcoming}.

\subsection{Capability-Aligned Rewards}
\label{sec:reward}

The scoring rule depends on the target type (Appendix~\ref{app:reward}). We use set F1 (the harmonic mean of precision and recall) for lists and dictionary targets, intersection over union (IoU) for grounding, one minus normalized edit distance (NED) for trajectories, exact match for counts and one minus relative error, floored at zero, for depth. Stages M and V share target structures and scoring rules.

Stages M and V score two kinds of dictionaries. For relational recall the predicted keys name object types; for the eight-field question-answer dictionary (QA-dict) the task reward is $\mathrm{F1}(I(\hat y),I(y^\star))$, where $I$ is the normalized set of object types in \texttt{all\_objects\_since\_time\_0}. The QA-dict route adds no format bonus. Full-answer SFT supervises the temporal fields, which are evaluated separately.

\begin{table}[H]\centering
\begin{minipage}[t]{.51\linewidth}\vspace{0pt}\centering
\captionsetup{font=small,skip=3pt}\caption{\textbf{Training stages.} Each stage uses SFT, then RL with a stage-specific baseline.}\label{tab:stageplan}
\scriptsize\setlength{\tabcolsep}{4pt}
\begin{adjustbox}{max width=\linewidth}{\svtable\renewcommand{\arraystretch}{1.14}\begin{tabular}{lll}\hline
\rowcolor{svstripe}\svheader{Stage} & \svheader{Supervision} & \svtotal{Baseline}\\
\arrayrulecolor{svrule}\hline
\rowcolor{white}\svlabel{tabBlue}{P} & Frame perception & \cellcolor{svsoftblue}Group-relative\\
\rowcolor{tabGray}\svlabel{tabGreen}{M} & Symbolic memory & \cellcolor{svstripe}Fixed, clipped\\
\rowcolor{white}\svlabel{tabPurple}{V} & Visual history & \cellcolor{svsoftblue}Per-task EMA\\
\arrayrulecolor{svink}\hline\end{tabular}}\end{adjustbox}
\end{minipage}\hfill\begin{minipage}[t]{.47\linewidth}\vspace{0pt}\centering
\captionsetup{font=small,skip=3pt}\caption{\textbf{QA-dict reward.} All eight keys are retained. M and V use inventory F1.}\label{tab:qadiag_main}
\scriptsize\setlength{\tabcolsep}{4pt}
\begin{adjustbox}{max width=\linewidth}{\svtable\renewcommand{\arraystretch}{1.14}\begin{tabular}{lrr}\hline
\rowcolor{svstripe}\svheader{Answer values} & \svheader{Key F1} & \svtotal{Inventory F1} \\
\arrayrulecolor{svrule}\hline
\rowcolor{white}\svlabel{svink}{All correct} & 1 & \cellcolor{svsoftblue}1 \\
\rowcolor{tabGray}\svlabel{svink}{All corrupted (no overlap)} & 1 & \cellcolor{svstripe}0 \\
\rowcolor{svmint}\svlabel{tabGreen}{Only inventory correct} & 1 & \cellcolor{svsea}1 \\
\arrayrulecolor{svink}\hline\end{tabular}}\end{adjustbox}
\end{minipage}
\end{table}

Table~\ref{tab:qadiag_main} shows that a correct inventory earns full reward even with an incorrect migration path and incorrect temporal endpoints. Appendix~\ref{app:rewardtest} gives the example and partial-overlap cases.

\subsection{Per-Adapter RL Objectives}
\label{sec:framework}

After SFT, Stage P uses group relative policy optimization (GRPO): answers to the same prompt provide a local reward baseline. We adapt the advantage estimator for longer histories (Table~\ref{tab:stageplan}; Appendix~\ref{app:advantage_ref}). In M, a fixed baseline of 0.5 makes the advantage independent of the recent task mix; clipping limits the penalty for early failures. In V, a separate exponential moving average (EMA) for each task tracks its typical reward as performance changes.

For each generated token, let $d_t$ denote its log probability under the reference policy minus its log probability under the current policy. Stage P estimates the Kullback--Leibler (KL) penalty as $\mathbb{E}[\exp(d_t)-d_t-1]$; M and V use a squared log-probability surrogate. Both vanish when $\pi_\theta=\pi_{\mathrm{ref}}$.

\begin{figure}[!t]
\centering
\includegraphics[width=\linewidth]{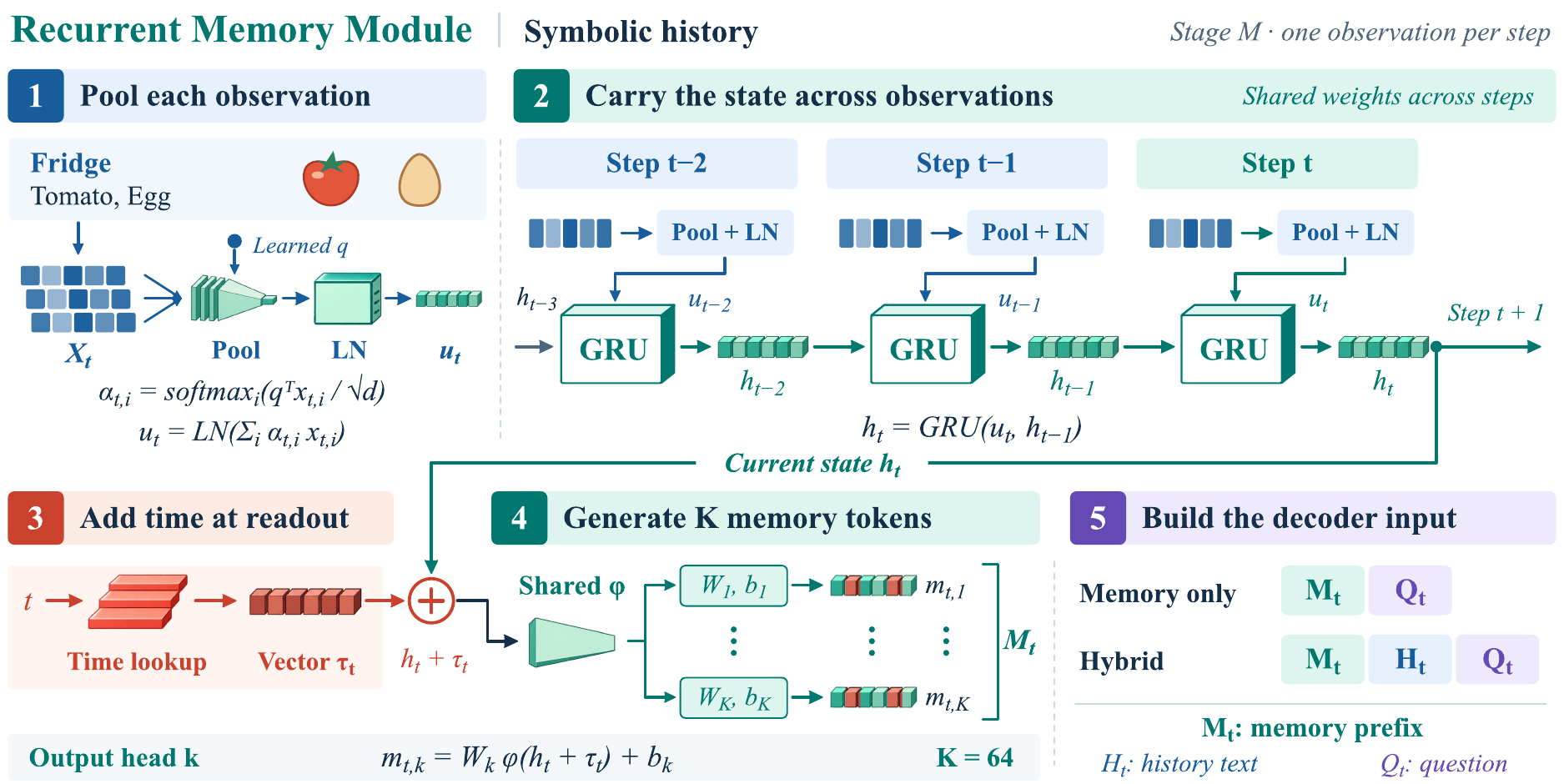}
\caption{\textbf{Recurrent memory module (RMM).} A learned query pools the tokens of each observation. Only the recurrent state $h_t$ passes to the next step. The readout adds the time embedding $\tau_t$ before projecting the state into $K$ memory tokens. The decoder receives these tokens and the question, with optional history text in hybrid mode.}
\label{fig:rmm}
\end{figure}

\phantomsection\label{sec:perceptual_grounding}
\noindent\textbf{$\Delta_{\mathrm{P}}$: Perceptual Grounding.}\quad
Stage P covers object recognition (SOR), visual grounding (VGL), depth prediction error (DPE), category count (CC), instance count (IC), and relative spatial relation (RSR). We first teach structured outputs with SFT on SOR, VGL and DPE, then apply GRPO to all six tasks, including those with sparse feedback~\citep{lin2026panoenv}. For GRPO, we sample $G$ predictions per prompt, compute $\mathcal{R}^{(\mathrm{P})}$, and normalize them into group-relative advantages $A_k$:
\begin{equation}
\mathcal{L}_{\mathrm{RL}}^{(\mathrm{P})} = -\frac{1}{G}\sum_{k=1}^{G} A_k \log \pi_{\theta}(\hat{y}^{(k)} \mid x, q) + \lambda_{\mathrm{ref}} \mathcal{R}_{\mathrm{ref}}^{(\mathrm{P})},
\label{eq:p_rl}
\end{equation}
where $x$ is the image, $q$ is the question and $\hat y^{(k)}$ is the $k$th sampled answer. The first term gives more weight to answers that outperform others in the same group. The second, weighted by $\lambda_{\mathrm{ref}}$, limits policy drift during RL fine-tuning~\citep{kotha2024understanding}.

\newpage

\phantomsection\label{sec:text_memory}
\noindent\textbf{$\Delta_{\mathrm{M}}$: Symbolic Temporal Memory.}\quad
Symbolic observations name receptacles and their contents. This lets the model learn to compress and retrieve changes before it must infer them from images. The RMM $M_\phi$ maps $o_{\le t}$ to $K$ tokens $M_t\in\mathbb{R}^{K\times d}$~\citep{chen2024spatialvlm,liu2025vlm2}. We use $K=64$ in the cascade and $K=4$ with one persistent rank-16 adapter in the schedule control (Appendix~\ref{app:followprotocol}). One learned query pools each observation. We apply layer normalization (LN) to this summary before combining it with the previous state in a gated recurrent unit (GRU).

Let $x_{t,i}\in\mathbb{R}^d$ be the embedding of token $i$ at step $t$ and $q$ a learned pooling query of dimension $d$. With softmax over the observation tokens $i$,
\[
\alpha_{t,i}=\mathrm{softmax}_{i}(q^\top x_{t,i}/\sqrt d),\quad
u_t=\mathrm{LN}\!\left(\sum_i\alpha_{t,i}x_{t,i}\right),\quad h_t=\mathrm{GRU}(u_t,h_{t-1}).
\]
Only $h_t$ passes to the next observation. For readout, each output head maps the same time-conditioned state to one embedding: $m_{t,k}=W_k\phi(h_t+\tau_t)+b_k$, $1\leq k\leq K$. Here $\tau_t$ is a learned time embedding, $\phi$ a shared nonlinear map, and $W_k,b_k$ the weights and bias for slot $k$. The $K$ rows form a prefix $M_t$: the decoder sees $[M_t;Q_t]$ in memory-only mode or $[M_t;H_t;Q_t]$ in hybrid mode, with question embeddings $Q_t$ and explicit history text $H_t$. Figure~\ref{fig:rmm} shows both modes. We train $\Delta_{\mathrm M}$ and $M_\phi$ with
\begin{equation}
\mathcal{L}_{\mathrm{RL}}^{(\mathrm{M})} = -A_t \cdot \frac{1}{N_{\mathrm{prefix}}}\sum_{i=1}^{N_{\mathrm{prefix}}} \log \pi_{\theta}(\hat{y}_{t,i} \mid z_t, \hat{y}_{t,<i}) + \lambda_{\mathrm{ref}} \mathcal{R}_{\mathrm{ref}}^{(\mathrm{M})},
\label{eq:m_rl}
\end{equation}
where the policy gradient uses the first $N_{\mathrm{prefix}}=30$ answer tokens. We skip an update only if the reward is zero and the reference penalty exceeds $\tau_{\mathrm{KL}}$ (Appendix~\ref{app:m_objective}). 

\phantomsection\label{sec:visual_memory}
\noindent\textbf{$\Delta_{\mathrm{V}}$: Visual Spatio-Temporal Memory.}\quad
We keep the tasks and JSON targets from Stage M but replace symbolic states with RGB frames. To limit forgetting across modalities~\citep{zhai2024investigating,wang2025smolora,laitinen2026mechanistic}, we initialize from $\Theta_{\mathrm{ref}}=\mathrm{Merge}(\Theta_0,\Delta_{\mathrm P},\Delta_{\mathrm M})$ and train only the new adapter in $\Theta^{(\mathrm V)}=\Theta_{\mathrm{ref}}\oplus\Delta_{\mathrm V}$~\citep{prabhakar2024lorasoups,kesim2024multilora,zhang2025lori}. We uniformly sample $B$ frames $V_{\le t}=\{I_{s_1},\ldots,I_{s_B}\}$ and label each with its observation step (e.g., \texttt{[Time 0]}). Table~\ref{tab:temporal_tags} tests shuffled and removed tags at inference (Sec.~\ref{sec:input_robustness}).

\newpage
The visual adapter incurs a reference penalty over the $N_t$ answer tokens:
\begin{equation}
\mathcal{R}_{\mathrm{ref}}^{(\mathrm{V})} = \frac{1}{N_t}\sum_{i=1}^{N_t} \left( \log \pi_{\Theta^{(\mathrm{V})}}(\hat{y}_{t,i} \mid \cdot) - \log \pi_{\Theta_{\mathrm{ref}}}(\hat{y}_{t,i} \mid \cdot) \right)^2,
\label{eq:v_ref}
\end{equation}
which penalizes departures from the merged policy. The visual RL objective is:
\begin{equation}
\mathcal{L}_{\mathrm{RL}}^{(\mathrm{V})} = -A_t \cdot \frac{1}{N_t}\sum_{i=1}^{N_t} \log \pi_{\Theta^{(\mathrm{V})}}(\hat{y}_{t,i} \mid V_{\le t}, q_t, \hat{y}_{t,<i}) + \lambda_{\mathrm{ref}} \mathcal{R}_{\mathrm{ref}}^{(\mathrm{V})}.
\label{eq:v_rl}
\end{equation}
The teacher-forced SFT counterpart is in Appendix~\ref{app:v_construction}.

\section{Experiments}

\begin{table}[H]\centering
\captionsetup{font=small,skip=3pt}
\caption{\textbf{SpaMEM adaptation split.} Each house contributes one episode. Set~1 is the primary evaluation set. Sets~2 and~3 are disjoint samples from the 89 houses outside training and Set~1.}\label{tab:manifest}
{\svtable\footnotesize\setlength{\tabcolsep}{5pt}\renewcommand{\arraystretch}{1.13}
\begin{adjustbox}{max width=\linewidth}\begin{tabular}{llrrrr}\hline
\rowcolor{svstripe}\svheader{Partition} & \svheader{House IDs} & \svheader{RGB snapshots} & \svheader{Place} & \svheader{Remove} & \svheader{Spawn}\\
\arrayrulecolor{svrule}\hline
\rowcolor{white}\svlabel{tabBlue}{Training} & 1, 151, 157, 170, 172, 183, 451, 454, 467, 468 & 5,648 & 105 & 20 & 25\\
\rowcolor{svmint}\svlabel{tabGreen}{Set 1} & 9, 22, 152, 181, 461 & 2,576 & 38 & 14 & 23\\
\rowcolor{white}\svlabel{svink}{Set 2} & 158, 159, 478, 187, 177 & 2,512 & 54 & 12 & 9\\
\rowcolor{tabGray}\svlabel{svink}{Set 3} & 458, 479, 175, 470, 2 & 2,528 & 43 & 11 & 21\\
\arrayrulecolor{svink}\hline\end{tabular}\end{adjustbox}}\end{table}

\noindent\textbf{Evaluation protocol and metrics.}\quad
Table~\ref{tab:vm_results} reports Set~1 scores by task. V-score and M-score average the same ten tasks with visual and symbolic histories, respectively. The recall group comprises object recognition from memory (SOR-M) and lifelong object recall (LOR), measured by F1 over all object types seen so far. The other columns measure visual grounding from memory (VGL-M), temporal localization (TL), relational recall (RSR-M), trajectory tracking (STT), change since the preceding step (SED), and cumulative change since the start (CSR). For SED and CSR, $+$ and $-$ denote additions and removals. P-score averages four single-frame capabilities, combining the two counting tasks first (Appendix~\ref{sec:p_results}). Uppercase stage letters denote SFT followed by RL; lowercase letters denote SFT alone. In model names, Full denotes the P/M/V cascade.

\noindent\textbf{Baselines.}\quad
Baselines comprise (i) closed-source models (\textit{ChatGPT-5.4}~\citep{openai2026gpt54}, \textit{ChatGPT-4o}~\citep{openai2024gpt4o}, \textit{Gemini-2.5-Flash}~\citep{doshi2025gemini25flash}); (ii) open-source VLMs (Qwen2.5-VL~\citep{bai2025qwen25vl}, Qwen2.5-Omni~\citep{xu2025qwen25omni} and Qwen3-VL~\citep{qwen3vl2025} (including 235B-A22B-Instruct), $3$B--$235$B); and (iii) multimodal baselines built on alternative backbones (LLaVA-Interleave~\citep{li2024llavainterleave}, LLaVA-OneVision~\citep{li2024llavaonevision}, LLaVA-NeXT~\citep{liu2024llavanext}, InternVL3~\citep{zhu2025internvl3} and InternVL3.5~\citep{wang2025internvl35}). Table~\ref{tab:vm_results}(A) compares the full 3B and 7B models with their SFT-only counterparts (\textbf{pmv}).

We evaluate transfer on four out-of-distribution (OOD) benchmarks: VSI-Bench, MMBench-Spatial, EgoSchema and TempCompass using each benchmark's answer protocol and common inference settings (Appendix~\ref{sec:ood_appendix}). Section~\ref{sec:component_ablation} tests seven adapter configurations and six inference prompts.

\noindent\textbf{Data and training.}\quad
Table~\ref{tab:manifest} lists the ten training houses (6,011 queries) and three five-house sets (2,742 queries in Set~1). The split follows the May manifest. We use the October release to characterize all 104 episodes (Appendix~\ref{app:houses}). Four outputs per snapshot yield 22,592 training and 10,304 Set~1 files; only RGB frames enter the model. Joint r16 and Joint r48 train a single rank-16 or rank-48 LoRA adapter on the pooled tasks. The main 3B and 7B visual runs use budgets of three and two frames, respectively. 
 
\noindent\textbf{Generalization across houses.}\quad
We draw ten houses without replacement from the 89 outside training and Set~1. The first five form Set~2 and the rest form Set~3. Placement counts vary from 38 to 54 despite equal set sizes. Table~\ref{tab:fixedpair} compares two fixed checkpoints on all ten tasks; Appendix~\ref{app:houses} reports the sampling seed and annotation distributions.

\begin{table}[H]
\centering
\captionsetup{font=small,skip=4pt}
\caption{\textbf{SpaMEM Set~1: visual and symbolic history.} In each panel, \textbf{bold} and \underline{underline} mark the best and second-best scores (0--100), including ties. For unadapted Qwen2.5-VL-3B, the rounded visual task scores ($\times 10$) average 22.0; the reported aggregate is 21.85.}
\label{tab:vm_results}
\begingroup
\color{svink}
\setlength{\tabcolsep}{2.55pt}
\fontsize{10.2}{10.9}\selectfont
\renewcommand{\arraystretch}{1.01}
\resizebox{\linewidth}{!}{%
\begin{tabular}{>{\raggedright\arraybackslash}m{131pt}*{10}{>{\centering\arraybackslash}m{30pt}}>{\centering\arraybackslash}m{39pt}}
\arrayrulecolor{svink}\hline
\rowcolor{svstripe}\textbf{Model}\rule[-3pt]{0pt}{13pt}
&\svcb{svstripe}{tabBlue}{Recall}&\svcb{svstripe}{tabBlue}{Locate}&\svcb{svstripe}{tabBlue}{Track}&\svcb{svstripe}{tabGreen}{Detect}&\svcb{svstripe}{tabGreen}{Accumulate}&\cellcolor{svink}\textcolor{white}{\textbf{Score}}\\

\multicolumn{12}{l}{\cellcolor{svsoftblue}\color{tabBlue}\rule[-3.6pt]{0pt}{15.8pt}{\setlength{\fboxsep}{1.9pt}\colorbox{tabBlue}{\textcolor{white}{\makebox[10pt]{\bfseries A}}}}\hspace{5pt}{\fontsize{11.5}{12}\selectfont\bfseries Visual history}\hspace{8pt}{\color{svmuted}\itshape Multi-frame RGB input}}\\
\rowcolor{white}\rule[-3pt]{0pt}{13pt}\textcolor{svmuted}{\textit{Backbone / configuration}} & \makebox[30pt][c]{\fontsize{9.0}{10}\selectfont\bfseries SOR-M} & \makebox[30pt][c]{\fontsize{9.0}{10}\selectfont\bfseries LOR} & \makebox[30pt][c]{\fontsize{9.0}{10}\selectfont\bfseries VGL-M} & \makebox[30pt][c]{\fontsize{9.0}{10}\selectfont\bfseries TL} & \makebox[30pt][c]{\fontsize{9.0}{10}\selectfont\bfseries RSR-M} & \makebox[30pt][c]{\fontsize{9.0}{10}\selectfont\bfseries STT} & \makebox[30pt][c]{\fontsize{9.0}{10}\selectfont\bfseries SED+} & \makebox[30pt][c]{\fontsize{9.0}{10}\selectfont\bfseries SED$-$} & \makebox[30pt][c]{\fontsize{9.0}{10}\selectfont\bfseries CSR+} & \makebox[30pt][c]{\fontsize{9.0}{10}\selectfont\bfseries CSR$-$} &\cellcolor{svsoftblue}\textcolor{tabBlue}{\textbf{V-score}}\\
\svsubrow{svstripe}{svmuted}{Proprietary models}
\rowcolor{white}\textcolor{tabInk}{ChatGPT-5.4} & 19.1 & 22.0 & 1.1 & 48.9 & 38.4 & 4.3 & 70.5 & 69.3 & 20.6 & 13.7 & \cellcolor{svstripe}\textcolor{svink}{30.8} \\
\rowcolor{svgray}\textcolor{tabInk}{ChatGPT-4o} & 18.4 & 23.8 & 1.0 & 44.7 & 35.5 & 0.0 & 64.8 & 71.1 & 16.2 & 5.5 & \cellcolor{svsoftblue}\textcolor{svink}{28.1} \\
\rowcolor{white}\textcolor{tabInk}{Gemini-2.5-Flash} & 14.4 & 0.6 & 0.6 & 9.5 & 37.6 & 0.0 & 57.1 & 66.7 & 10.3 & 3.8 & \cellcolor{svstripe}\textcolor{svink}{20.1} \\
\svsubrow{svstripe}{svmuted}{Open-source models}
\rowcolor{white}\textcolor{tabPurple}{Qwen3-VL-235B-A22B} & 17.0 & 7.7 & 1.2 & 26.3 & 37.7 & 0.0 & 65.4 & 69.1 & 14.6 & 5.0 & \cellcolor{svstripe}\textcolor{svink}{24.4} \\
\rowcolor{svgray}\textcolor{tabPurple}{Qwen3-VL-32B-Instruct} & 29.4 & 18.0 & 2.6 & 44.6 & 35.6 & 0.0 & 65.0 & 65.7 & 16.9 & 4.8 & \cellcolor{svsoftblue}\textcolor{svink}{28.3} \\
\rowcolor{white}\textcolor{tabPurple}{Qwen3-VL-8B-Instruct} & 1.7 & 0.1 & 0.1 & 3.5 & 2.2 & 0.0 & 6.5 & 6.4 & 1.8 & 4.8 & \cellcolor{svstripe}\textcolor{svink}{2.7} \\
\arrayrulecolor{svrule}\hline
\rowcolor{svgray}\textcolor{tabPurple}{Qwen2.5-VL-72B-Instruct} & 18.4 & 15.8 & 0.5 & 36.9 & 40.9 & 8.7 & 64.4 & 58.4 & 15.6 & 6.4 & \cellcolor{svsoftblue}\textcolor{svink}{26.6} \\
\rowcolor{white}\textcolor{tabPurple}{Qwen2.5-VL-32B-Instruct} & 19.2 & 9.6 & 1.3 & 37.4 & 38.4 & \svsecond{10.5} & 63.5 & 65.2 & 14.5 & 8.9 & \cellcolor{svstripe}\textcolor{svink}{26.9} \\
\rowcolor{svgray}\textcolor{tabPurple}{Qwen2.5-Omni-7B} & 4.9 & 23.4 & 0.2 & \svsecond{53.2} & 28.1 & 1.1 & 58.3 & 54.8 & 17.7 & 5.2 & \cellcolor{svsoftblue}\textcolor{svink}{24.7} \\
\rowcolor{white}\textcolor{tabPurple}{Qwen2.5-VL-7B-Instruct} & 2.0 & 1.9 & 0.0 & 4.0 & 0.4 & 0.0 & 6.4 & 6.5 & 2.6 & 4.9 & \cellcolor{svstripe}\textcolor{svink}{2.9} \\
\rowcolor{svgray}\textcolor{tabPurple}{Qwen2.5-VL-3B-Instruct} & 18 & 15 & 0 & 36 & 0 & 0 & 54 & 53 & 14 & 30 & \cellcolor{svsoftblue}\textcolor{svink}{21.85} \\
\arrayrulecolor{svrule}\hline
\rowcolor{white}\textcolor{tabInk}{LLaVA-Interleave-Qwen-7B} & 0.9 & 0.6 & 0.0 & 1.2 & 1.8 & 0.0 & 3.4 & 4.8 & 0.4 & 3.9 & \cellcolor{svstripe}\textcolor{svink}{1.7} \\
\rowcolor{svgray}\textcolor{tabInk}{LLaVA-v1.6-Mistral-7B} & 1.6 & 2.1 & 0.0 & 4.1 & 1.2 & 0.0 & 2.6 & 6.1 & 2.9 & 4.8 & \cellcolor{svsoftblue}\textcolor{svink}{2.5} \\
\rowcolor{white}\textcolor{tabInk}{LLaVA-OneVision-Qwen2-7B} & 0.3 & 1.8 & 0.2 & 2.5 & 1.8 & 0.0 & 2.6 & 5.4 & 1.7 & 4.0 & \cellcolor{svstripe}\textcolor{svink}{2.0} \\
\arrayrulecolor{svrule}\hline
\rowcolor{svgray}\textcolor{tabBlue}{InternVL3.5-8B} & 14.0 & 21.3 & 0.5 & 37.9 & 6.4 & 0.0 & 44.0 & 65.3 & 16.0 & 49.3 & \cellcolor{svsoftblue}\textcolor{svink}{25.5} \\
\rowcolor{white}\textcolor{tabBlue}{InternVL3-8B} & 20.4 & 29.4 & 1.8 & 37.1 & 15.3 & 0.0 & 52.7 & 63.3 & 25.0 & 49.3 & \cellcolor{svstripe}\textcolor{svink}{29.4} \\
\svsubrow{svpeach}{tabOchre}{In-domain adaptation comparisons}
\rowcolor{white}\textcolor{tabOchre}{\mbox{Qwen2.5-VL-3B / Joint r48}} & 92.1 & 57.9 & 4.7 & 45.9 & \svsecond{70.6} & 2.4 & 38.9 & 38.2 & 19.0 & 38.4 & \cellcolor{svbrightPeach}\textcolor{tabOchre}{40.8} \\
\rowcolor{white}\textcolor{tabOchre}{\mbox{Qwen2.5-VL-32B / Joint r48}} & \svsecond{99.0} & 46.1 & 3.6 & 46.8 & 64.7 & \svbest{10.8} & 92.7 & 83.1 & 28.3 & 40.9 & \cellcolor{svbrightPeach}\textcolor{tabOchre}{51.6} \\
\svsubrow{svsoftgreen}{tabGreen}{Ours}
\rowcolor{white}\textcolor{tabGreen}{STaR-VL-3B (Full)} & 98.5 & 55.2 & 1.7 & 45.2 & 54.3 & 2.5 & 74.0 & 66.2 & 29.7 & 48.3 & \cellcolor{svsea}\textcolor{tabGreen}{47.6} \\
\rowcolor{svmint}\textcolor{tabGreen}{STaR-VL-3B-pmv} & 89.4 & 52.0 & 3.9 & 41.6 & 61.6 & 2.0 & 34.1 & 32.7 & 20.0 & 32.9 & \cellcolor{svsea}\textcolor{tabGreen}{37.0} \\
\rowcolor{white}\textcolor{tabGreen}{STaR-VL-7B (Full)} & \svsecond{99.0} & \svsecond{60.0} & \svsecond{5.8} & 50.2 & 58.1 & 5.8 & \svsecond{97.0} & \svsecond{84.9} & \svsecond{36.9} & \svsecond{57.7} & \cellcolor{svsea}\textcolor{tabGreen}{\svsecond{55.5}} \\
\rowcolor{svmint}\textcolor{tabGreen}{STaR-VL-7B-pmv} & 95.4 & 53.8 & 3.5 & \svsecond{53.2} & 63.5 & 4.7 & 84.7 & 70.8 & 25.0 & 35.9 & \cellcolor{svsea}\textcolor{tabGreen}{49.0} \\
\rowcolor{white}\textcolor{tabGreen}{\mbox{STaR-VL-32B (Full)}} & \svbest{99.4} & \svbest{61.6} & \svbest{7.5} & \svbest{53.8} & \svbest{71.7} & 9.5 & \svbest{98.0} & \svbest{90.2} & \svbest{38.5} & \svbest{59.8} & \cellcolor{svsea}\textcolor{tabGreen}{\svbest{59.0}} \\
\multicolumn{12}{l}{\cellcolor{svsoftgreen}\color{tabGreen}\rule[-3.6pt]{0pt}{15.8pt}{\setlength{\fboxsep}{1.9pt}\colorbox{tabGreen}{\textcolor{white}{\makebox[10pt]{\bfseries B}}}}\hspace{5pt}{\fontsize{11.5}{12}\selectfont\bfseries Symbolic history}\hspace{8pt}{\color{svmuted}\itshape Ground-truth observation tokens replace RGB input}}\\
\rowcolor{white}\rule[-3pt]{0pt}{13pt}\textcolor{svmuted}{\textit{Backbone / configuration}} & \makebox[30pt][c]{\fontsize{9.0}{10}\selectfont\bfseries SOR-M} & \makebox[30pt][c]{\fontsize{9.0}{10}\selectfont\bfseries LOR} & \makebox[30pt][c]{\fontsize{9.0}{10}\selectfont\bfseries VGL-M} & \makebox[30pt][c]{\fontsize{9.0}{10}\selectfont\bfseries TL} & \makebox[30pt][c]{\fontsize{9.0}{10}\selectfont\bfseries RSR-M} & \makebox[30pt][c]{\fontsize{9.0}{10}\selectfont\bfseries STT} & \makebox[30pt][c]{\fontsize{9.0}{10}\selectfont\bfseries SED+} & \makebox[30pt][c]{\fontsize{9.0}{10}\selectfont\bfseries SED$-$} & \makebox[30pt][c]{\fontsize{9.0}{10}\selectfont\bfseries CSR+} & \makebox[30pt][c]{\fontsize{9.0}{10}\selectfont\bfseries CSR$-$} &\cellcolor{svsoftgreen}\textcolor{tabGreen}{\textbf{M-score}}\\
\svsubrow{svstripe}{svmuted}{Proprietary models}
\rowcolor{white}\textcolor{tabInk}{ChatGPT-5.4} & \svbest{99.9} & 22.1 & 9.0 & 68.3 & 93.0 & 8.0 & 80.4 & 82.5 & 21.7 & 18.3 & \cellcolor{svstripe}\textcolor{svink}{50.3} \\
\rowcolor{svgray}\textcolor{tabInk}{ChatGPT-4o} & 78.8 & 54.7 & 4.3 & 68.0 & 93.0 & 30.4 & 88.3 & 79.8 & 35.5 & 29.6 & \cellcolor{svsoftblue}\textcolor{svink}{56.2} \\
\rowcolor{white}\textcolor{tabInk}{Gemini-2.5-Flash} & 98.9 & 8.2 & 1.5 & 18.3 & 93.0 & 2.2 & 59.8 & 68.5 & 10.9 & 5.6 & \cellcolor{svstripe}\textcolor{svink}{36.7} \\
\svsubrow{svstripe}{svmuted}{Open-source models}
\rowcolor{white}\textcolor{tabPurple}{Qwen3-VL-235B-A22B} & 99.6 & 61.6 & \svbest{23.5} & 67.0 & 92.6 & 21.0 & 87.0 & 81.9 & 47.9 & 25.0 & \cellcolor{svstripe}\textcolor{svink}{60.7} \\
\rowcolor{svgray}\textcolor{tabPurple}{Qwen3-VL-32B-Instruct} & \svsecond{99.7} & 73.9 & 3.5 & 68.4 & 92.6 & 30.4 & 88.7 & 84.7 & \svbest{59.5} & 33.2 & \cellcolor{svsoftblue}\textcolor{svink}{\svsecond{63.5}} \\
\rowcolor{white}\textcolor{tabPurple}{Qwen3-VL-8B-Instruct} & 89.8 & 81.5 & 2.8 & \svsecond{82.1} & 42.9 & 0.0 & 79.3 & 75.6 & 38.3 & \svsecond{50.3} & \cellcolor{svstripe}\textcolor{svink}{54.3} \\
\arrayrulecolor{svrule}\hline
\rowcolor{svgray}\textcolor{tabPurple}{Qwen2.5-VL-72B-Instruct} & 99.6 & 49.7 & \svsecond{18.0} & 67.7 & 93.0 & 36.2 & 86.4 & 81.2 & 37.0 & 25.6 & \cellcolor{svsoftblue}\textcolor{svink}{59.4} \\
\rowcolor{white}\textcolor{tabPurple}{Qwen2.5-VL-32B-Instruct} & 98.3 & 19.3 & 1.5 & 67.0 & \svbest{94.9} & 35.1 & 80.2 & 81.4 & 15.6 & 14.1 & \cellcolor{svstripe}\textcolor{svink}{50.7} \\
\rowcolor{svgray}\textcolor{tabPurple}{Qwen2.5-Omni-7B} & 87.3 & 69.2 & 3.5 & 61.7 & 90.9 & 2.2 & 79.7 & 58.0 & 53.8 & 28.1 & \cellcolor{svsoftblue}\textcolor{svink}{53.4} \\
\rowcolor{white}\textcolor{tabPurple}{Qwen2.5-VL-7B-Instruct} & 86.6 & 81.6 & 1.3 & 74.4 & 25.8 & 0.0 & 65.5 & 62.6 & 36.4 & 50.2 & \cellcolor{svstripe}\textcolor{svink}{48.4} \\
\rowcolor{svgray}\textcolor{tabPurple}{Qwen2.5-VL-3B-Instruct} & 86.7 & 67.0 & 0.2 & 54.2 & 35.0 & 5.0 & 58.3 & 51.4 & 29.7 & 38.5 & \cellcolor{svsoftblue}\textcolor{svink}{42.6} \\
\arrayrulecolor{svrule}\hline
\rowcolor{white}\textcolor{tabInk}{LLaVA-Interleave-Qwen-7B} & 47.0 & 10.9 & 0.0 & 27.6 & 38.4 & 7.5 & 24.7 & 24.9 & 8.8 & 8.0 & \cellcolor{svstripe}\textcolor{svink}{19.8} \\
\rowcolor{svgray}\textcolor{tabInk}{LLaVA-v1.6-Mistral-7B} & 80.9 & 55.5 & 0.2 & 59.4 & 56.3 & 4.2 & 37.3 & 54.8 & 30.3 & 26.0 & \cellcolor{svsoftblue}\textcolor{svink}{40.5} \\
\rowcolor{white}\textcolor{tabInk}{LLaVA-OneVision-Qwen2-7B} & 86.7 & 57.7 & 0.8 & 36.8 & 38.7 & 0.0 & 33.8 & 59.2 & 23.8 & 45.5 & \cellcolor{svstripe}\textcolor{svink}{38.3} \\
\arrayrulecolor{svrule}\hline
\rowcolor{svgray}\textcolor{tabBlue}{InternVL3.5-8B} & 89.5 & \svbest{89.6} & 0.7 & \svbest{82.5} & 64.4 & 0.0 & 78.5 & 70.9 & 47.1 & 49.5 & \cellcolor{svsoftblue}\textcolor{svink}{57.3} \\
\rowcolor{white}\textcolor{tabBlue}{InternVL3-8B} & 81.2 & 48.8 & 3.5 & 71.8 & 19.6 & 0.0 & 73.7 & 71.1 & 36.4 & \svbest{51.3} & \cellcolor{svstripe}\textcolor{svink}{45.7} \\
\svsubrow{svpeach}{tabOchre}{In-domain adaptation comparisons}
\rowcolor{white}\textcolor{tabOchre}{\mbox{Qwen2.5-VL-32B / Joint r48}} & 99.4 & 55.8 & 5.0 & 74.4 & 93.9 & \svbest{38.0} & \svsecond{91.2} & \svsecond{90.0} & 35.0 & 33.3 & \cellcolor{svbrightPeach}\textcolor{tabOchre}{61.6} \\
\svsubrow{svsoftgreen}{tabGreen}{Ours}
\rowcolor{white}\textcolor{tabGreen}{STaR-VL-3B-M} & 98.7 & \svsecond{82.0} & 6.4 & 65.8 & 64.3 & 16.4 & 90.6 & 85.6 & \svsecond{53.9} & 49.8 & \cellcolor{svsea}\textcolor{tabGreen}{61.4} \\
\rowcolor{svmint}\textcolor{tabGreen}{STaR-VL-3B-m} & 94.2 & 78.9 & 0.0 & 65.2 & 54.2 & 0.0 & 58.3 & 51.4 & 29.7 & 38.5 & \cellcolor{svsea}\textcolor{tabGreen}{47.0} \\
\rowcolor{white}\textcolor{tabGreen}{\mbox{STaR-VL-32B-M}} & 99.4 & 74.0 & 10.2 & 72.8 & \svsecond{94.0} & \svsecond{37.2} & \svbest{94.1} & \svbest{91.4} & 47.7 & 42.2 & \cellcolor{svsea}\textcolor{tabGreen}{\svbest{66.3}} \\
\arrayrulecolor{svink}\hline
\end{tabular}}

\endgroup
\end{table}

\subsection{Same-Backbone Training and Memory Controls}
\label{sec:matched_controls}
\textbf{Training schedule and reward.} At 3B, the cascade scores 47.60, up 6.80 V-score points over Joint r48. With one shared rank-16 adapter, four memory tokens and the seven-component Full reward, staging changes task order and RL timing, gaining $5.80\pm0.45$ points over joint training (mean $\pm$ sample SD, three paired seeds). Under the staged schedule, extending inventory feedback to cover changes, paths and endpoints raises STT from 2.86 to 9.74 (Appendix~\ref{app:capairs}).

\begin{table}[H]\centering
\begin{minipage}[t]{.49\linewidth}\vspace{0pt}\centering
\captionsetup{font=small,skip=3pt}\caption{\textbf{Qwen2.5-VL-3B controls.} $\Delta$Base measures the gain over the unadapted model.}\label{tab:matched_controls}
\scriptsize\setlength{\tabcolsep}{4pt}
\centering
\scriptsize
\setlength{\tabcolsep}{5.5pt}
\begin{adjustbox}{max width=\linewidth}{\svtable\renewcommand{\arraystretch}{1.14}\begin{tabular}{lrr}\hline
\rowcolor{svstripe}\svheader{\textbf{System}} & \svtotal{\textbf{V-score}} & \svheader{\textbf{$\Delta$Base}} \\
\arrayrulecolor{svrule}\hline
\rowcolor{white}\svlabel{svink}{Unadapted backbone} & \cellcolor{svsoftblue}21.85 & --- \\
\rowcolor{tabPeach}\svlabel{tabOchre}{Joint LoRA, rank 16} & \cellcolor{svbrightPeach}38.50 & +16.65 \\
\rowcolor{tabPeach}\svlabel{tabOchre}{Joint LoRA, rank 48} & \cellcolor{svbrightPeach}\svsecond{40.80} & \svsecond{+18.95} \\
\rowcolor{tabGray}\svlabel{svink}{ReMEmbR: memory only} & \cellcolor{svstripe}34.50 & +12.65 \\
\rowcolor{white}\svlabel{svink}{ReMEmbR: memory + frames} & \cellcolor{svsoftblue}38.90 & +17.05 \\
\rowcolor{tabSea}\svlabel{tabGreen}{\textbf{STaR-VL, staged P$\to$M$\to$V}} & \cellcolor{svsea}\svbest{47.60} & \svbest{+25.75} \\
\arrayrulecolor{svink}\hline\end{tabular}}\end{adjustbox}

\end{minipage}\hfill\begin{minipage}[t]{.49\linewidth}\vspace{0pt}\centering
\captionsetup{font=small,skip=3pt}\caption{\textbf{Time-tag sensitivity.} STaR-VL-3B on Set~1 with tags varied at inference.}\label{tab:temporal_tags}
\scriptsize\setlength{\tabcolsep}{4pt}
\begin{adjustbox}{max width=\linewidth}{\svtable\renewcommand{\arraystretch}{1.14}\begin{tabular}{lrrrrr}\hline
\rowcolor{svstripe}\svheader{\textbf{Tags}} & \svheader{\textbf{SOR-M}} & \svheader{\textbf{RSR-M}} & \svheader{\textbf{SED+}} & \svheader{\textbf{SED$-$}} & \svtotal{\textbf{V-score}} \\
\arrayrulecolor{svrule}\hline
\rowcolor{svmint}\svlabel{tabGreen}{Correct} & \svbest{98.50} & \svbest{54.30} & \svbest{74.00} & \svbest{66.20} & \cellcolor{svsea}\svbest{47.60} \\
\rowcolor{tabGray}\svlabel{svink}{Shuffled} & \svsecond{97.00} & \svsecond{30.50} & \svsecond{28.30} & \svsecond{22.40} & \cellcolor{svstripe}\svsecond{34.40} \\
\rowcolor{white}\svlabel{svink}{Removed} & 96.20 & 25.80 & 24.60 & 18.70 & \cellcolor{svsoftblue}32.30 \\
\arrayrulecolor{svink}\hline\end{tabular}}\end{adjustbox}
\end{minipage}
\end{table}
\noindent\textbf{Adapter design and supervision.}\quad
The three-adapter cascade supports the stage-by-stage ablations in Figure~\ref{fig:ablations_overall}. The separate common-adapter experiment compares schedules and rewards at fixed capacity. Its best configuration (staged training with Full reward) averages $50.28\pm0.35$ across three seeds, above the cascade's 47.60. The two systems differ in reward, adapter layout and memory size.

\noindent\textbf{Comparing memory mechanisms.}\quad With the same history access, staged schedule and Full reward as the common-adapter model, the Memory-Augmented Large Multimodal Model (MA-LMM)~\citep{he2024malmm} and MemoryExplorer~\citep{wang2026lmee} average 44.28 and 46.35. Both trail the common-adapter model on trajectory tracking (6.12 and 7.93 versus 9.74) but lead on visual grounding (2.43 and 2.86 versus 1.97; Appendix~\ref{app:camemory}).

\noindent\textbf{Memory and prompting controls.}\quad
On Qwen2.5-VL-3B, adapted ReMEmbR~\citep{anwar2024remembr} scores 34.50 with self-generated memory alone and 38.90 with frames retained, 8.70 points below STaR-VL. On InternVL3-8B, raw frames score 29.40, self-generated memory with frames 43.60, and oracle scene state with frames 50.51. Thus both retained images and the quality of the stored state matter. A prompt that explicitly tracks objects and locations raises the unadapted 3B backbone from 21.85 to 22.21 and STaR-VL from 47.60 to 48.30; the gap remains 26.09 (Appendix~\ref{app:controls}).

\subsection{Visual-Temporal Memory Results}
\label{sec:v_results}
\noindent\textbf{Aggregate and task-level performance.}\quad
Table~\ref{tab:vm_results}(A) reports visual-history evaluation. STaR-VL reaches V-score $47.6$ at 3B and $55.5$ at 7B. The unadapted 3B backbone scores $21.85$, giving a $25.75$-point gain; Sec.~\ref{sec:matched_controls} compares post-training and memory systems on this backbone. Comparisons with general-purpose zero-shot VLMs provide context for task-specific adaptation rather than a controlled test of parameter scaling.

STaR-VL-3B scores $98.5$ on object recall (SOR-M), $74.0$ and $66.2$ on event addition/removal, and $29.7$ and $48.3$ on cumulative addition/removal. Its gain over the SFT-only configuration ($37.0$) is $10.6$ points. Visual grounding (VGL-M) remains at $1.7$ and trajectory tracking (STT) at $2.5$, while relational recall (RSR-M) is lower than the SFT-only configuration. The event gains persist on two additional house sets (Table~\ref{tab:fixedpair}).

\noindent\textbf{History coverage and accessible state.}\quad
Increasing the visual budget from 3 to 16 frames raises STaR-VL-3B's V-score from 47.60 to 52.40. Relative to the selected symbolic checkpoint (61.40), the gap on Set~1 falls from 13.80 to 9.00, closing 4.80 points (34.78\%). Symbolic inputs still supply denoised scene states and full history, while the visual model must recover those states from sampled frames. Appendix~\ref{app:controls} reports the full sweep.

\noindent\textbf{Sensitivity to temporal tags.} With the same STaR-VL-3B checkpoint, shuffling the time tags at inference reduces object recall by only 1.5 points, but addition and removal detection fall by 45.7 and 43.8 points (Table~\ref{tab:temporal_tags}). Object identities remain accessible even when the model struggles to tell which events occurred between observations.
\begin{figure}[t]
\centering
\includegraphics[width=.99\linewidth]{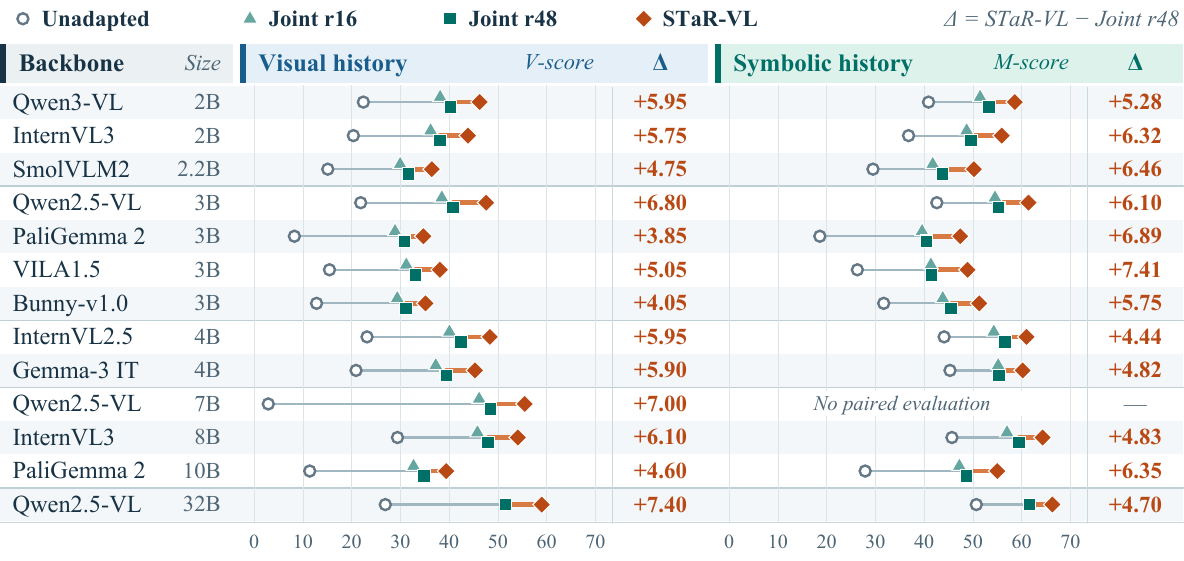}
\caption{\textbf{Adaptation within each backbone on the five houses in Set~1.} Each adapted configuration uses one training seed and the same training houses. The unadapted scores are checkpoint references. STaR-VL uses P$\to$M$\to$V for images and P$\to$M for symbolic inputs. Segments and $\Delta$ compare STaR-VL with Joint r48; only available scores are plotted.}
\label{fig:adapt_by_backbone}
\end{figure}

\textbf{Adaptation within a backbone.} On Set~1, STaR-VL exceeds Joint r48 by 3.85--7.00 V-score points on all twelve 2B--10B backbones (Figure~\ref{fig:adapt_by_backbone}). Within each comparison, the two methods start from the same checkpoint and use the same SpaMEM training houses. Section~\ref{sec:32main} extends the comparison to new houses and to 32B.

\newpage
\subsection{Symbolic-History Memory Results}
\label{sec:m_results}
Table~\ref{tab:vm_results}(B) compares models given symbolic histories. We selected the 3B memory checkpoint with the highest Set~1 M-score (61.4, epoch~2; Appendix~\ref{sec:training_dynamics}). The unadapted backbone scores 42.6 and the SFT-only memory model scores 47.0. Sets~2 and~3 evaluate the selected checkpoint on additional houses without further selection. The 13.8-point M$-$V gap on Set~1 is a diagnostic comparison, not an upper bound: the memory and visual models differ in history coverage, state representation, perception noise and active adapters. Section~\ref{sec:v_results} varies coverage directly.

For STaR-VL, we evaluate symbolic histories using the checkpoint after the perception and symbolic-memory stages (P$\to$M). The 32B task breakdown illustrates what the symbolic-memory model learns: relative to Joint r48, it gains 18.2 points on LOR and 12.7 on cumulative additions, while Joint r48 scores higher on temporal localization (1.6 points) and trajectory tracking (0.8 points). Table~\ref{tab:32M} gives all ten task scores.

\subsection{Transfer to Held-Out Benchmarks}
\label{sec:ood_evaluation}
\begin{table}[H]\centering
\captionsetup{font=small,skip=3pt}\caption{\textbf{Transfer beyond SpaMEM.} OOD averages the four benchmarks (Table~\ref{tab:ood_full}).}\label{tab:ood_results}
\small\setlength{\tabcolsep}{10pt}
\begin{adjustbox}{max width=\linewidth}{\svtable\renewcommand{\arraystretch}{1.14}\begin{tabular}{lrrrrr}\hline
\rowcolor{svstripe}\svheader{Model} & \svheader{VSI} & \svheader{MM-Sp.} & \svheader{Ego} & \svheader{Temp.} & \svtotal{OOD} \\
\arrayrulecolor{svrule}\hline
\rowcolor{white}\svlabel{tabPurple}{Qwen2.5-VL-3B} & 26.4 & 60.0 & 21.5 & 52.7 & \cellcolor{svsoftblue}40.2 \\
\rowcolor{tabGray}\svlabel{tabPurple}{Qwen2.5-VL-7B} & 33.3 & \svbest{64.5} & 23.0 & \svsecond{55.2} & \cellcolor{svstripe}44.0 \\
\rowcolor{svmint}\svlabel{tabGreen}{STaR-VL-3B} & \svsecond{39.3} & 60.0 & \svsecond{25.0} & 53.0 & \cellcolor{svsea}\svsecond{44.3} \\
\rowcolor{tabSea}\svlabel{tabGreen}{STaR-VL-7B} & \svbest{46.4} & \svsecond{64.0} & \svbest{27.0} & \svbest{57.4} & \cellcolor{svsea}\svbest{48.7} \\
\arrayrulecolor{svink}\hline\end{tabular}}\end{adjustbox}
\end{table}
Table~\ref{tab:ood_results} compares each trained checkpoint with its matched Qwen2.5-VL backbone on four benchmarks not used for training. STaR-VL-3B improves VSI-Bench from $26.4$ to $39.3$, EgoSchema from $21.5$ to $25.0$, and TempCompass from $52.7$ to $53.0$; MMBench-Spatial remains at $60.0$. At 7B, VSI-Bench improves from $33.3$ to $46.4$, EgoSchema from $23.0$ to $27.0$, and TempCompass from $55.2$ to $57.4$, while MMBench-Spatial changes from $64.5$ to $64.0$.

Both models gain the most on VSI-Bench, which requires spatial reasoning across views. Neither improves on MMBench-Spatial, which tests spatial reasoning within a single image.

\subsection{Ablation Study}
\label{sec:component_ablation}

\begin{figure*}[t]
  \centering
  \includegraphics[width=\linewidth]{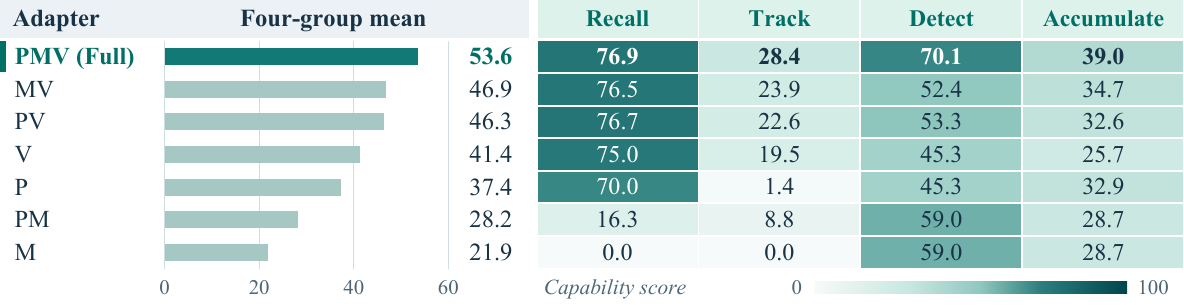}
  \caption{\textbf{Adapter ablations on STaR-VL-3B.} Left: mean across Recall, Track, Detect and Accumulate (Table~\ref{tab:abl_adapters}). Right: the same configurations broken down by capability; each cell averages two task scores (0--100).}
  \label{fig:ablations_overall}
\end{figure*}

\noindent\textbf{Adapter configurations.}\quad
On the four groups outside localization (Appendix~\ref{sec:adapter_breakdown}), Full scores 53.6, ahead of MV (46.9) and PV (46.3). This ablation summary covers eight tasks; the main V-score covers ten. Figure~\ref{fig:ablations_overall} (right) shows where PMV improves over MV: event detection rises from 52.4 to 70.1, while recall changes only from 76.5 to 76.9. Removing a trained adapter also changes the inputs to later adapters. This comparison measures how the components work together; Table~\ref{tab:matched_controls} instead compares separately trained models.

\noindent\textbf{Prompt-format robustness.}\quad
On the same four groups, five prompt configurations score between 53.4 and 55.4; the R1-style wrapper scores 48.3. The additional unadapted-backbone and structured-prompt controls in Appendix~\ref{app:controls} address a different question: whether prompting alone reproduces the gains. Figure~\ref{fig:prompts_aligned} in Appendix~\ref{sec:prompt_findings} shows the mean and the four capability scores for each prompt.

\subsection{Temporal Ordering and Output Robustness}
\label{sec:input_robustness}
Removing time tags reduces object recall from 98.50 to 96.20 but relational recall from 54.30 to 25.80 and addition detection from 74.00 to 24.60 (Table~\ref{tab:temporal_tags}). Removing tags and shuffling them both disrupt event detection. With the history fixed, changing only the answer schema yields object recall of 91.20 for a dictionary, 88.60 for plain lines and 93.80 for a wrapped object. Each parser passes a ground-truth round-trip test (Appendix~\ref{app:controls}).

\subsection{Adaptation Across Held-Out Houses and at 32B}\label{sec:32main}
With checkpoints held fixed, STaR-VL exceeds Joint r48 on all 33 comparisons (11 backbones on three house sets): by 3.59--7.27 points with visual history and 3.46--7.41 with symbolic history. For any one backbone, STaR-VL's V-score varies by at most 1.73 points across the three sets. At 32B on Set~1, STaR-VL gains 7.4 V-score points and 4.7 M-score points (Table~\ref{tab:32main}). The 72B checkpoint in Table~\ref{tab:vm_results} was evaluated without adaptation. Tables~\ref{tab:matrixV}--\ref{tab:32M} give the full results.
\begin{table}[H]\centering
\caption{\textbf{STaR-VL versus Joint r48.} Left: gain ranges across 11 backbones and paired 3B scores on each set. Right: 32B scores and differences on Set~1. All differences are STaR-VL minus Joint r48.}\label{tab:32main}
\begin{minipage}[t]{.55\linewidth}\vspace{0pt}\centering\scriptsize\setlength{\tabcolsep}{3.8pt}
\begin{adjustbox}{max width=\linewidth}{\svtable\renewcommand{\arraystretch}{1.14}\begin{tabular}{lcccc}\hline
\rowcolor{svstripe}\multicolumn{1}{c}{\color{tabBlue}\bfseries } & \multicolumn{2}{c}{\color{tabBlue}\bfseries 11-backbone range} & \multicolumn{2}{c}{\color{tabGreen}\bfseries 3B: Joint r48 / STaR} \\
\rowcolor{svsoftblue}\svheader{Set} & \svheader{$\Delta$ V-score} & \svheader{$\Delta$ M-score} & \svheader{V-score} & \svheader{M-score} \\
\arrayrulecolor{svrule}\hline
\rowcolor{white}\svlabel{svink}{1} & 3.85--6.80 & 4.44--7.41 & 40.80 / 47.60 & 55.30 / 61.40 \\
\rowcolor{tabGray}\svlabel{svink}{2} & 3.86--7.27 & 3.46--7.32 & 39.97 / 47.24 & 54.98 / 60.66 \\
\rowcolor{white}\svlabel{svink}{3} & 3.59--6.52 & 4.34--6.97 & 40.12 / 46.64 & 55.40 / 61.25 \\
\arrayrulecolor{svink}\hline\end{tabular}}\end{adjustbox}
\end{minipage}\hfill\begin{minipage}[t]{.43\linewidth}\vspace{0pt}\centering\scriptsize\setlength{\tabcolsep}{3.8pt}
\begin{adjustbox}{max width=\linewidth}{\svtable\renewcommand{\arraystretch}{1.14}\begin{tabular}{lrrrr}\hline
\rowcolor{svstripe} & \multicolumn{2}{c}{\color{tabBlue}\bfseries Visual history} & \multicolumn{2}{c}{\color{tabGreen}\bfseries Symbolic history} \\
\rowcolor{svsoftblue}\svheader{32B system} & \svheader{V-score} & \svheader{STT} & \svheader{M-score} & \svheader{STT} \\
\arrayrulecolor{svrule}\hline
\rowcolor{white}\svlabel{svink}{Unadapted} & 26.9 & \svsecond{10.5} & 50.7 & 35.1 \\
\rowcolor{tabPeach}\svlabel{tabOchre}{Joint LoRA r48} & \svsecond{51.6} & \svbest{10.8} & \svsecond{61.6} & \svbest{38.0} \\
\rowcolor{svmint}\svlabel{tabGreen}{STaR-VL} & \svbest{59.0} & 9.5 & \svbest{66.3} & \svsecond{37.2} \\
\rowcolor{tabSky}\svlabel{tabBlue}{Difference} & $+7.4$ & $-1.3$ & $+4.7$ & $-0.8$ \\
\arrayrulecolor{svink}\hline\end{tabular}}\end{adjustbox}
\end{minipage}
\end{table}

Table~\ref{tab:fixedpair} shows where the 3B models differ. On Set~1, STaR-VL gains 35.11 points over Joint r48 on addition detection and 27.99 on removal detection.\newpage

\noindent Together, addition and removal detection account for 6.31 of the 6.80 V-score points. At 3B, Joint r48 scores below the unadapted model on both tasks (38.9/38.2 versus the rescaled 54/53 in Table~\ref{tab:vm_results}). At 32B, Joint r48 already reaches 92.7/83.1, and STaR-VL improves both scores as well as localization and cumulative reasoning (Table~\ref{tab:32V}). At 3B, cumulative additions favor STaR-VL (29.70 versus 18.98), while relational recall favors Joint r48 (70.60 versus 54.30).

On Sets~2 and~3, STaR-VL again detects additions more reliably, while Joint r48 better recalls relations. We sampled these sets without replacement from the other 89 houses, without balancing actions. Set~2 has 54 placements among 75 events, compared with 38 placements on Set~1. Across the three sets, V-scores vary by 0.96 for STaR-VL and 0.83 for Joint r48 at fixed checkpoints.

\begin{table}[H]\centering
\caption{\textbf{Generalization to held-out houses.} Ten visual-history metrics for two fixed Qwen2.5-VL-3B checkpoints on the three sets in Table~\ref{tab:manifest}.}\label{tab:fixedpair}
{\svtable\scriptsize\setlength{\tabcolsep}{3pt}\renewcommand{\arraystretch}{1.23}
\setlength{\tabcolsep}{2.15pt}
\resizebox{\linewidth}{!}{\begin{tabular}{clrrrrrrrrrrr}\hline
\rowcolor{svstripe}\svheader{Set} & \svheader{Method} & \svheader{SOR-M} & \svheader{LOR} & \svheader{VGL-M} & \svheader{TL} & \svheader{RSR-M} & \svheader{STT} & \svheader{SED+} & \svheader{SED$-$} & \svheader{CSR+} & \svheader{CSR$-$} & \svtotal{V-score}\\
\arrayrulecolor{svrule}\hline
\rowcolor{white}\cellcolor{svstripe}\textbf{1} & \textcolor{tabOchre}{Joint r48} & \svsecond{92.13} & \svbest{57.89} & \svbest{4.65} & \svbest{45.89} & \svbest{70.60} & \svsecond{2.36} & \svsecond{38.89} & \svsecond{38.21} & \svsecond{18.98} & \svsecond{38.40} & \cellcolor{svbrightPeach}\svsecond{40.80} \\
\rowcolor{svmint}\cellcolor{svstripe}\textbf{1} & \textcolor{tabGreen}{STaR-VL} & \svbest{98.50} & \svsecond{55.20} & \svsecond{1.70} & \svsecond{45.20} & \svsecond{54.30} & \svbest{2.50} & \svbest{74.00} & \svbest{66.20} & \svbest{29.70} & \svbest{48.30} & \cellcolor{svsea}\svbest{47.60} \\
\arrayrulecolor{svrule}\hline
\rowcolor{white}\cellcolor{svstripe}\textbf{2} & \textcolor{tabOchre}{Joint r48} & \svsecond{91.54} & \svbest{58.99} & \svbest{4.95} & \svbest{46.30} & \svbest{69.34} & \svsecond{2.17} & \svsecond{33.58} & \svsecond{38.72} & \svsecond{16.91} & \svsecond{37.20} & \cellcolor{svbrightPeach}\svsecond{39.97} \\
\rowcolor{svmint}\cellcolor{svstripe}\textbf{2} & \textcolor{tabGreen}{STaR-VL} & \svbest{97.80} & \svsecond{58.60} & \svsecond{1.90} & \svsecond{46.10} & \svsecond{52.70} & \svbest{2.20} & \svbest{70.10} & \svbest{67.50} & \svbest{27.90} & \svbest{47.60} & \cellcolor{svsea}\svbest{47.24} \\
\arrayrulecolor{svrule}\hline
\rowcolor{white}\cellcolor{svstripe}\textbf{3} & \textcolor{tabOchre}{Joint r48} & \svsecond{89.25} & \svbest{55.57} & \svbest{4.08} & \svbest{45.07} & \svbest{72.91} & \svsecond{2.33} & \svsecond{37.99} & \svsecond{36.76} & \svsecond{19.91} & \svsecond{37.33} & \cellcolor{svbrightPeach}\svsecond{40.12} \\
\rowcolor{svmint}\cellcolor{svstripe}\textbf{3} & \textcolor{tabGreen}{STaR-VL} & \svbest{96.40} & \svsecond{52.80} & \svsecond{1.40} & \svsecond{44.00} & \svsecond{55.60} & \svbest{2.90} & \svbest{72.60} & \svbest{64.10} & \svbest{30.40} & \svbest{46.20} & \cellcolor{svsea}\svbest{46.64} \\
\arrayrulecolor{svink}\hline\end{tabular}}}\end{table}

\begin{figure}[H]
\centering
\includegraphics[width=.99\linewidth]{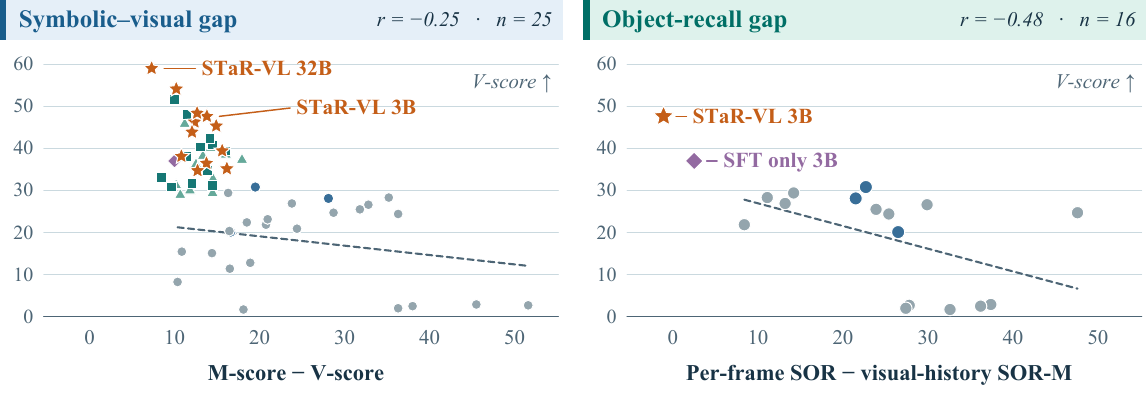}
\caption[Visual-history performance versus two gaps on Set 1]{\textbf{Visual-history performance versus two gaps on Set~1.}
Unadapted: \mbox{\textcolor[HTML]{386E98}{$\bullet$} proprietary}, \mbox{\textcolor[HTML]{94A5AD}{$\bullet$} open}; adapted: \mbox{\textcolor[HTML]{65A99A}{$\blacktriangle$} Joint r16}, \mbox{\textcolor[HTML]{167774}{$\blacksquare$} Joint r48}, \mbox{\textcolor[HTML]{936AA1}{$\blacklozenge$} SFT only}, \mbox{\textcolor[HTML]{C45E18}{$\bigstar$} STaR-VL}. Dashed fits use only unadapted models. Left: the horizontal gap ($M-V$) shares its $V$ term with the vertical axis. Right: only configurations with both object-recall scores are plotted.}
\label{fig:adapt_new}
\end{figure}

\paragraph{Visual performance and memory gaps.} Figure~\ref{fig:adapt_new} places adapted systems alongside unadapted checkpoints. The fitted lines summarize only unadapted models. Because the horizontal difference in the left panel includes the vertical score itself, its slope should be interpreted descriptively.

\section{Conclusion}
\label{sec:conclusion}
STaR-VL teaches a model to track changes in symbolic histories before it must infer them from images. On SpaMEM, it outperforms joint rank-48 LoRA on visual history across all 13 backbones (2B--32B) with the same training houses. At 3B, detecting additions and removals accounts for 6.31 of the 6.80 points gained, and both advantages persist on two additional house sets. In a separate three-seed control with the adapter, reward and update budget fixed, the staged schedule gains 5.80 points over joint training. The 3B and 7B models also improve on three of four external benchmarks, gaining 12.9 and 13.1 points on VSI-Bench, respectively.

\clearpage
\section*{Acknowledgments}
Chih-Ting Liao is supported by the Engineering Domestic Research Excellence Scholarship (EDRES) from the Faculty of Engineering at the University of New South Wales and by an Australian Government Research Training Program (RTP) Fee Offset.

This research was supported by the Commonwealth through an Australian Government Research Training Program Scholarship [DOI: \url{https://doi.org/10.82133/C42F-K220}].

Xin Cao is supported by an Australian Research Council (ARC) Future Fellowship (project number FT250100844). The views expressed in this paper are those of the authors and do not necessarily reflect those of the Australian Government or the ARC.

We thank the anonymous reviewers and the Area Chair for their constructive feedback, which helped improve the experimental evaluation and presentation of this work.

\section*{AI Use Statement}
Generative AI tools were used to draft and revise manuscript sections, for language editing, feedback on manuscript claims and experimental controls, interpretation of reported results, and LaTeX formatting. AI tools also assisted with figure and table layout and with generating the wordmark and the module icons in Figures~\ref{fig:starvl} and~\ref{fig:rmm}. Models used in the method and evaluations are described in the paper. Ground-truth training labels are derived from procedural scene state. The authors are responsible for the final content of this work.

\section*{Ethics Statement}
The training environment and supervision are object-centric. Stronger temporal memory may also facilitate persistent surveillance and profiling; deployment in person-centric settings requires attention to consent, privacy, and inherited model biases. Appendix~\ref{app:broader_impact} discusses these risks and possible mitigations.

\section*{Reproducibility Statement}
Section~\ref{sec:method} and Appendix~\ref{app:reward} onward specify the training objectives, memory module, and adapter construction. Appendix~\ref{sec:setup_appendix} describes the data split and evaluation setup, Appendix~\ref{sec:prompts} provides prompt templates, and Appendix~\ref{app:controls} details the additional controls.

Appendices~\ref{app:houses}--\ref{app:matchednew} give the dataset revisions, held-out manifests, backbone comparisons and reward diagnostic. Appendix~\ref{app:followprotocol} reports the LoRA counts, common-adapter protocol, and three-seed comparisons. The supplementary source includes the aggregate scores and the differences for each seed in CSV format under \texttt{reproducibility/results/}.

The supplementary source package includes \texttt{count\_views.py} for counting image paths in the annotations, \texttt{split\_replay.py} for reconstructing the house sets, and distribution files for Sets~2 and~3. The counts describe available images, not the sequence of RGB frames passed to the model for each query.

\bibliographystyle{iclr2027_conference}
\bibliography{references}

\newpage
\appendix
\section{Extended Related Work}
\label{app:related_works}

\noindent\textbf{Embodied question answering and temporal reasoning.}\quad
Embodied question answering (EQA) requires an agent to gather visual evidence, relate observations to a question, and retain information acquired during exploration~\citep{das2018embodiedqa,yu2019multitargeteqa}. OpenEQA extends this setting to open-vocabulary questions in realistic environments~\citep{majumdar2024openeqa}. Subsequent benchmarks examine situational understanding~\citep{dorbala2024seqa}, efficient exploration~\citep{cheng2024efficienteqa,jiang2025destination}, noisy instructions~\citep{wu2024noisyeqa}, and challenging visual conditions~\citep{park2025darkeqa}. Other work extends embodied reasoning to urban environments and settings with limited memory and computation~\citep{zhao2025cityeqa,zhang2026fasteqa}.

Dynamic environments introduce an additional difficulty: the current scene may no longer contain sufficient evidence to answer a question about the past. Consider an object that leaves a drawer and subsequently returns. Its final location reveals little about how often it moved or which locations it visited. Answering these questions requires recovering intermediate states and relating them across time.

Spatial reasoning has been studied under different forms of observation and representation. Language models can infer spatial relations from textual descriptions~\citep{pan2026llms}, while geometric position encoding provides visual attention with explicit spatial structure~\citep{su2026dkvlm}. In stereo perception, CogStereo learns implicit spatial representations to estimate disparity from paired images~\citep{fang2026cogstereo}. Extending spatial understanding to video introduces the additional challenge of relating observations across time~\citep{yang2025vsibench}. Even an accurate estimate of the current scene may leave earlier object movements ambiguous. SpaMEM~\citep{liao2026spamem} separates the evaluation of individual scene states from the events connecting them, allowing us to examine how perceptual grounding and temporal reasoning contribute to visual memory.

\noindent\textbf{Persistent memory and world models.}\quad
World models provide a means of representing how environments evolve through interaction. \textit{Language Models Meet World Models} studies the acquisition of embodied knowledge through environment interaction~\citep{xiang2023lmwm}, while Pandora predicts changes in visual states conditioned on actions and language~\citep{xiang2024pandora}. More recent approaches integrate state prediction, planning, and memory into embodied reasoning systems~\citep{wang2025enact,dong2025uniwm}.

A complementary line of research investigates how agents retain and retrieve past observations. ReMEmbR uses retrieval over persistent spatio-temporal memory for navigation~\citep{anwar2024remembr}. MemoryEQA studies the aggregation of retrieved evidence for embodied question answering~\citep{zhai2025memoryeqa}, while 3DLLM-Mem combines working and episodic memory for three-dimensional reasoning~\citep{hu20253dllmmem}. MemoryExplorer and MemCtrl further examine how exploration, retention, and pruning determine which information remains accessible to an agent~\citep{wang2026lmee,dorbala2026memctrl}.

These approaches highlight two related challenges: preserving relevant observations and learning to use them when answering a question. STaR-VL addresses the latter through a curriculum that first develops temporal reasoning over symbolic scene states and subsequently transfers this capability to visual observations. The memory comparisons in Appendices~\ref{app:controls} and~\ref{app:followprotocol} examine how the choice of memory mechanism affects performance under this task setting.

\noindent\textbf{Multimodal representations and capability decomposition.}\quad
Visual-temporal reasoning draws on information at different levels of abstraction. Recognizing an object requires local visual evidence, whereas identifying a transfer requires comparing its relationship to the surrounding scene across observations. How these signals are represented and combined is a central question in multimodal learning.

Hierarchical approaches address differences in semantic granularity by controlling how information is exchanged across modalities and representation levels. For example, AHRA coordinates shared and modality-specific information through hierarchical experts, while CLCR restricts cross-modal exchange according to the semantic level of the underlying features~\citep{AHRA,CLCR}. A related question concerns the interaction between spatial structure and temporal dynamics. In multimodal sentiment analysis, TSDA models these factors separately before integrating their contributions to the prediction~\citep{TSDA}.

STaR-VL approaches capability decomposition through the organization of training objectives. Perceptual grounding establishes the ability to interpret individual observations, symbolic memory introduces dependencies across observation steps, and visual-temporal training combines these capabilities under visual input. This design allows the model to reuse representations learned at earlier stages. Appendix~\ref{sec:adapter_breakdown} examines how removing individual adapters affects the resulting capability profile.

\noindent\textbf{Visual evidence and functional reliance.}\quad
A model may retain information about a previous observation without using that information in its predictions. This distinction has motivated studies of visual grounding through image ablation, counterfactual supervision, and interventions on latent reasoning~\citep{liao2026decodable,xiao2026staying,xiao2026rethinking}. Related work on vision-language-action models examines whether information about visual history remains accessible beyond the current observation and influences subsequent actions~\citep{liao2026present}.

The distinction between information availability and functional reliance also arises outside visual reasoning. For example, interventions on physical predictors examine whether changing representations associated with a physical quantity produces a corresponding change in the prediction~\citep{liao2027physical}. Such interventions provide a useful perspective on temporal memory, where the presence of historical information need not guarantee that a model consults the relevant observation.

Our temporal-ordering experiment (Table~\ref{tab:temporal_tags}) examines one aspect of this dependence by varying temporal labels while keeping the visual observations fixed. A complementary experiment would hold the final observation constant and vary the preceding events, directly testing whether the predicted history follows the evidence that distinguishes the two trajectories.

\noindent\textbf{Parameter-efficient adaptation and reinforcement learning.}\quad
Parameter-efficient adaptation offers several ways to specialize a pretrained model. Visual prompt tuning can condition adaptation on individual inputs, incorporate semantic priors, or vary how prompts interact with features across layers~\citep{xiao2025visual,xiao2026adapting,xiao2026layer}. Low-rank adaptation instead modifies the effective model weights, with recent work investigating how to select task-relevant update directions~\citep{xiao2026not}. Interventions on fine-tuning deltas provide a complementary way to examine which behaviors depend on learned parameter updates~\citep{liao2026reversion}.

In embodied reasoning, the effectiveness of adaptation also depends on the supervision available at each training stage. Policy optimization and reinforcement learning with verifiable rewards~\citep{schulman2017ppo,shao2024deepseekmath,deepseek2025r1} have been extended to multimodal reasoning~\citep{huang2025visionr1,zhang2025r1vl}, embodied decision-making~\citep{zhai2024decisionagentsrl}, and robotic manipulation~\citep{kim2025robotr1,song2025maniplvmr1}. Recent systems incorporate supervision for spatial consistency, region alignment, and trajectory correctness~\citep{zhao2025embodiedr,ye2025vlar1,lin2026panoenv,zhou2026egotoworld}.

The sequence in which these objectives are introduced can influence which capabilities are available for subsequent learning. Curriculum learning formalizes this consideration~\citep{bengio2009curriculum}, and recent embodied systems use supervised initialization or progressive training before reinforcement learning~\citep{chen2025era,wang2026vlathinker}. On-policy warmup similarly investigates how initial supervision facilitates reward discovery during agent training~\citep{qiao2026imitationrewarddiscoveryonpolicy}.

The timing of supervision is closely related to how multimodal systems develop specialized capabilities. In multimodal emotion understanding, EmoAgent-R1 uses reinforcement learning to select and coordinate specialized agents for a given input~\citep{fang2026emoagent}. STaR-VL develops complementary capabilities within a single backbone across training stages. Perceptual grounding teaches the model to interpret individual observations. Symbolic histories then let it learn temporal dependencies without having to infer scene states from images. The final stage brings these capabilities together for reasoning over image sequences. Figure~\ref{fig:ablations_overall} and Appendix~\ref{app:followprotocol} examine the effects of adapter composition and training schedule.

\section{Extended Discussion: Limitations, Broader Impact, and Future Work}
\label{app:discussion}

\subsection{Limitations}
\label{app:limitations}

\noindent\textbf{Visual coverage and perceptual reliability.}\quad
Visual-temporal reasoning depends on both the availability of relevant observations and the accuracy with which the model interprets them. An object transfer may be missed because it occurs between sampled frames or because the model fails to recognize the object in an available frame. These two sources of error have different implications for improving visual memory.

Increasing the visual budget from three to sixteen frames raises the V-score from 47.60 to 52.40, closing 34.78\% of the observed gap on Set~1 (Table~\ref{tab:coverage_control}). The remaining gap motivates further investigation of perceptual reliability. Following work on the robustness of multimodal encoders~\citep{liao2025adversarial}, a complementary evaluation could introduce controlled visual perturbations while preserving the underlying events, frame selection, and temporal annotations. Comparing the resulting changes in recognition and event detection would help characterize how perceptual errors propagate through temporal reasoning.

\noindent\textbf{Temporal attribution.}\quad
Correctly recognizing an object does not establish when it appeared, disappeared, or changed location. Similar difficulties arise in multi-image reasoning, where models can confuse details belonging to different observations~\citep{qiao2026livellmassistedmultiimagevisual}. In a dynamic environment, such errors can preserve the predicted object inventory while changing the inferred sequence of events.

Table~\ref{tab:temporal_tags} illustrates this distinction. Removing temporal tags reduces object recall by 2.30 points but decreases addition detection by 49.40 points. The pronounced difference indicates that these tasks place substantially different demands on temporal information. Because the checkpoint was trained with temporal tags, the comparison captures sensitivity to both temporal metadata and changes in the input format.

\noindent\textbf{Generalization across environments.}\quad
SpaMEM provides procedurally generated indoor environments with explicit annotations of object movements and scene changes~\citep{liao2026spamem}. The additional held-out evaluations in Table~\ref{tab:fixedpair} examine generalization across distinct groups of houses, while Table~\ref{tab:ood_results} evaluates transfer to four external benchmarks covering spatial and temporal reasoning.

These evaluations cover a range of environments and question formats. Outdoor navigation, physical manipulation, and continuous real-world video introduce additional challenges, including viewpoint changes, occlusion, and uncertainty about object identity. Extending the evaluation to these settings would clarify how the learned capabilities transfer to less structured observation sequences.

\noindent\textbf{Training variability and experimental controls.}\quad
The within-backbone adaptation comparisons cover twelve models in the 2B--10B range and one 32B model. Eleven backbones are additionally evaluated across three disjoint five-house sets. Each configuration in the cross-backbone comparison uses one training seed, so the variation across house sets measures sensitivity to the evaluation environments with the trained checkpoints held fixed.

The controlled experiments in Appendix~\ref{app:followprotocol} address training variability separately. They compare sequential and interleaved schedules using a common adapter, memory configuration, and update budget across three training seeds. Together, these experiments distinguish the performance of the complete adaptation framework from the effects of training schedules and reward definitions under a shared configuration.

\subsection{Broader Societal Impact}
\label{app:broader_impact}

\noindent\textbf{Assistive and embodied applications.}\quad
Visual-temporal memory may support systems that help users recover information about past interactions with their environments. For example, an assistive agent could identify where an object was last observed, determine whether an item has been moved, or reconstruct the sequence of actions associated with a household task. Improving these capabilities in smaller vision-language models may broaden their applicability in settings with limited computational resources.

The distinction between object recognition and temporal attribution is particularly relevant to these applications. A system may correctly identify an object while incorrectly reporting when it moved or where it was previously located. Applications that depend on the accuracy of such information require task-specific evaluation of both perceptual and temporal reliability.

\noindent\textbf{Privacy and responsible deployment.}\quad
Persistent visual memory can also enable surveillance, behavioral profiling, and the reconstruction of individual activities from recorded observations. Retaining information across time increases the sensitivity of the resulting representations, particularly when observations include people, private environments, or personal belongings.

STaR-VL is trained on object-centric tasks in simulated environments. Its evaluation does not establish reliability for person-centric tracking or demographic fairness. Applications involving personal observations should incorporate explicit consent, appropriate retention policies, access controls, and evaluation on the intended population. Systems should also communicate uncertainty when the available history does not support a reliable answer.

\subsection{Future Work}

\noindent\textbf{Evidence sufficiency and reliable memory.}\quad
An important extension of visual-temporal memory is determining whether the available observations support a particular answer. Consider two histories in which an object occupies the same drawer at the beginning and end of an episode. In one history, the object remains in place. In the other, it is removed and subsequently returned. If the intermediate observation is missing, both histories may be consistent with the available visual evidence.

This setting suggests a paired evaluation in which the underlying event sequence is held fixed while the evidence required to answer a question is selectively removed. Related work on evidence-sensitive reasoning in clinical records uses paired examples to evaluate whether agents recognize when the available information no longer supports a requested answer~\citep{qiao2026ehrrobustgymbenchmarkingtrainingagents}. A corresponding evaluation for visual memory could measure both answer accuracy under sufficient observations and the frequency of unsupported predictions under incomplete histories.

Confidence-based hallucination detection provides another direction for studying these errors. Lowest Span Confidence~\citep{qiao2026lowestspanconfidencezeroshot} estimates localized uncertainty from a single generated response. Extending this idea to structured memory outputs would require defining confidence over individual answer fields, such as object identities, event counts, and timestamps. This would allow uncertainty to be evaluated against the specific temporal evidence required by each prediction.

\noindent\textbf{Adaptive observation selection.}\quad
The coverage results in Table~\ref{tab:coverage_control} suggest that additional observations recover part of the visual-memory gap. An alternative to uniformly increasing the number of frames is to allocate the observation budget according to changes in the scene. Learned frame selection, event-aware sampling, and token compression could help preserve brief but informative transitions while controlling the cost of processing long histories.

\noindent\textbf{Learning and evaluation.}\quad
The controlled comparisons in Appendix~\ref{app:followprotocol} provide a starting point for studying how training schedules interact with reward design and memory architecture. Further experiments could vary the order of individual capabilities while keeping the objectives and optimization schedule fixed. Extending these controls across backbone families and training seeds would help identify which aspects of the curriculum transfer most consistently.

ActiveBrain studies active cognition in embodied agents~\citep{fang2027activebrain}. This setting raises a question that fixed histories cannot answer: given a limited observation budget, when should an agent revisit a location rather than rely on memory? For example, an agent could check whether an object is still in a drawer before answering a question about its current location.

\section{Details of STaR-VL}

\subsection{Per-Adapter Capability-Aligned Reward Formulation}
\label{app:reward}

We provide the full specification of the three adapter-specific capability-aligned rewards used in STaR-VL, each designed to score the capability targeted by its adapter: the \textit{Perception Reward} $\mathcal{R}^{(\mathrm{P})}$ scores per-frame visual grounding; the \textit{Memory Reward} $\mathcal{R}^{(\mathrm{M})}$ scores temporal memory in isolation from perception (with symbolic ground-truth observations); and the \textit{Spatio-Temporal Reward} $\mathcal{R}^{(\mathrm{V})}$ scores cross-time spatial reasoning over visual sequences. Each reward is keyed by output structure type $\tau$ and selects a verifiable scoring function from a shared library of capability-aligned branches.

\noindent\textbf{Shared scoring library.}\quad
All three adapters draw from the same task-routed scoring library, each producing a scalar in $[0,1]$:
\begin{equation}
B(\hat{y}, y^{\star} \mid \tau) =
\begin{cases}
\mathrm{F1}(\hat{S}, S^{\star})                                                            & \tau \in \{\text{set}, \text{list}\} \\[4pt]
\mathrm{F1}(I(\hat D),I(D^\star)) & \tau=\text{inventory} \\[4pt]
\mathrm{F1}(\mathrm{keys}(\hat{D}), \mathrm{keys}(D^{\star}))                                & \tau = \text{dict\_keys} \\[4pt]
\dfrac{1}{|\mathcal{C}|} \sum_{c \in \mathcal{C}} \mathrm{IoU}(\hat{b}_c, b_c^{\star})       & \tau = \text{bbox} \\[8pt]
1 - \mathrm{NED}(\hat{p}, p^{\star})                                                        & \tau = \text{trajectory} \\[4pt]
\mathbf{1}[\hat{n} = n^{\star}]                                                             & \tau = \text{count} \\[4pt]
\max\!\bigl(0,\;1 - |\hat{d} - d^{\star}|/d^{\star}\bigr)                                   & \tau = \text{depth}
\end{cases}
\label{eq:reward_branches_app}
\end{equation}
where $\hat{S}, S^{\star}$ are predicted and reference sets; $\hat{D}, D^{\star}$ are dictionaries, scored on keys for relational recall or on normalized inventory values for QA-dict; $\hat{b}_c, b_c^{\star}$ are bounding boxes for category $c \in \mathcal{C}$; $\hat{p}, p^{\star}$ are symbolic trajectories evaluated by normalized edit distance ($\mathrm{NED}$); $\hat{n}, n^{\star}$ are counts; and $\hat{d}, d^{\star}$ are scalar depth values.

\noindent\textbf{Per-adapter rewards.}\quad
Each adapter targets a different capability and accordingly invokes a different subset of the scoring library:
\begin{align}
\mathcal{R}^{(\mathrm{P})}(\hat{y}, y^{\star} \mid \tau) &= B(\hat{y}, y^{\star} \mid \tau), \quad \tau \in \{\text{list}, \text{bbox}, \text{depth}, \text{count}\}, \label{eq:reward_p_app} \\
\mathcal{R}^{(\mathrm{M})}(\hat{y}, y^{\star} \mid \tau) &= B(\hat{y}, y^{\star} \mid \tau), \quad \tau \in \{\text{list}, \text{dict\_keys}, \text{inventory}, \text{bbox}\}, \label{eq:reward_m_app} \\
\mathcal{R}^{(\mathrm{V})}(\hat{y}, y^{\star} \mid \tau) &= B(\hat{y}, y^{\star} \mid \tau), \quad \tau \in \{\text{list}, \text{dict\_keys}, \text{inventory}, \text{bbox}\}. \label{eq:reward_v_app}
\end{align}
For QA-dict, $I(D)$ extracts the inventory, lowercases object types, strips surrounding whitespace and removes duplicates. For both stages, the QA-dict scoring function returns inventory F1 directly:
\begin{equation}
R_{\mathrm{total}}^{(s)}(\hat D,D^\star\mid\mathrm{QA\text{-}dict})
=\mathrm{F1}(I(\hat D),I(D^\star)),\qquad s\in\{\mathrm M,\mathrm V\}.
\label{eq:reward_total_app}
\end{equation}
Its maximum is 1. A top-level trajectory scorer does not automatically evaluate a trajectory nested inside a dictionary. The other task routes retain their type-specific scores. Controlled input substitutions and the seven-component extension are given in Appendix~\ref{app:rewardtest}.

\subsection{Per-Adapter Advantage and Reference Anchoring}
\label{app:advantage_ref}

This section consolidates the advantage estimators and reference-anchored regularizers used by all three adapters, organized to make their cross-stage differences explicit.

\noindent\textbf{Advantage estimators.}\quad
The three adapters use closely related but distinct advantage forms, chosen to match the variance and noise profile of each capability suite:
\begin{align}
A_k^{(\mathrm{P})} &= \frac{R^{(k)} - \mu_R}{\sigma_R + \epsilon}, \label{eq:adv_p_app} \\
A_t^{(\mathrm{M})} &= \mathrm{clip}\!\bigl(R^{(\mathrm{M})}(\hat{y}_t, y^{\star}_t \mid \tau(t)) - 0.5,\; -0.3,\; +0.5\bigr), \label{eq:adv_m_app} \\
A_t^{(\mathrm{V})} &= R^{(\mathrm{V})}(\hat{y}_t, y^{\star}_t \mid \tau(t)) - \bar{R}_{\tau(t)}^{\mathrm{EMA}}, \label{eq:adv_v_app}
\end{align}
where $\mu_R, \sigma_R$ are the mean and standard deviation of rewards within the $G$-sized sampled group at stage P, and $\bar{R}_{\tau(t)}^{\mathrm{EMA}}$ is a per-task exponential moving average baseline updated at every step at stage V. The clipping range $[-0.3, +0.5]$ at stage M caps the negative tail to prevent gradient collapse on early-training failures while preserving strong positive signals; the fixed baseline of $0.5$ keeps the advantage independent of the recent task mix. Per-task baselines further reduce gradient variance when reward magnitudes differ across capabilities, addressing a known limitation of group-only baselines in heterogeneous reward settings~\citep{zhou2026grpo_ustatistic}.

\noindent\textbf{Reference-anchored regularizers.}\quad
Let $d_t = \log \pi_{\mathrm{ref}}(\hat{y}_t \mid \cdot) - \log \pi_{\theta}(\hat{y}_t \mid \cdot)$ denote the per-token log-probability gap between the reference and policy. The three adapters apply different anchoring forms:
\begin{align}
\mathcal{R}_{\mathrm{ref}}^{(\mathrm{P})} &= \mathbb{E}_t\!\bigl[\exp(d_t) - d_t - 1\bigr], \label{eq:ref_p_app} \\
\mathcal{R}_{\mathrm{ref}}^{(\mathrm{M})} &= \mathbb{E}_t\!\bigl[d_t^{2}\bigr], \label{eq:ref_m_app} \\
\mathcal{R}_{\mathrm{ref}}^{(\mathrm{V})} &= \mathbb{E}_t\!\bigl[d_t^{2}\bigr] \;\text{ with } \pi_{\mathrm{ref}} = \pi_{\Theta_{\mathrm{ref}}}. \label{eq:ref_v_app}
\end{align}
Eq.~\eqref{eq:ref_p_app} is the unbiased KL estimator, $\mathbb{E}_{\pi_\theta}\!\bigl[\exp(d) - d - 1\bigr] = \mathrm{KL}(\pi_{\theta} \,\|\, \pi_{\mathrm{ref}})$. Eqs.~\eqref{eq:ref_m_app}--\eqref{eq:ref_v_app} use the squared log-probability surrogate, which (i) vanishes at $\pi_\theta = \pi_{\mathrm{ref}}$, (ii) produces gradients that pull the policy back toward the reference, and (iii) is computationally simpler and numerically more stable than the $\exp(d)$ form on long generated sequences. We adopt the simpler L2 surrogate at stages M and V because their LoRA-constrained, longer-output settings make the asymptotic difference negligible while avoiding $\exp$ overflow on heavy-tailed log-ratio samples. At stage V, the reference $\pi_{\Theta_{\mathrm{ref}}}$ is the merged adapter policy of Eq.~\eqref{eq:v_merge_app}, not the pretrained backbone.

\subsection{Perceptual Grounding: Training Objective Details}
\label{app:p_objective}

This section provides the full SFT and RL objective details for the Perceptual Grounding adapter $\Delta_{\mathrm{P}}$ summarized in Sec.~\ref{sec:perceptual_grounding}.

\noindent\textbf{SFT objective.}\quad
SFT for $\Delta_{\mathrm{P}}$ uses the autoregressive negative log-likelihood:
\begin{equation}
\mathcal{L}_{\mathrm{SFT}}^{(\mathrm{P})} = -\sum_{i=1}^{|y^{\star}|} \log \pi_{\theta}(y_i^{\star} \mid x, q, y^{\star}_{<i}).
\label{eq:p_sft_app}
\end{equation}

\noindent\textbf{Group-relative advantages.}\quad
For GRPO, we sample $G$ predictions per prompt, compute capability-aligned rewards $R^{(k)} = \mathcal{R}^{(\mathrm{P})}(\hat{y}^{(k)}, y^{\star} \mid \tau)$ via Eq.~\eqref{eq:reward_p_app}, and normalize them into group-relative advantages $A_k$ as in Eq.~\eqref{eq:adv_p_app}. These advantages are plugged into Eq.~\eqref{eq:p_rl} of the main paper.

\subsection{Recurrent Memory Module \texorpdfstring{$M_{\phi}$}{Mφ} and Prompting Modes}
\label{app:memory_module}

This section provides the architectural details of the recurrent memory module $M_{\phi}$ summarized in Sec.~\ref{sec:text_memory}, including the attention pooling, GRU recurrence, token projection, and the three prompting modes used at training and inference time.

\noindent\textbf{Attention pooling and recurrent update.}\quad
Let $x_t \in \mathbb{R}^{L_t \times d}$ denote the token embeddings of the symbolic observation at time $t$, and $h_{t-1} \in \mathbb{R}^{d_h}$ the previous recurrent state. We first apply attention pooling with a learnable query $q \in \mathbb{R}^{d}$:
\begin{align}
\alpha_t &= \mathrm{softmax}\!\left(\frac{q^{\top} x_t^{\top}}{\sqrt{d}}\right), \label{eq:mm_attn_app} \\
\tilde{x}_t &= \sum_{i=1}^{L_t} \alpha_{t,i} x_{t,i}. \label{eq:mm_pool_app}
\end{align}
The pooled representation updates the recurrent state via GRU and is augmented with a learnable temporal embedding $\tau_t$:
\begin{equation}
h_t=\mathrm{GRU}(\mathrm{LN}(\tilde{x}_t),h_{t-1}),\qquad \hat h_t=h_t+\tau_t.
\label{eq:mm_gru_time_app}
\end{equation}

\noindent\textbf{Memory-token projection.}\quad
The recurrent state is projected into $K$ virtual memory tokens via a per-slot linear projection:
\begin{equation}
M_t = \left[ W_k\, \phi(\hat{h}_t) + b_k \right]_{k=1}^{K} \in \mathbb{R}^{K \times d},
\label{eq:mm_proj_app}
\end{equation}
where $\phi(\cdot)$ is the shared affine map followed by a Gaussian error linear unit (GELU) and $\{W_k, b_k\}_{k=1}^{K}$ are learnable per-slot parameters.

\noindent\textbf{Prompting modes.}\quad
Text-conditioned Memory supports three prompting modes for the input context $z_t$ of the LoRA-adapted policy, depending on whether the model conditions on the raw observation history, the compressed memory tokens, or both:
\begin{align}
z_t^{\mathrm{lora}} &= [\text{OBS-HISTORY}] \oplus q_t, \label{eq:m_lora_mode_app} \\
z_t^{\mathrm{mm}}   &= [M_t] \oplus q_t, \label{eq:m_mm_mode_app} \\
z_t^{\mathrm{hyb}}  &= [M_t] \oplus [\text{OBS-HISTORY}] \oplus q_t. \label{eq:m_hybrid_mode_app}
\end{align}
The hybrid mode is the default configuration during $\Delta_{\mathrm{M}}$ training.

\noindent\textbf{Output slots and time indices.} The three-adapter system specifies $K=64$ output tokens. In the single-adapter control (Appendix~\ref{app:followprotocol}), the RMM has a 1,024-dimensional state and $K=4$ output heads. Its 64 time indices address the temporal embedding table; the output prefix has four tokens. The learned transformation $\phi$ is an affine projection followed by GELU; each head adds its own bias and a learned slot offset. There is no separate preassigned object or time step for each slot.

\subsection{Text-Conditioned Memory: Training Objective Details}
\label{app:m_objective}

This section provides the SFT and RL objective details for $\Delta_{\mathrm{M}}$ summarized in Sec.~\ref{sec:text_memory}.

\noindent\textbf{SFT objective.}\quad
The SFT loss for $\Delta_{\mathrm{M}}$ takes the same autoregressive form as Eq.~\eqref{eq:p_sft_app}, with the input $x$ substituted by $z_t$ from one of the three prompting modes (Eqs.~\eqref{eq:m_lora_mode_app}--\eqref{eq:m_hybrid_mode_app}).

\noindent\textbf{Clipped fixed-baseline advantage.}\quad
Stage M uses a fixed-baseline advantage with clipping (Eq.~\eqref{eq:adv_m_app}). The fixed baseline of $0.5$ keeps the advantage independent of the recent task mix, and the clip range $[-0.3, +0.5]$ caps the negative tail to prevent gradient collapse on early-training failures while preserving strong positive signals.

\noindent\textbf{$\Delta_{\mathrm{M}}$-specific stabilization.}\quad
Two heuristics stabilize $\Delta_{\mathrm{M}}$ training. \textbf{(i) Answer-prefix policy gradient.} Policy-gradient terms are restricted to the first $N_{\mathrm{prefix}} = 30$ generated tokens (the JSON answer prefix), avoiding noisy long-tail token gradients on whitespace and trailing structure tokens that are unrewarded:
\begin{equation}
\mathcal{L}_{\mathrm{P\text{-}loss}}^{(\mathrm{M})} = -A_t \cdot \frac{1}{N_{\mathrm{prefix}}}\sum_{i=1}^{N_{\mathrm{prefix}}} \log \pi_{\theta}(\hat{y}_{t,i} \mid z_t, \hat{y}_{t,<i}).
\label{eq:m_pg_app}
\end{equation}
\textbf{(ii) Skip-on-failure update.} Updates are skipped when the squared log-probability gap $\mathcal{R}_{\mathrm{ref}}^{(\mathrm{M})}$ exceeds a threshold $\tau_{\mathrm{KL}}$ \emph{and} reward is zero, preventing further drift on already-failed examples whose gradients are dominated by reference-anchoring noise rather than capability signal:
\begin{equation}
\mathrm{skip\_update} = \mathbb{1}\!\left[\mathcal{R}_{\mathrm{ref}}^{(\mathrm{M})} > \tau_{\mathrm{KL}} \;\wedge\; R^{(\mathrm{M})} = 0\right].
\label{eq:m_skip_app}
\end{equation}

\noindent\textbf{Reference penalty.}\quad
The squared log-probability reference penalty $\mathcal{R}_{\mathrm{ref}}^{(\mathrm{M})}$ is given by Eq.~\eqref{eq:ref_m_app}. Combining Eqs.~\eqref{eq:m_pg_app} and \eqref{eq:ref_m_app} recovers Eq.~\eqref{eq:m_rl} of the main paper.

\subsection{Visual Spatio-Temporal Memory: Construction Details}
\label{app:v_construction}

This section provides the adapter-composition, visual-context construction, and SFT objective details for $\Delta_{\mathrm{V}}$ summarized in Sec.~\ref{sec:visual_memory}.

\noindent\textbf{Adapter merging and reference policy.}\quad
Let $\Theta_0$ denote the pretrained backbone, $\Delta_{\mathrm{P}}$ the Perceptual Grounding adapter, and $\Delta_{\mathrm{M}}$ the Text-conditioned Memory adapter. We merge the previously learned adapters into the base model:
\begin{equation}
\Theta_{\mathrm{ref}} = \mathrm{Merge}(\Theta_0, \Delta_{\mathrm{P}}, \Delta_{\mathrm{M}}),
\label{eq:v_merge_app}
\end{equation}
which serves as both the initialization and the reference policy for $\Delta_{\mathrm{V}}$. We then attach a new trainable adapter $\Delta_{\mathrm{V}}$ and optimize only this adapter:
\begin{equation}
\Theta^{(\mathrm{V})} = \Theta_{\mathrm{ref}} \oplus \Delta_{\mathrm{V}}.
\label{eq:v_param_app}
\end{equation}

\noindent\textbf{Per-task EMA advantage.}\quad
Stage V uses a per-task EMA-baseline advantage (Eq.~\eqref{eq:adv_v_app}). The EMA baseline $\bar{R}_{\tau(t)}^{\mathrm{EMA}}$ is updated at every step with smoothing factor $\alpha_{\mathrm{EMA}}$:
\begin{equation}
\bar{R}_{\tau(t)}^{\mathrm{EMA}} \leftarrow \alpha_{\mathrm{EMA}} \cdot \bar{R}_{\tau(t)}^{\mathrm{EMA}} + (1 - \alpha_{\mathrm{EMA}}) \cdot R^{(\mathrm{V})}.
\label{eq:v_ema_update_app}
\end{equation}
Per-task baselines reduce gradient variance when reward magnitudes differ across the four V-stage tasks, addressing a known limitation of group-only baselines in heterogeneous reward settings~\citep{zhou2026grpo_ustatistic}.

\noindent\textbf{Visual temporal context.}\quad
For each query at time step $t$, we construct a bounded visual history:
\begin{equation}
V_{\le t} = \{I_{s_1}, I_{s_2}, \dots, I_{s_B}\},
\label{eq:v_context_app}
\end{equation}
where $I_{s_j}$ are frames sampled from the episode history within an image budget $B$. Each frame is paired with an explicit temporal tag (e.g., \texttt{[Time 0]}, \texttt{[Time t]}) to preserve temporal ordering in the multi-image prompt.

\noindent\textbf{SFT objective.}\quad
Under teacher forcing, $\Delta_{\mathrm{V}}$ uses the same structured-generation objective as Text-conditioned Memory:
\begin{equation}
\mathcal{L}_{\mathrm{SFT}}^{(\mathrm{V})} = -\sum_{i=1}^{|y_t^{\star}|} \log \pi_{\Theta^{(\mathrm{V})}}(y_{t,i}^{\star} \mid V_{\le t}, q_t, y_{t,<i}^{\star}).
\label{eq:v_sft_app}
\end{equation}
The corresponding RL objective in the main paper (Eq.~\eqref{eq:v_rl}) uses the reference penalty $\mathcal{R}_{\mathrm{ref}}^{(\mathrm{V})}$ defined in Eq.~\eqref{eq:ref_v_app}, anchored to the merged $\Theta_{\mathrm{ref}}$.

\section{Additional Experiments}

\subsection{Evaluation Setup Reference}
\label{sec:setup_appendix}
Table~\ref{tab:capability_reward} maps capabilities to SpaMEM tasks and external benchmarks. Appendix~\ref{app:reward} defines the reward for each target type. Table~\ref{tab:model_naming} describes adapter configurations.
\begin{table}[h]
\begin{minipage}[t]{0.62\linewidth}
\centering
\captionof{table}{\footnotesize Capability-to-task mapping across SpaMEM and OOD benchmarks.}
\label{tab:capability_reward}
\scriptsize
\setlength{\tabcolsep}{4pt}
\renewcommand{\arraystretch}{0.95}
{\svtable\begin{tabular}{l l c c c c}\hline
\rowcolor{svstripe}\svheader{\textbf{Cap.}} & \svheader{\textbf{SpaMEM}} & \svheader{\textbf{Ego}} & \svheader{\textbf{MMB}} & \svheader{\textbf{VSI}} & \svheader{\textbf{Temp}} \\
\arrayrulecolor{svrule}\hline
\rowcolor{white}\svlabel{svink}{\textsc{Recall}} & SOR, LOR & QA &  &  &  \\
\rowcolor{tabGray}\svlabel{svink}{\textsc{Locate}} & VGL, TL &  & Loc.; Rel. &  &  \\
\rowcolor{white}\svlabel{svink}{\textsc{Track}} & RSR, STT &  &  & Ord. & Ord. \\
\rowcolor{tabGray}\svlabel{svink}{\textsc{Detect}} & SED$^{+/-}$ &  & Rel. & Cnt. &  \\
\rowcolor{white}\svlabel{svink}{\textsc{Accumulate}} & CSR$^{+/-}$ &  &  & Dist. & Act. \\
\arrayrulecolor{svink}\hline\end{tabular}}
\par\vspace{4pt}
{\scriptsize\itshape
Datasets: SpaMEM~\citep{liao2026spamem}, EgoSchema~\citep{mangalam2023egoschema},
MMBench~\citep{liu2024mmbench}, VSI-Bench~\citep{yang2025vsibench}, TempCompass~\citep{liu2024tempcompass}.
Tasks: QA (question answering), Loc. (localization), Rel. (relation),
Ord. (ordering), Cnt. (counting), Dist. (distance), Act. (action).}\end{minipage}\hfill
\begin{minipage}[t]{0.36\linewidth}
\centering
\captionof{table}{\footnotesize STaR-VL naming scheme.}
\label{tab:model_naming}
\scriptsize
\setlength{\tabcolsep}{3pt}
\renewcommand{\arraystretch}{0.92}
{\svtable\begin{tabular}{ll}\hline
\rowcolor{svstripe}\svheader{\textbf{Name}} & \svheader{\textbf{Meaning}} \\
\arrayrulecolor{svrule}\hline
\rowcolor{white}\svlabel{svink}{PMV} & full: $\Delta_{\mathrm{P}}, \Delta_{\mathrm{M}}, \Delta_{\mathrm{V}}$ all RL \\
\rowcolor{tabGray}\svlabel{svink}{PMv} & $\Delta_{\mathrm{P}}, \Delta_{\mathrm{M}}$ RL; $\Delta_{\mathrm{V}}$ SFT \\
\rowcolor{white}\svlabel{svink}{pmv} & all SFT only \\
\rowcolor{tabGray}\svlabel{svink}{pm} & $\Delta_{\mathrm{P}}, \Delta_{\mathrm{M}}$ SFT only \\
\rowcolor{white}\svlabel{svink}{P/M/V} & single RL adapter \\
\arrayrulecolor{svink}\hline\end{tabular}}
\par\vspace{4pt}
{\scriptsize\itshape
Strings over $\{P, M, V\}$ denote adapters $\{\Delta_{\mathrm{P}}, \Delta_{\mathrm{M}}, \Delta_{\mathrm{V}}\}$;
uppercase = SFT+RL, lowercase = SFT only.}
\end{minipage}
\end{table}

\noindent\textbf{Data split and objectives.}\quad
The training houses contain 6,011 queries, and Held-out Set~1 contains 2,742. The respective totals of 22,592 and 10,304 stored image files include auxiliary modalities; selected and repeated RGB inputs depend on the loader. Appendix~\ref{app:houses} gives the counting unit and house split. Within each stage, SFT and RL draw from the same underlying examples; stage-specific routing and representation changes follow the method specification. Stage P trains the perception adapter, stage M trains the memory adapter and recurrent memory module, and stage V starts from the merged P/M adapters and optimizes its visual adapter.

\noindent\textbf{Visual and symbolic histories.}\quad
The main STaR-VL-3B and 7B visual runs use $B=3$ and $B=2$ frames, respectively. Visual history is uniformly subsampled and paired with explicit temporal tags. Symbolic history is a ground-truth scene-state representation and may cover a longer history. Accordingly, cross-regime comparisons do not enforce identical information content. The $B=3,5,8,16$ visual sweep and a full-history versus five-step symbolic control are reported in Appendix~\ref{app:controls}.

\noindent\textbf{Inference and controls.}\quad
We use greedy decoding and score parsing failures as zero. We test a structured memory-table prompt on both 3B models and six wrappers on the unadapted model (Appendix~\ref{app:controls}). The STaR-VL sweep compares the training prompt with five variants (Table~\ref{tab:prompt_variants}). Matched memory controls share episodes, prompts, history budgets, parsers and aggregation. Cross-family comparisons are descriptive because interfaces and input representations differ.

\subsection{Per-Frame Perception Results}
\label{sec:p_results}

The P-score combines object identification (SOR), grounding (VGL), relative spatial relations (RSR), and counting. We average category (CC) and instance (IC) counts before weighting the four capabilities equally: $P=(\mathrm{SOR}+\mathrm{VGL}+\mathrm{RSR}+(\mathrm{CC}+\mathrm{IC})/2)/4$. Table~\ref{tab:p_results} compares STaR-VL-3B against three proprietary models, eight open-source VLMs spanning 3B to 235B parameters, and five multimodal baselines built on alternative backbones. We report two STaR-VL variants: \textbf{STaR-VL-3B-P} ($\Delta_{\mathrm{P}}$ trained with SFT followed by GRPO) and \textbf{STaR-VL-3B-p} (SFT only, no RL).

\noindent\textbf{Perception results.} STaR-VL-3B-P scores 50.4 on this four-capability average, compared with 11.7 for the unadapted backbone and 36.2 for the highest-scoring unadapted comparator. Its largest advantage over these comparators is in listing objects on a receptacle (SOR): 97.4 versus 52.5. For visual grounding, it scores 13.7; Qwen3-VL-235B and Qwen2.5-VL-72B score 30.7 and 25.7, respectively. On the left/right relation task (RSR), STaR-VL-3B-P scores 70.4.

\noindent\looseness=1\relax\textbf{Effect of RL after SFT.} Relative to SFT alone, adding GRPO raises P-score from 46.7 to 50.4. The gains are 5.5 points for SOR, 3.1 for VGL, 4.0 for RSR, 2.2 for CC and 1.7 for IC. We report depth separately because scores are already high across most models, ranging from 89 to 100. STaR-VL-3B-P scores 1.2 points below its unadapted backbone.

\begin{table*}[t]
\centering
\scriptsize
\caption{Perception-centric spatial reasoning evaluation (P-score regime). The two counts form one capability: for STaR-VL-3B-P their mean is 19.9, giving $(97.4+13.7+70.4+19.9)/4=50.35$, or 50.4. All metrics are scaled to $[0,100]$. Best result in each column is in bold and second-best is underlined.}
\label{tab:p_results}
\setlength{\tabcolsep}{2.2pt}
\renewcommand{\arraystretch}{1.08}

\begin{adjustbox}{max width=0.995\textwidth,center}
{\svtable\begin{tabular}{
p{4.65cm}
*{5}{>{\centering\arraybackslash}p{1.22cm}}
>{\centering\arraybackslash}p{1.22cm}
}\hline
\rowcolor{svstripe}\multirow{2}{*}{\textbf{Model}} & \multicolumn{1}{c}{\color{tabBlue}\bfseries \textbf{Identify}} & \multicolumn{1}{c}{\color{tabBlue}\bfseries \textbf{Localize}} & \multicolumn{1}{c}{\color{tabBlue}\bfseries \textbf{Relate}} & \multicolumn{2}{c}{\color{tabGreen}\bfseries \textbf{Count}} & \multirow{2}{*}{\textbf{P-score}} \\
 & \svheader{\textbf{SOR}} & \svheader{\textbf{VGL}} & \svheader{\textbf{RSR}} & \svheader{\textbf{CC}} & \svheader{\textbf{IC}} &  \\
\arrayrulecolor{svrule}\hline
\rowcolor{svstripe}\multicolumn{7}{l}{\color{svmuted}\bfseries \textit{Proprietary Models}} \\
\rowcolor{white}\svlabel{svink}{ChatGPT-5.4~\citeyearpar{openai2026gpt54}} & 41.8 & 18.0 & 53.9 & 22.2 & \svsecond{31.3} & \cellcolor{svsoftblue}35.1 \\
\rowcolor{tabGray}\svlabel{svink}{ChatGPT-4o~\citeyearpar{openai2024gpt4o}} & 39.9 & 12.8 & 49.4 & 18.2 & 23.9 & \cellcolor{svstripe}30.8 \\
\rowcolor{white}\svlabel{svink}{Gemini-2.5-flash~\citeyearpar{doshi2025gemini25flash}} & 40.9 & 8.1 & 50.3 & 26.1 & \svbest{36.4} & \cellcolor{svsoftblue}32.6 \\
\rowcolor{svstripe}\multicolumn{7}{l}{\color{svmuted}\bfseries \textit{Open-source Models}} \\
\rowcolor{white}\svlabel{tabPurple}{Qwen3-VL-235B-a22b-Instruct~\citeyearpar{qwen3vl2025}} & 42.4 & \svbest{30.7} & 47.4 & 23.9 & 25.0 & \cellcolor{svsoftblue}36.2 \\
\rowcolor{tabGray}\svlabel{tabPurple}{Qwen3-VL-32B-Instruct~\citeyearpar{qwen3vl2025}} & 40.5 & 10.4 & 46.6 & 16.5 & 17.6 & \cellcolor{svstripe}28.6 \\
\rowcolor{white}\svlabel{tabPurple}{Qwen3-VL-8B-Instruct~\citeyearpar{qwen3vl2025}} & 29.5 & 6.1 & 10.6 & 25.0 & 16.5 & \cellcolor{svsoftblue}16.7 \\
\rowcolor{tabGray}\svlabel{tabPurple}{Qwen2.5-VL-72B-Instruct~\citeyearpar{bai2025qwen25vl}} & 48.3 & \svsecond{25.7} & 48.7 & 22.7 & 18.2 & \cellcolor{svstripe}35.8 \\
\rowcolor{white}\svlabel{tabPurple}{Qwen2.5-VL-32B-Instruct~\citeyearpar{bai2025qwen25vl}} & 32.4 & 8.3 & 45.1 & \svsecond{31.3} & 22.7 & \cellcolor{svsoftblue}28.2 \\
\rowcolor{tabGray}\svlabel{tabPurple}{Qwen2.5-Omni-7B~\citeyearpar{xu2025qwen25omni}} & 52.5 & 10.2 & 33.2 & 16.5 & 15.9 & \cellcolor{svstripe}28.0 \\
\rowcolor{white}\svlabel{tabPurple}{Qwen2.5-VL-7B-Instruct~\citeyearpar{bai2025qwen25vl}} & 39.4 & 5.5 & 8.3 & 19.3 & 9.1 & \cellcolor{svsoftblue}16.9 \\
\rowcolor{tabGray}\svlabel{tabPurple}{Qwen2.5-VL-3B-Instruct~\citeyearpar{bai2025qwen25vl}} & 26.4 & 1.2 & 2.4 & 14.2 & 19.3 & \cellcolor{svstripe}11.7 \\
\rowcolor{white}\svlabel{tabPurple}{LLaVA-Interleave-Qwen-7B~\citeyearpar{li2024llavainterleave}} & 33.5 & 6.8 & 12.3 & 5.0 & 10.2 & \cellcolor{svsoftblue}15.1 \\
\rowcolor{tabGray}\svlabel{svink}{LLaVA-v1.6-Mistral-7B~\citeyearpar{liu2024llavanext}} & 37.8 & 6.6 & 9.7 & 30.7 & 11.9 & \cellcolor{svstripe}18.9 \\
\rowcolor{white}\svlabel{tabPurple}{LLaVA-OneVision-Qwen2-7B~\citeyearpar{li2024llavaonevision}} & 27.7 & 7.2 & 11.7 & 15.4 & 18.2 & \cellcolor{svsoftblue}15.9 \\
\rowcolor{tabGray}\svlabel{tabBlue}{InternVL3.5-8B~\citeyearpar{wang2025internvl35}} & 37.9 & 7.4 & 24.2 & 12.6 & 21.6 & \cellcolor{svstripe}21.7 \\
\rowcolor{white}\svlabel{tabBlue}{InternVL3-8B~\citeyearpar{zhu2025internvl3}} & 34.6 & 10.1 & 23.4 & \svbest{32.1} & 17.6 & \cellcolor{svsoftblue}23.2 \\
\rowcolor{tabSea}\multicolumn{7}{l}{\color{tabGreen}\bfseries \textit{Ours}} \\
\rowcolor{svmint}\svlabel{tabGreen}{STaR-VL-3B-P} & \svbest{97.4} & 13.7 & \svbest{70.4} & 21.0 & 18.8 & \cellcolor{svsea}\svbest{50.4} \\
\rowcolor{tabSea}\svlabel{tabGreen}{STaR-VL-3B-p} & \svsecond{91.9} & 10.6 & \svsecond{66.4} & 18.8 & 17.1 & \cellcolor{svsea}\svsecond{46.7} \\
\arrayrulecolor{svink}\hline\end{tabular}}
\end{adjustbox}
\end{table*}

\subsection{Performance-Gap Analysis}
\label{sec:modality_gap}
The P, M, and V evaluations probe per-frame perception, symbolic-history queries, and visual-history queries. Tables~\ref{tab:gap_pv} and~\ref{tab:gap_mv} collect the corresponding reported differences. Symbolic histories contain ground-truth scene state, including bounding-box information, while visual histories require extracting that state from bounded RGB observations. Section~\ref{sec:m_results} describes how the input and checkpoint choices affect the gap.


\begin{table}[ht]
\centering
\scriptsize
\caption{\textbf{Perception-to-memory gap} on the two tasks (SOR, RSR) that share a definition between the P-score (perception) and V-score (multi-frame visual memory) suites. $\Delta_{\text{P-V}}$ is computed as P~$-$~V on each task. A large positive gap indicates that the model can identify objects or relations from a perception-only input but loses that capability under a multi-frame temporal-memory query. The STaR-VL row pairs STaR-VL-3B-P (perception adapter) against STaR-VL-3B (Full) (perception$+$memory$+$visual fusion). Best (smallest) gap per task in bold.}
\label{tab:gap_pv}
\setlength{\tabcolsep}{3pt}
\renewcommand{\arraystretch}{1.08}
{\svtable\begin{tabular}{p{4.15cm}*{6}{>{\centering\arraybackslash}p{1.24cm}}}\hline
\rowcolor{svstripe}\multirow{2}{*}{\textbf{Model}} & \multicolumn{3}{c}{\color{tabBlue}\bfseries \textbf{SOR (Recall)}} & \multicolumn{3}{c}{\color{tabGreen}\bfseries \textbf{RSR (Spatial relation)}} \\
 & \svheader{P} & \svheader{V (SOR-M)} & \svheader{$\Delta_{\text{P-V}}$} & \svheader{P} & \svheader{V (RSR-M)} & \svheader{$\Delta_{\text{P-V}}$} \\
\arrayrulecolor{svrule}\hline
\rowcolor{svstripe}\multicolumn{7}{l}{\color{svmuted}\bfseries \textit{Proprietary Models}} \\
\rowcolor{white}\svlabel{svink}{ChatGPT-5.4~\citeyearpar{openai2026gpt54}} & 41.8 & 19.1 & +22.7 & 53.9 & 38.4 & +15.5 \\
\rowcolor{tabGray}\svlabel{svink}{ChatGPT-4o~\citeyearpar{openai2024gpt4o}} & 39.9 & 18.4 & +21.5 & 49.4 & 35.5 & +13.9 \\
\rowcolor{white}\svlabel{svink}{Gemini-2.5-flash~\citeyearpar{doshi2025gemini25flash}} & 40.9 & 14.4 & +26.5 & 50.3 & 37.6 & +12.7 \\
\rowcolor{svstripe}\multicolumn{7}{l}{\color{svmuted}\bfseries \textit{Open-source Models}} \\
\rowcolor{white}\svlabel{tabPurple}{Qwen3-VL-235B~\citeyearpar{qwen3vl2025}} & 42.4 & 17.0 & +25.4 & 47.4 & 37.7 & \phantom{+}+9.7 \\
\rowcolor{tabGray}\svlabel{tabPurple}{Qwen3-VL-32B~\citeyearpar{qwen3vl2025}} & 40.5 & 29.4 & +11.1 & 46.6 & 35.6 & +11.0 \\
\rowcolor{white}\svlabel{tabPurple}{Qwen3-VL-8B~\citeyearpar{qwen3vl2025}} & 29.5 & \phantom{+}1.7 & +27.8 & 10.6 & \phantom{+}2.2 & \phantom{+}+8.4 \\
\rowcolor{tabGray}\svlabel{tabPurple}{Qwen2.5-VL-72B~\citeyearpar{bai2025qwen25vl}} & 48.3 & 18.4 & +29.9 & 48.7 & 40.9 & \phantom{+}+7.8 \\
\rowcolor{white}\svlabel{tabPurple}{Qwen2.5-VL-32B~\citeyearpar{bai2025qwen25vl}} & 32.4 & 19.2 & +13.2 & 45.1 & 38.4 & \phantom{+}+6.7 \\
\rowcolor{tabGray}\svlabel{tabPurple}{Qwen2.5-Omni-7B~\citeyearpar{xu2025qwen25omni}} & 52.5 & \phantom{+}4.9 & +47.6 & 33.2 & 28.1 & \phantom{+}+5.1 \\
\rowcolor{white}\svlabel{tabPurple}{Qwen2.5-VL-7B~\citeyearpar{bai2025qwen25vl}} & 39.4 & \phantom{+}2.0 & +37.4 & \phantom{+}8.3 & \phantom{+}0.4 & \phantom{+}+7.9 \\
\rowcolor{tabGray}\svlabel{tabPurple}{Qwen2.5-VL-3B~\citeyearpar{bai2025qwen25vl}} & 26.4 & \textcolor{black}{18} & \textcolor{black}{+8.4} & 2.4 & \textcolor{black}{0} & \textcolor{black}{+2.4} \\
\rowcolor{white}\svlabel{tabPurple}{LLaVA-Interleave-Qwen-7B~\citeyearpar{li2024llavainterleave}} & 33.5 & \phantom{+}0.9 & +32.6 & 12.3 & \phantom{+}1.8 & +10.5 \\
\rowcolor{tabGray}\svlabel{svink}{LLaVA-v1.6-Mistral-7B~\citeyearpar{liu2024llavanext}} & 37.8 & \phantom{+}1.6 & +36.2 & \phantom{+}9.7 & \phantom{+}1.2 & \phantom{+}+8.5 \\
\rowcolor{white}\svlabel{tabPurple}{LLaVA-OneVision-Qwen2-7B~\citeyearpar{li2024llavaonevision}} & 27.7 & \phantom{+}0.3 & +27.4 & 11.7 & \phantom{+}1.8 & \phantom{+}+9.9 \\
\rowcolor{tabGray}\svlabel{tabBlue}{InternVL3.5-8B~\citeyearpar{wang2025internvl35}} & 37.9 & 14.0 & +23.9 & 24.2 & \phantom{+}6.4 & +17.8 \\
\rowcolor{white}\svlabel{tabBlue}{InternVL3-8B~\citeyearpar{zhu2025internvl3}} & 34.6 & 20.4 & +14.2 & 23.4 & 15.3 & \phantom{+}+8.1 \\
\rowcolor{tabSea}\multicolumn{7}{l}{\color{tabGreen}\bfseries \textit{Ours}} \\
\rowcolor{svmint}\svlabel{tabGreen}{STaR-VL-3B (P~/~Full)} & \textbf{97.4} & \textbf{98.5} & \textbf{$-$1.1} & \textbf{70.4} & \textbf{54.3} & +16.1 \\
\arrayrulecolor{svink}\hline\end{tabular}}
\end{table}


\begin{table}[ht]
\centering
\scriptsize
\caption{\textbf{Symbolic--visual differences.} Task columns show M$-$V and the final column subtracts the displayed aggregate scores. For Qwen2.5-VL-3B the aggregate difference is $42.6-21.85\approx20.8$; the task differences use the displayed component scores in Table~\ref{tab:vm_results}. STaR-VL compares its memory and full visual configurations ($61.4$ versus $47.6$). These are descriptive comparisons with different coverage and state information; a small difference can coexist with low absolute performance.}
\label{tab:gap_mv}
\setlength{\tabcolsep}{2pt}
\renewcommand{\arraystretch}{1.08}
\begin{adjustbox}{width=\linewidth}{\svtable\begin{tabular}{l*{11}{c}}\hline
\rowcolor{svstripe}\svheader{\textbf{Model}} & \svheader{SOR-M} & \svheader{LOR} & \svheader{VGL-M} & \svheader{TL} & \svheader{RSR-M} & \svheader{STT} & \svheader{SED+} & \svheader{SED$-$} & \svheader{CSR+} & \svheader{CSR$-$} & \svtotal{\textbf{$\Delta$ score}} \\
\arrayrulecolor{svrule}\hline
\rowcolor{svstripe}\multicolumn{12}{l}{\color{svmuted}\bfseries \textit{Proprietary Models}} \\
\rowcolor{white}\svlabel{svink}{ChatGPT-5.4~\citeyearpar{openai2026gpt54}} & +80.8 & \textbf{+0.1} & +7.9 & +19.4 & +54.6 & +3.7 & +9.9 & +13.2 & +1.1 & +4.6 & \cellcolor{svsoftblue}+19.5 \\
\rowcolor{tabGray}\svlabel{svink}{ChatGPT-4o~\citeyearpar{openai2024gpt4o}} & +60.4 & +30.9 & +3.3 & +23.3 & +57.5 & +30.4 & +23.5 & +8.7 & +19.3 & +24.1 & \cellcolor{svstripe}+28.1 \\
\rowcolor{white}\svlabel{svink}{Gemini-2.5-flash~\citeyearpar{doshi2025gemini25flash}} & +84.5 & +7.6 & +0.9 & \textbf{+8.8} & +55.4 & +2.2 & \textbf{+2.7} & \textbf{+1.8} & \textbf{+0.6} & +1.8 & \cellcolor{svsoftblue}+16.6 \\
\rowcolor{svstripe}\multicolumn{12}{l}{\color{svmuted}\bfseries \textit{Open-source Models}} \\
\rowcolor{white}\svlabel{tabPurple}{Qwen3-VL-235B~\citeyearpar{qwen3vl2025}} & +82.6 & +53.9 & +22.3 & +40.7 & +54.9 & +21.0 & +21.6 & +12.8 & +33.3 & +20.0 & \cellcolor{svsoftblue}+36.3 \\
\rowcolor{tabGray}\svlabel{tabPurple}{Qwen3-VL-32B~\citeyearpar{qwen3vl2025}} & +70.3 & +55.9 & +0.9 & +23.8 & +57.0 & +30.4 & +23.7 & +19.0 & +42.6 & +28.4 & \cellcolor{svstripe}+35.2 \\
\rowcolor{white}\svlabel{tabPurple}{Qwen3-VL-8B~\citeyearpar{qwen3vl2025}} & +88.1 & +81.4 & +2.7 & +78.6 & +40.7 & \textbf{+0.0} & +72.8 & +69.2 & +36.5 & +45.5 & \cellcolor{svsoftblue}+51.6 \\
\rowcolor{tabGray}\svlabel{tabPurple}{Qwen2.5-VL-72B~\citeyearpar{bai2025qwen25vl}} & +81.2 & +33.9 & +17.5 & +30.8 & +52.1 & +27.5 & +22.0 & +22.8 & +21.4 & +19.2 & \cellcolor{svstripe}+32.8 \\
\rowcolor{white}\svlabel{tabPurple}{Qwen2.5-VL-32B~\citeyearpar{bai2025qwen25vl}} & +79.1 & +9.7 & +0.2 & +29.6 & +56.5 & +24.6 & +16.7 & +16.2 & +1.1 & +5.2 & \cellcolor{svsoftblue}+23.8 \\
\rowcolor{tabGray}\svlabel{tabPurple}{Qwen2.5-Omni-7B~\citeyearpar{xu2025qwen25omni}} & +82.4 & +45.8 & +3.3 & +8.5 & +62.8 & +1.1 & +21.4 & +3.2 & +36.1 & +22.9 & \cellcolor{svstripe}+28.7 \\
\rowcolor{white}\svlabel{tabPurple}{Qwen2.5-VL-7B~\citeyearpar{bai2025qwen25vl}} & +84.6 & +79.7 & +1.3 & +70.4 & +25.4 & \textbf{+0.0} & +59.1 & +56.1 & +33.8 & +45.3 & \cellcolor{svsoftblue}+45.5 \\
\rowcolor{tabGray}\svlabel{tabPurple}{Qwen2.5-VL-3B~\citeyearpar{bai2025qwen25vl}} & \textcolor{black}{+68.7} & \textcolor{black}{+52.0} & \textcolor{black}{+0.2} & \textcolor{black}{+18.2} & \textcolor{black}{+35.0} & \textcolor{black}{+5.0} & \textcolor{black}{+4.3} & \textcolor{black}{$-$1.6} & \textcolor{black}{+15.7} & \textcolor{black}{+8.5} & \cellcolor{svstripe}+20.8 \\
\rowcolor{white}\svlabel{tabPurple}{LLaVA-Interleave-Qwen-7B~\citeyearpar{li2024llavainterleave}} & +46.1 & +10.3 & \textbf{+0.0} & +26.4 & +36.6 & +7.5 & +21.3 & +20.1 & +8.4 & +4.1 & \cellcolor{svsoftblue}+18.1 \\
\rowcolor{tabGray}\svlabel{svink}{LLaVA-v1.6-Mistral-7B~\citeyearpar{liu2024llavanext}} & +79.3 & +53.4 & +0.2 & +55.3 & +55.1 & +4.2 & +34.7 & +48.7 & +27.4 & +21.2 & \cellcolor{svstripe}+38.0 \\
\rowcolor{white}\svlabel{tabPurple}{LLaVA-OneVision-Qwen2-7B~\citeyearpar{li2024llavaonevision}} & +86.4 & +55.9 & +0.6 & +34.3 & +36.9 & \textbf{+0.0} & +31.2 & +53.8 & +22.1 & +41.5 & \cellcolor{svsoftblue}+36.3 \\
\rowcolor{tabGray}\svlabel{tabBlue}{InternVL3.5-8B~\citeyearpar{wang2025internvl35}} & +75.5 & +68.3 & +0.2 & +44.6 & +58.0 & \textbf{+0.0} & +34.5 & +5.6 & +31.1 & \textbf{+0.2} & \cellcolor{svstripe}+31.8 \\
\rowcolor{white}\svlabel{tabBlue}{InternVL3-8B~\citeyearpar{zhu2025internvl3}} & +60.8 & +19.4 & +1.7 & +34.7 & \textbf{+4.3} & \textbf{+0.0} & +21.0 & +7.8 & +11.4 & +2.0 & \cellcolor{svsoftblue}+16.3 \\
\rowcolor{tabSea}\multicolumn{12}{l}{\color{tabGreen}\bfseries \textit{Ours}} \\
\rowcolor{svmint}\svlabel{tabGreen}{STaR-VL-3B (M~/~Full)} & \textbf{+0.2} & +26.8 & +4.7 & +20.6 & +10.0 & +13.9 & +16.6 & +19.4 & +24.2 & +1.5 & \cellcolor{svsea}\textbf{+13.8} \\
\arrayrulecolor{svink}\hline\end{tabular}}\end{adjustbox}
\end{table}

\noindent\textbf{Per-frame recall versus historical recall.}\quad
For the baseline rows with available task-level values, per-frame SOR exceeds visual-history SOR-M. STaR-VL's perception and full configurations score $97.4$ and $98.5$, respectively, giving a $-1.1$ difference. This comparison highlights strong historical object recall in the trained system. Relation and grounding tasks show different patterns, so object recall alone does not establish uniformly preserved visual-temporal capability.

\noindent\textbf{Model coverage in Figure~\ref{fig:adapt_new}.}\quad
For Qwen2.5-VL-3B the object-recall gap is $26.4-18=8.4$. The object-recall fit uses 16 unadapted models ($r=-0.48$). The M$-$V correlation is $-0.49$ on the same subset and $-0.25$ on all 25 unadapted backbones. Excluding the unadapted Qwen2.5-VL-7B row gives $r=-0.42$ for object recall ($n=15$) and $r=-0.14$ for M$-$V ($n=24$). Neither fit includes adapted models. The M$-$V axis shares a V term with the vertical V-score axis, creating mathematical coupling. Cross-model correlations, as well as differences in coverage and state quality, prevent a causal interpretation of the fitted trends.

\noindent\textbf{Direct controls guide interpretation.}\quad
Increasing STaR-VL's frame budget recovers $4.80$ V-score points. Self-generated persistent memory also improves both evaluated backbones, while oracle state yields further gains on InternVL3-8B. These interventions support complementary roles for coverage and accessible scene state. The same-backbone training comparison remains the direct evidence for the practical benefit of the complete STaR-VL framework over the evaluated joint-training and memory alternatives.

\subsection{Out-of-Distribution Benchmark Visualization}
\label{sec:ood_appendix}

\begin{figure}[h]
  \centering
  \includegraphics[width=.96\linewidth]{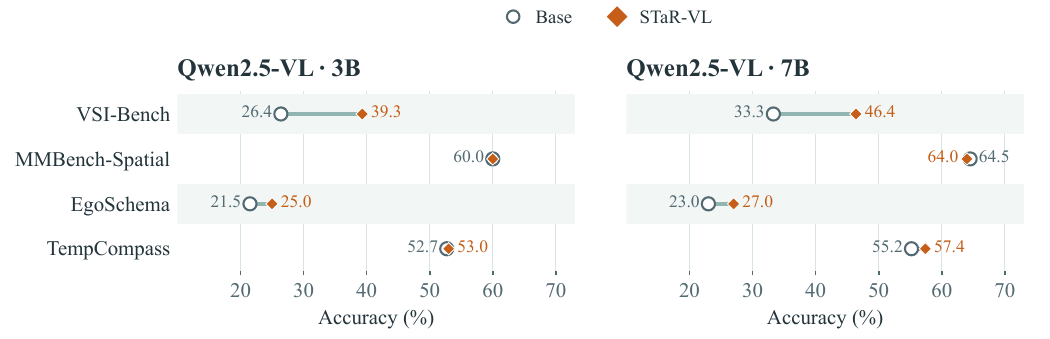}
  \caption{\small
  Out-of-distribution accuracy before (circle) and after STaR-VL adaptation (diamond), paired at each model size. Overlapping markers indicate equal scores. STaR-VL-7B (Full) achieves the highest accuracy on three of four benchmarks (VSI-Bench, EgoSchema, TempCompass), while remaining within $0.5$ points of Qwen2.5-VL-7B on MMBench-Spatial.}
  \label{fig:ood_overall}
\end{figure}

Figure~\ref{fig:ood_overall} provides a per-benchmark visualization of the out-of-distribution evaluation results reported in Table~\ref{tab:ood_results} of the main paper.

\begin{table}[!tp]
\centering
\scriptsize
\caption{Out-of-distribution benchmark results. All metrics are scaled to $[0,100]$. OOD denotes the macro average over benchmark-level averages. Best result in each column is in bold and second-best is underlined.}
\label{tab:ood_full}
\setlength{\tabcolsep}{2.1pt}
\renewcommand{\arraystretch}{1.08}

\begin{adjustbox}{max width=0.995\textwidth,center}
{\svtable\begin{tabular}{
p{3.95cm}
*{4}{>{\centering\arraybackslash}p{0.70cm}}
*{5}{>{\centering\arraybackslash}p{0.70cm}}
>{\centering\arraybackslash}p{0.70cm}
*{3}{>{\centering\arraybackslash}p{0.70cm}}
>{\centering\arraybackslash}p{0.78cm}
}\hline
\rowcolor{svstripe}\multirow{2}{*}{\textbf{Model}} & \multicolumn{4}{c}{\color{tabBlue}\bfseries \textbf{VSI-Bench}~\citeyearpar{yang2025vsibench}} & \multicolumn{5}{c}{\color{tabBlue}\bfseries \textbf{MMBench-Spatial}~\citeyearpar{liu2024mmbench}} & \multicolumn{1}{c}{\color{tabBlue}\bfseries \textbf{Ego.}~\citeyearpar{mangalam2023egoschema}} & \multicolumn{3}{c}{\color{tabGreen}\bfseries \textbf{TempCompass}~\citeyearpar{liu2024tempcompass}} & \multirow{2}{*}{\textbf{OOD} } \\
 & \svheader{\textbf{Ord.}} & \svheader{\textbf{Cnt.}} & \svheader{\textbf{Dist.}} & \svheader{\textbf{Avg.}} & \svheader{\textbf{Loc.}} & \svheader{\textbf{Prop.}} & \svheader{\textbf{Rel.}} & \svheader{\textbf{Spat.}} & \svheader{\textbf{Avg.}} & \svheader{\textbf{QA}} & \svheader{\textbf{Act.}} & \svheader{\textbf{Ord.}} & \svheader{\textbf{Avg.}} &  \\
\arrayrulecolor{svrule}\hline
\rowcolor{svstripe}\multicolumn{15}{l}{\color{svmuted}\bfseries \textit{Open-source Models}} \\
\rowcolor{white}\svlabel{tabPurple}{Qwen2.5-VL-3B-Instruct~\citeyearpar{bai2025qwen25vl}} & 24.0 & \svsecond{17.3} & 38.0 & 26.4 & \svsecond{66.0} & \svsecond{84.0} & 36.0 & 54.0 & 60.0 & 21.5 & 62.5 & 42.9 & 52.7 & \cellcolor{svsoftblue}40.2 \\
\rowcolor{tabGray}\svlabel{tabPurple}{Qwen2.5-VL-7B-Instruct~\citeyearpar{bai2025qwen25vl}} & 36.0 & 16.0 & 48.0 & 33.3 & \svbest{70.0} & 82.0 & \svsecond{46.0} & \svsecond{60.0} & \svbest{64.5} & 23.0 & \svsecond{67.5} & 42.9 & \svsecond{55.2} & \cellcolor{svstripe}44.0 \\
\rowcolor{tabSea}\multicolumn{15}{l}{\color{tabGreen}\bfseries \textit{Ours}} \\
\rowcolor{svmint}\svlabel{tabGreen}{STaR-VL-3B (Full)} & \svsecond{42.0} & \svbest{20.0} & \svsecond{56.0} & \svsecond{39.3} & \svsecond{66.0} & 72.0 & \svbest{50.0} & 52.0 & 60.0 & \svsecond{25.0} & 63.0 & \svsecond{43.0} & 53.0 & \cellcolor{svsea}\svsecond{44.3} \\
\rowcolor{tabSea}\svlabel{tabGreen}{STaR-VL-7B (Full)} & \svbest{51.0} & 17.1 & \svbest{71.0} & \svbest{46.4} & 62.0 & \svbest{86.0} & 42.0 & \svbest{66.0} & \svsecond{64.0} & \svbest{27.0} & \svbest{69.0} & \svbest{45.7} & \svbest{57.4} & \cellcolor{svsea}\svbest{48.7} \\
\arrayrulecolor{svink}\hline\end{tabular}}
\end{adjustbox}
\end{table}

\subsection{Adapter Breakdown Analysis}
\label{sec:adapter_breakdown}

\noindent\textbf{Performance across capability groups.}\quad
Table~\ref{tab:abl_adapters} and Figure~\ref{fig:ablations_overall} examine how the learned adapters contribute to Recall, Track, Detect, and Accumulate. The complete PMV configuration achieves the highest score across all four groups, with a four-group mean of 53.6. Removing any individual adapter reduces the mean, although the magnitude of the reduction varies considerably across capabilities.

\noindent\textbf{Perceptual grounding and event detection.}\quad
Removing the perception adapter reduces the four-group mean from 53.6 to 46.9. The largest difference appears in event detection, which declines from 70.1 to 52.4, while recall changes only from 76.9 to 76.5. Tracking and accumulation also decrease, from 28.4 to 23.9 and from 39.0 to 34.7, respectively.

Similar inventories can therefore mask different events: recognizing which objects appeared in a sequence does not tell us when they entered or left the scene.

\noindent\textbf{Symbolic memory and visual-temporal transfer.}\quad
Removing the symbolic-memory adapter produces a similar pattern. The PV configuration retains a recall score of 76.7 but achieves 53.3 on detection and 22.6 on tracking, compared with 70.1 and 28.4 for PMV. The corresponding four-group mean decreases from 53.6 to 46.3.

The PM configuration, which retains perceptual grounding and symbolic memory but excludes visual-temporal adaptation, achieves a substantially lower mean of 28.2. Recall decreases to 16.3 and tracking to 8.8. These results indicate that the capabilities acquired from individual images and symbolic histories do not transfer uniformly to visual sequences without the final adaptation stage.

\noindent\textbf{Dependencies among the learned adapters.}\quad
Because the adapters are acquired sequentially, removing an earlier adapter also changes the representations available to subsequent adapters. The observed differences characterize dependencies within the trained composition. The common-adapter experiments in Appendix~\ref{app:followprotocol} complement this analysis by comparing training schedules under a shared parameterization.

\noindent\textbf{Sensitivity to including localization.}\quad
The Set~1 evaluation and the unchanged-prompt sweep agree on nine tasks but report VGL-M of 1.7 and 6.4, respectively. The adapter sweep retains only the joint Locate score (VGL-M and TL). We therefore omit Locate throughout Tables~\ref{tab:abl_adapters} and~\ref{tab:ablation_prompt} and average the other eight tasks. This four-group mean is distinct from the ten-task V-score.

We recompute the contrasts including Locate from the task or group means for each reference (Set~1, then the prompt sweep). PMV exceeds MV by 5.10 and 5.58 points, respectively; +JSON exceeds the unchanged prompt by 2.13 and 1.66. The +CoT contrast changes sign ($+0.03$ vs.\ $-0.44$).

\begin{table}[t]
\centering
\scriptsize
\caption{Adapter ablation on STaR-VL-3B. The last column averages Recall, Track, Detect and Accumulate with equal weight. Each group contains two tasks. Bold and underline mark the two highest means.}
\label{tab:abl_adapters}
\setlength{\tabcolsep}{6pt}
\renewcommand{\arraystretch}{1.1}

\begin{adjustbox}{max width=\linewidth,center}
{\svtable\begin{tabular}{
l
>{\centering\arraybackslash}p{0.9cm}
>{\centering\arraybackslash}p{0.9cm}
>{\centering\arraybackslash}p{0.9cm}
>{\centering\arraybackslash}p{0.9cm}
>{\centering\arraybackslash}p{0.86cm}
}\hline
\rowcolor{svstripe}\svheader{\textbf{Model}} & \svheader{\textbf{Rec.}} & \svheader{\textbf{Track}} & \svheader{\textbf{Det.}} & \svheader{\textbf{Acc.}} & \svtotal{4-grp.} \\
\arrayrulecolor{svrule}\hline
\rowcolor{svstripe}\multicolumn{6}{l}{\color{svmuted}\bfseries \textit{Ablation (3B)}} \\
\rowcolor{svmint}\svlabel{tabGreen}{\textbf{PMV}} & 76.9 & 28.4 & 70.1 & 39.0 & \cellcolor{svsea}\svbest{53.6} \\
\rowcolor{tabGray}\svlabel{svink}{PM} & 16.3 & 8.8 & 59.0 & 28.7 & \cellcolor{svstripe}28.2 \\
\rowcolor{white}\svlabel{svink}{MV} & 76.5 & 23.9 & 52.4 & 34.7 & \cellcolor{svsoftblue}\svsecond{46.9} \\
\rowcolor{tabGray}\svlabel{svink}{PV} & 76.7 & 22.6 & 53.3 & 32.6 & \cellcolor{svstripe}46.3 \\
\rowcolor{white}\svlabel{svink}{P} & 70.0 & 1.4 & 45.3 & 32.9 & \cellcolor{svsoftblue}37.4 \\
\rowcolor{tabGray}\svlabel{svink}{M} & 0.0 & 0.0 & 59.0 & 28.7 & \cellcolor{svstripe}21.9 \\
\rowcolor{white}\svlabel{svink}{V} & 75.0 & 19.5 & 45.3 & 25.7 & \cellcolor{svsoftblue}41.4 \\
\arrayrulecolor{svink}\hline\end{tabular}}
\end{adjustbox}
\end{table}

\newcommand{\ph}[1]{\textcolor{tabGreen}{\ensuremath{\langle}\texttt{\detokenize{#1}}\ensuremath{\rangle}}}
\newcommand{\prBand}[4]{%
\par\noindent\begingroup\setlength{\fboxsep}{0pt}%
\colorbox{#1}{\makebox[32pt][c]{\rule[-5pt]{0pt}{18pt}\color{white}\bfseries #2}}%
\colorbox{#1!9}{\makebox[\dimexpr\linewidth-32pt\relax][l]{\rule[-5pt]{0pt}{18pt}\hspace{7pt}\textcolor{#1}{\bfseries #3}\hfill{\small\itshape\color{#1}#4}\hspace{7pt}}}\endgroup\par\nobreak}
\newcommand{\prRow}[4]{%
\par\nointerlineskip
\vbox{\kern6.6pt\hbox to \linewidth{\hspace{5pt}%
\begin{minipage}[t]{80pt}\raggedright\color{#1}\small\bfseries #2\par
{\fontsize{8}{10}\selectfont\normalfont\color{svmuted}#3\par}\end{minipage}\hfill%
\begin{minipage}[t]{\dimexpr\linewidth-92pt\relax}
\raggedright\color{svink!87!black}\ttfamily\fontsize{9}{11.5}\selectfont
\hyphenchar\font=-1 #4\par\end{minipage}\hspace{3pt}}\kern6.6pt{\color{svrule}\hrule height .35pt}}\nointerlineskip}
\newcommand{\prCode}[1]{\textcolor{svink}{\texttt{#1}}}
\newcommand{\prSchema}[1]{\textcolor{tabGreen}{#1}}
\newcommand{\prTile}[4]{\begin{minipage}[t]{.317\linewidth}\prBand{#1}{#2}{#3}{}\vspace{4pt}\centering\small\color{svink}#4\par\end{minipage}}

\subsection{Prompt Format Analysis}
\label{sec:prompts}
How much does the wording of a question change the answer when the model and its observations stay fixed? We separate the task prompt used in training from the extra instruction used only at inference (Sec.~\ref{sec:component_ablation}). Section~\ref{sec:prompts_specs} gives the templates and Section~\ref{sec:prompt_findings} compares their effects across capabilities.

\subsubsection{Prompt Specifications}
\label{sec:prompts_specs}
\noindent\prTile{tabBlue}{P}{Perception}{Single RGB frame\\Six perception prompts}\hfill
\prTile{tabGreen}{M}{Memory}{Symbolic history\\Five history prompts}\hfill
\prTile{tabPurple}{V}{Visual history}{Sampled RGB frames\\Same five prompts as M}

\smallskip
The input changes from symbolic observations in Stage M to time-tagged images in Stage V. The question and answer format stay the same. In the templates below, text in angle brackets denotes a value supplied by the episode. For example, a question about the fridge replaces \ph{r} with \prCode{Fridge}.

\newpage
\prBand{tabBlue}{P}{Perceptual grounding}{One frame}
\noindent The receptacle \ph{r} identifies the search region. For relative position, \ph{m_1} and \ph{m_2} name two objects in the frame. Each task specifies its own output type.\par
\vspace{3pt}
\prRow{tabBlue}{SOR}{Object list}{List all objects on the `\ph{r}'. Return ONLY a JSON list.}
\prRow{tabBlue}{VGL}{Bounding boxes}{Detect objects on `\ph{r}'. Return ONLY a JSON dict\\\{name: [x1, y1, x2, y2]\}, where coordinates are normalized to [0,1] relative to image size (e.g., [0.2, 0.3, 0.8, 0.9]).}
\prRow{tabBlue}{DPE}{Distance in meters}{Estimate distance (meters) for objects on `\ph{r}'. Return ONLY a JSON dict \{name: float\}.}
\prRow{tabBlue}{CC}{Category count}{How many categories are on `\ph{r}'? Return ONLY an int.}
\prRow{tabBlue}{IC}{Instance count}{How many instances are on `\ph{r}'? Return ONLY an int.}
\prRow{tabBlue}{RSR}{Relative position}{Is `\ph{m_2}' to the `left' or `right' of `\ph{m_1}'? Return ONLY a JSON dict.}

\vspace{12pt}
\prBand{tabGreen}{M\,/\,V}{Memory queries}{Symbolic or visual history}
\noindent The previous observation has index \ph{prev_t}$=t-1$. Relational recall uses an anchor object \ph{anchor} or a fallback receptacle \ph{rec}. The eight-field question targets object type \ph{tt}.\par
\vspace{3pt}
\prRow{tabGreen}{SOR-M}{Object types}{From memory of Time \ph{prev_t}, list all object TYPES present. Return ONLY a JSON list of strings.}
\prRow{tabGreen}{VGL-M}{Bounding boxes}{From memory of Time \ph{prev_t}, provide 2D bounding boxes for object TYPES. Return ONLY a JSON dict\\\{type: [x1, y1, x2, y2]\}, normalized to [0,1].}
\prRow{tabGreen}{RSR-M}{Anchor neighbors}{From memory of Time \ph{prev_t}, name up to 3 neighbor object TYPES of `\ph{anchor}'. Return ONLY a JSON dict (keys are neighbor types).}
\prRow{tabGreen}{RSR-M}{Receptacle fallback}{From memory of Time \ph{prev_t}, list up to 5 object TYPES that are ON the receptacle `\ph{rec}'. Return ONLY a JSON list of strings.}
\prRow{tabGreen}{QA-dict}{Eight fields}{Focus on target object TYPE `\ph{tt}'. Return ONLY a JSON dict with keys:\par
\vspace{2pt}
\noindent\makebox[.50\linewidth][l]{\prSchema{\texttt{all\_objects\_since\_time\_0}},}\texttt{added\_since\_last\_step},\par
\noindent\makebox[.50\linewidth][l]{\texttt{removed\_since\_last\_step},}\texttt{added\_since\_time\_0},\par
\noindent\makebox[.50\linewidth][l]{\texttt{removed\_since\_time\_0},}\texttt{migration\_path},\par
\noindent\makebox[.50\linewidth][l]{\texttt{first\_seen},}\texttt{last\_seen}.\par}

\medskip
\noindent\textbf{Reading the QA-dict target.} The standard Stage M/V reward scores only the inventory field shown in \textcolor{tabGreen}{teal}. Supervised training uses the full answer, including the migration path and temporal endpoints (Table~\ref{tab:qadiag_main}; Appendix~\ref{app:rewardtest}).

\newpage
\prBand{tabPurple}{V}{Long-horizon evaluation}{Episode end}
\noindent For M-score we use the P and M adapters with a symbolic history. For V-score we use all three adapters with sampled images. Both evaluations reuse the corresponding training prompts. The visual evaluation also asks about an earlier step \ph{past_t} and the cumulative state at the end of the episode.\par
\vspace{3pt}
\prRow{tabPurple}{SOR}{Earlier observation}{From memory of Time \ph{past_t}, list all object TYPES present. Return ONLY a JSON list of strings.}
\prRow{tabPurple}{QA-dict}{Cumulative query}{Focus on target object TYPE `\ph{tt}'. Return ONLY a JSON dict with keys: \textit{$\langle$same eight keys as above$\rangle$}.}

\bigskip
\noindent\textbf{Inference-time prompt variants.}\quad
Let $p$ denote a complete task prompt. We keep the Full checkpoint, observations and task fixed. Each variant in Table~\ref{tab:prompt_variants} either leaves $p$ unchanged or adds one instruction before or after it. The position labels describe how we construct the input and are not part of the instruction.

\begin{table}[H]
\captionsetup{font=small,skip=5pt}
\caption{\textbf{Six ways to present the same task.} Added instructions follow the order in Table~\ref{tab:ablation_prompt}.}
\label{tab:prompt_variants}
\prBand{svink}{$p$}{Prompt variant}{Instruction added to the base prompt}
\prRow{tabGreen}{Train-aligned}{Unchanged}{\normalfont\small\itshape No extra instruction. Use the training prompt $p$ as written.}
\prRow{tabBlue}{+CoT}{Before $p$}{Think step by step about what you observe, then answer.}
\prRow{tabPurple}{+JSON}{After $p$}{IMPORTANT: Output must be a single valid JSON. No prose, no markdown.}
\prRow{tabPurple}{+R1}{After $p$}{First, reason inside <think>...</think> tags. Then provide your final answer inside <answer>...</answer> tags. The content of <answer> must be the JSON specified above.}
\prRow{tabPurple}{+NoReason}{After $p$}{Answer directly without any reasoning or explanation. Output the answer only.}
\prRow{tabBlue}{+Spatial}{Before $p$}{Pay close attention to the spatial layout, object positions, and relative orientations in the scene.}
\end{table}

\noindent\textbf{Reasoning and spatial cues.}\quad
The chain-of-thought instruction (+CoT) asks for intermediate reasoning~\citep{wei2022chain}, while +NoReason requests a direct answer. The two instructions also differ in placement. The +Spatial prefix directs attention to relative position and orientation without prescribing how to reason.

\noindent\textbf{Output constraints and parsing.}\quad
The +JSON suffix restricts the output format. The R1-style instruction~\citep{deepseek2025r1} separates reasoning from the answer with \prCode{<think>} and \prCode{<answer>} tags. All variants use the same parser. For +R1, it first looks for JSON inside the answer tags. If those tags are malformed or truncated, the fallback can extract intermediate reasoning instead.

\newpage
\subsubsection{Per-Capability Analysis}
\label{sec:prompt_findings}

\begin{figure}[H]
  \centering
  \includegraphics[width=\linewidth]{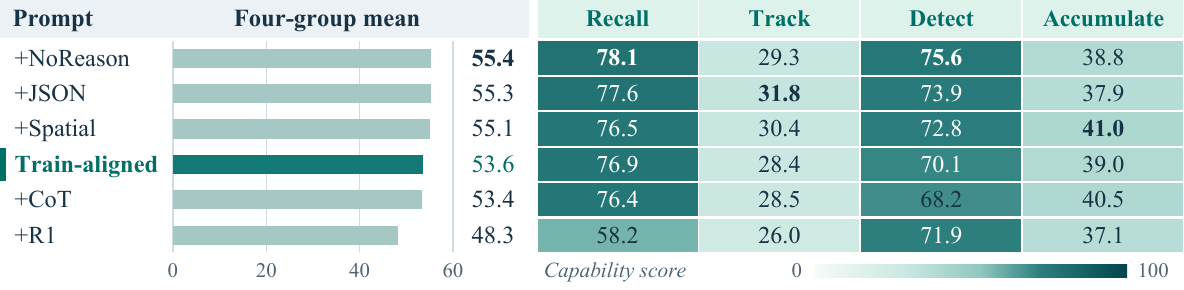}
  \caption{\textbf{Prompt ablations on STaR-VL-3B.} Left: mean across the same four capability groups as in Figure~\ref{fig:ablations_overall}. The dark teal bar marks the training prompt. Right: each cell averages two task scores on a 0--100 scale (Table~\ref{tab:ablation_prompt}). Bold numbers mark the highest score in each column.}
  \label{fig:prompts_aligned}
\end{figure}

Figure~\ref{fig:prompts_aligned} compares the six inference prompts on the same Full checkpoint and evaluation examples. Only the prompt template changes.

\begin{table*}[t]
\centering
\scriptsize
\caption{Six inference prompts on the same Full checkpoint. The last column averages the eight tasks in the four groups used in Table~\ref{tab:abl_adapters}. Table~\ref{tab:vm_results} gives the ten-task benchmark V-score. Bold and underline mark the two highest means.}
\label{tab:ablation_prompt}
\setlength{\tabcolsep}{2.4pt}
\renewcommand{\arraystretch}{1.08}

\begin{adjustbox}{max width=0.995\textwidth,center}
{\svtable\begin{tabular}{
p{2.2cm}
*{8}{>{\centering\arraybackslash}p{0.78cm}}
>{\centering\arraybackslash}p{0.77cm}
}\hline
\rowcolor{svstripe}\multirow{2}{*}{\textbf{Prompt}} & \multicolumn{2}{c}{\color{tabBlue}\bfseries \textbf{Rec.}} & \multicolumn{2}{c}{\color{tabBlue}\bfseries \textbf{Track}} & \multicolumn{2}{c}{\color{tabBlue}\bfseries \textbf{Det.}} & \multicolumn{2}{c}{\color{tabGreen}\bfseries \textbf{Acc.}} & \multirow{2}{*}{\textcolor{svink}{\textbf{4-grp.}}} \\
 & \svheader{\textbf{SOR}} & \svheader{\textbf{LOR}} & \svheader{\textbf{RSR}} & \svheader{\textbf{STT}} & \svheader{\textbf{SED+}} & \svheader{\textbf{SED-}} & \svheader{\textbf{CSR+}} & \svheader{\textbf{CSR-}} &  \\
\arrayrulecolor{svrule}\hline
\rowcolor{svmint}\svlabel{tabGreen}{Train-aligned} & 98.5 & 55.2 & 54.3 & 2.5 & 74.0 & 66.2 & 29.7 & 48.3 & \cellcolor{svsea}53.6 \\
\rowcolor{tabGray}\svlabel{svink}{+CoT} & 95.9 & 56.8 & 54.5 & 2.4 & 72.4 & 64.0 & 29.2 & 51.7 & \cellcolor{svstripe}53.4 \\
\rowcolor{white}\svlabel{svink}{+JSON} & 97.3 & 57.8 & 56.0 & 7.5 & 76.2 & 71.6 & 32.8 & 43.0 & \cellcolor{svsoftblue}\svsecond{55.3} \\
\rowcolor{tabGray}\svlabel{svink}{+R1} & 64.6 & 51.7 & 49.6 & 2.4 & 76.7 & 67.1 & 27.7 & 46.5 & \cellcolor{svstripe}48.3 \\
\rowcolor{white}\svlabel{svink}{+NoReason} & 97.2 & 59.0 & 56.3 & 2.3 & 78.5 & 72.7 & 31.3 & 46.2 & \cellcolor{svsoftblue}\svbest{55.4} \\
\rowcolor{tabGray}\svlabel{svink}{+Spatial} & 95.0 & 58.0 & 58.1 & 2.6 & 75.0 & 70.5 & 29.5 & 52.4 & \cellcolor{svstripe}55.1 \\
\arrayrulecolor{svink}\hline\end{tabular}}
\end{adjustbox}
\end{table*}

\noindent\textbf{Prompt sensitivity.} Explicit JSON formatting raises trajectory tracking from 2.5 to 7.5. On the four-group mean, JSON scores 55.3, no-reasoning 55.4, and the unchanged prompt 53.6. CoT is close to the unchanged prompt (53.4); R1 scores 48.3. The R1-style wrapper can put intermediate text before the final answer, which affects extraction.


\subsection{Training Dynamics}
\label{sec:training_dynamics}

\begin{figure*}[t]
\centering
\includegraphics[width=0.99\textwidth]{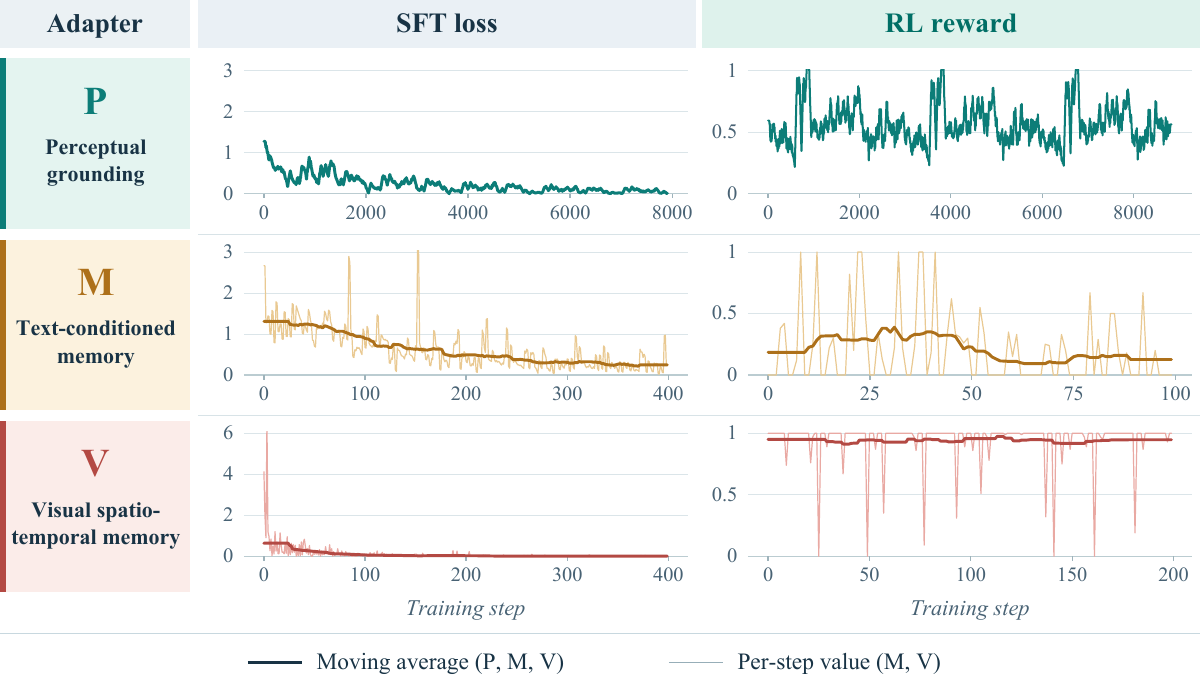}
\caption{\textbf{Training dynamics of the three STaR-VL adapters.} Left: SFT loss. Right: RL reward. Dark lines show moving averages. Faint lines show per-step values for M and V.}
\label{fig:training_combined}
\end{figure*}

\noindent\textbf{Reading the curves.}\quad
Figure~\ref{fig:training_combined} follows each adapter through supervised fine-tuning and RL. Each row uses its own step range. The loss is autoregressive cross-entropy; rewards range from 0 to 1 and use the task-specific scoring rules in Appendix~\ref{app:reward}.

\noindent\textbf{$\Delta_{\mathrm{P}}$: extended training over heterogeneous capabilities.}\quad
SFT loss falls from about $1.3$ to near zero over roughly $8{,}000$ steps. The GRPO reward fluctuates around $0.55$. Because the six perception tasks reward different outputs, including object sets, bounding boxes and counts, the aggregate curve can mask differences between tasks.

\noindent\textbf{$\Delta_{\mathrm{M}}$: SFT convergence and checkpoint selection.}\quad
Stage M learns from symbolic histories with a mixture of list, box and dictionary targets. SFT loss falls from about 1.3 to 0.25 in 400 steps, but the RL reward fluctuates rather than rising steadily. The epoch~2 checkpoint supplies $\Delta_{\mathrm M}$ because it achieved the highest M-score on Set~1 (61.4; Sec.~\ref{sec:m_results}). Sets~2 and~3 assess transfer to additional houses without further selection (Table~\ref{tab:matrixM}).

\newpage
\noindent\textbf{$\Delta_{\mathrm{V}}$: visual adaptation.}\quad
Starting from the merged P and M adapters, SFT loss falls from about 5 to 0.1 in 50 steps. The RL reward stays near 0.95 over 200 steps. These curves are consistent with useful initialization from earlier stages. They do not separately identify the effect of stage order or establish end-to-end compute savings over independently trained alternatives. The training controls in Sec.~\ref{sec:matched_controls} assess the complete framework's task performance.

\section{Additional Curriculum and Training Analysis}
\label{app:additional_rationale}
\noindent\textbf{Curriculum rationale.}\quad
The P$\to$M$\to$V sequence first establishes perceptual grounding, then learns temporal-memory behavior on symbolic histories, and finally adapts the initialized system to visual inputs. Symbolic histories offer explicit object and receptacle state, allowing the memory module to learn compression and retrieval before visual-state extraction is added. The common-adapter experiment in Appendix~\ref{app:capairs} compares two schedules that differ in both task order and when reinforcement learning is applied.

\noindent\textbf{Training dynamics.}\quad
The visual stage inherits the merged P/M initialization. Its SFT loss drops from approximately $5$ to $0.1$ within about $50$ optimizer steps and its RL reward remains near $0.95$ over the reported $200$-step phase (Appendix~\ref{sec:training_dynamics}). The curves describe convergence from this initialization. Appendix~\ref{app:capairs} compares the training schedules at matched update counts.

\noindent\textbf{Interpreting M-score and V-score.}\quad
The 13.8-point difference on Set~1 compares symbolic memory after P$\to$M with visual reasoning after P$\to$M$\to$V. Appendix~\ref{app:controls} separates two questions: how much the visual model gains from seeing more frames, and how the quality of stored scene information affects answers when the frames are held fixed.

\clearpage
\section{Additional Training, Memory, and Input Controls}
\label{app:controls}

\subsection{Persistent Memory and Oracle Scene State}
We test adapted ReMEmbR on InternVL3-8B with the same episodes, prompts, history budget, parsers and aggregation rule throughout. Oracle memory supplies ground-truth scene state and serves as a diagnostic reference.

\noindent \begin{minipage}[t]{.52\linewidth}\vspace{0pt}\centering\small\setlength{\tabcolsep}{4pt}
\captionsetup{font=small,skip=4pt,hypcap=false}
\captionof{table}{Inputs to InternVL3-8B.}\label{tab:memory_controls}
\begin{adjustbox}{max width=\linewidth}{\svtable\begin{tabular}{lr}\hline
\rowcolor{svstripe}\svheader{\textbf{InternVL3-8B input condition}} & \svtotal{\textbf{V-score}} \\
\arrayrulecolor{svrule}\hline
\rowcolor{white}\svlabel{svink}{Raw visual frames} & \cellcolor{svsoftblue}29.40 \\
\rowcolor{tabGray}\svlabel{svink}{ReMEmbR-adapted, memory only} & \cellcolor{svstripe}39.80 \\
\rowcolor{white}\svlabel{svink}{ReMEmbR-adapted, memory + frames} & \cellcolor{svsoftblue}43.60 \\
\rowcolor{tabGray}\svlabel{svink}{Oracle symbolic memory only} & \cellcolor{svstripe}\svsecond{45.70} \\
\rowcolor{white}\svlabel{svink}{Oracle symbolic memory + frames} & \cellcolor{svsoftblue}\svbest{50.51} \\
\arrayrulecolor{svink}\hline\end{tabular}}\end{adjustbox}\end{minipage}\hfill\begin{minipage}[t]{.444\linewidth}\vspace{0pt}
Adding self-generated memory to raw frames raises V-score by 14.20 points. Retaining the frames alongside memory adds 3.80 points over memory alone. Replacing that memory with oracle state adds 6.91 points with frames fixed. Table~\ref{tab:matched_controls} gives the separate 3B comparisons.
\end{minipage}

\subsection{Structured Prompting and Output Serialization}
The structured prompt asks the model to inspect frames, list objects and locations, compare consecutive steps and answer from a memory table. In a separate object-recall control we vary the output schema. Each parser reproduces the ground-truth answer with a round-trip score of 1.000.

\noindent \begin{minipage}[t]{.523\linewidth}\vspace{0pt}\centering\small\setlength{\tabcolsep}{4pt}
\captionsetup{font=small,skip=4pt,hypcap=false}
\captionof{table}{V-score with a memory-table prompt.}\label{tab:structured_prompt}
\begin{adjustbox}{max width=\linewidth}{\svtable\begin{tabular}{lrrr}\hline
\rowcolor{svstripe}\svheader{\textbf{Model}} & \svheader{\textbf{Reference}} & \svheader{\textbf{Structured}} & \svtotal{$\boldsymbol{\Delta}$} \\
\arrayrulecolor{svrule}\hline
\rowcolor{white}\svlabel{tabPurple}{Qwen2.5-VL-3B} & 21.85 & 22.21 & \cellcolor{svsoftblue}+0.36 \\
\rowcolor{tabSea}\svlabel{tabGreen}{STaR-VL-3B} & 47.60 & 48.30 & \cellcolor{svsea}+0.70 \\
\arrayrulecolor{svink}\hline\end{tabular}}\end{adjustbox}\end{minipage}\hfill\begin{minipage}[t]{.457\linewidth}\vspace{0pt}\centering\small\setlength{\tabcolsep}{4pt}
\captionsetup{font=small,skip=4pt,hypcap=false}
\captionof{table}{Object recall by answer format.}\label{tab:schema_controls}
\begin{adjustbox}{max width=\linewidth}{\svtable\begin{tabular}{lrr}\hline
\rowcolor{svstripe}\svheader{\textbf{Output schema}} & \svtotal{\textbf{SOR-M}} & \svheader{\textbf{Change}} \\
\arrayrulecolor{svrule}\hline
\rowcolor{white}\svlabel{svink}{Trained JSON list} & \cellcolor{svsoftblue}\svbest{98.50} & --- \\
\rowcolor{tabGray}\svlabel{svink}{Dictionary} & \cellcolor{svstripe}91.20 & $-7.30$ \\
\rowcolor{white}\svlabel{svink}{Plain lines} & \cellcolor{svsoftblue}88.60 & $-9.90$ \\
\rowcolor{tabGray}\svlabel{svink}{Wrapped object} & \cellcolor{svstripe}\svsecond{93.80} & $-4.70$ \\
\arrayrulecolor{svink}\hline\end{tabular}}\end{adjustbox}\end{minipage}

\medskip
\noindent Across six prompt wrappers, the unadapted 3B backbone scores 20.92--22.60. Its best score is 0.75 above the reference prompt and 25.00 below STaR-VL with that prompt. For the trained model, object recall drops most for plain lines and least for a wrapped object.

\subsection{History Coverage}
The visual sweep changes the number of uniformly sampled frames for the same STaR-VL-3B checkpoint. The symbolic input retains the full history, so the two regimes still differ in information content.

\noindent \begin{minipage}[t]{.49\linewidth}\vspace{0pt}\centering\small\setlength{\tabcolsep}{4pt}
\captionsetup{font=small,skip=4pt,hypcap=false}
\captionof{table}{Frame budget and the symbolic--visual gap.}\label{tab:coverage_control}
\begin{adjustbox}{max width=\linewidth}{\svtable\begin{tabular}{rrrr}\hline
\rowcolor{svstripe}\svheader{\textbf{Frames}} & \svheader{\textbf{M-score}} & \svtotal{\textbf{V-score}} & \svheader{\textbf{M$-$V}} \\
\arrayrulecolor{svrule}\hline
\rowcolor{white}\svlabel{svink}{3} & 61.40 & \cellcolor{svsoftblue}47.60 & 13.80 \\
\rowcolor{tabGray}\svlabel{svink}{5} & 61.40 & \cellcolor{svstripe}49.50 & 11.90 \\
\rowcolor{white}\svlabel{svink}{8} & 61.40 & \cellcolor{svsoftblue}\svsecond{51.20} & 10.20 \\
\rowcolor{tabGray}\svlabel{svink}{16} & 61.40 & \cellcolor{svstripe}\svbest{52.40} & 9.00 \\
\arrayrulecolor{svink}\hline\end{tabular}}\end{adjustbox}\end{minipage}\hfill\begin{minipage}[t]{.47\linewidth}\vspace{0pt}
Increasing the budget from three to sixteen frames closes 4.80 points, or 34.78\% of the Set~1 gap. Most of the gain comes from the first five additional frames: V-score rises by 3.60 points from three to eight frames, then by 1.20 from eight to sixteen.
\end{minipage}

\medskip
\noindent In a separate single-seed coverage experiment with Qwen2.5-VL-3B, restricting symbolic history to five steps reduces M-score by 1.40 points, from 44.78 to 43.38. Both scores come from the same run, distinct from the benchmark evaluation in Table~\ref{tab:vm_results}.

\clearpage

\section{SpaMEM Releases, Sampling, and Event Distributions}\label{app:houses}
\noindent\textbf{Primary split.} May manifest: \texttt{b750e7bbfd63f9bc0c9f38bedde4fe160dffdd30}.\par
\noindent Each house contributes one episode. To reproduce the primary split, we sort the 105 \texttt{house\_train\_} directories lexicographically, require \texttt{spamem\_full\_data.json} and exclude IDs 188, 190, 463 and 478. Shuffling the 101 remaining indices with Python's random generator (seed 42) assigns the first ten houses to training and the next five to Set~1, independently of trajectory length, object counts, action mix and model scores.

\noindent\textbf{Event distributions.} October release: \texttt{f70331d91e39cc846b588cd0b2ad2cbc4344b999}.\par
\noindent We use all 104 October episodes to estimate event frequencies. Both manifests contain all 15 house--episode pairs in the primary split. Relative to May, the October release omits an empty episode (house 24), fills three file-count entries and adds metadata and loading tools. We also compared file contents for house 170: the decompressed archive and all 2,593 member files match across releases.

\noindent\textbf{Additional houses.} We sort the other 89 October house IDs, including house 478, in numerical order. We then draw ten houses without replacement using Python's \texttt{random.Random(20261116).sample(pool, 10)}. The first five form Set~2 and the last five Set~3. We use neither model scores nor balancing constraints to select houses.

Table~\ref{tab:manifest} gives all house IDs, RGB snapshot counts and the action mix in each partition.

\begin{table}[H]\centering
\caption{Counts and action percentages by split. The 89-house excluded group includes Sets 2 and 3. The 79 other houses are not evaluated in the three-set comparison.}\label{tab:actions}
{\small\setlength{\tabcolsep}{4.1pt}\renewcommand{\arraystretch}{1.08}\begin{adjustbox}{max width=\linewidth}{\svtable\begin{tabular}{lrrrr}\hline
\rowcolor{svstripe}\svheader{\textbf{Unit or event}} & \svheader{\textbf{Train}} & \svheader{\textbf{Set 1}} & \svheader{\textbf{Excluded}} & \svtotal{\textbf{Full}} \\
\arrayrulecolor{svrule}\hline
\rowcolor{white}\svlabel{svink}{Houses / episodes} & 10 / 10 & 5 / 5 & 89 / 89 & \cellcolor{svsoftblue}104 / 104 \\
\rowcolor{tabGray}\svlabel{svink}{Action events} & 150 & 75 & 1321 & \cellcolor{svstripe}1546 \\
\rowcolor{white}\svlabel{svink}{Snapshots} & 5648 & 2576 & 45440 & \cellcolor{svsoftblue}53664 \\
\rowcolor{tabGray}\svlabel{svink}{place} & 105 (70.00\%) & 38 (50.67\%) & 778 (58.89\%) & \cellcolor{svstripe}921 (59.57\%) \\
\rowcolor{white}\svlabel{svink}{remove} & 20 (13.33\%) & 14 (18.67\%) & 183 (13.85\%) & \cellcolor{svsoftblue}217 (14.04\%) \\
\rowcolor{tabGray}\svlabel{svink}{spawn} & 25 (16.67\%) & 23 (30.67\%) & 360 (27.25\%) & \cellcolor{svstripe}408 (26.39\%) \\
\arrayrulecolor{svink}\hline\end{tabular}}\end{adjustbox}}\end{table}

\begin{table}[H]\centering
\caption{Action composition of the two additional five-house sets. Percentages use 75 events per set.}\label{tab:extras}
{\small\setlength{\tabcolsep}{4.1pt}\renewcommand{\arraystretch}{1.08}\begin{adjustbox}{max width=\linewidth}{\svtable\begin{tabular}{lrrrr}\hline
\rowcolor{svstripe}\svheader{\textbf{Set}} & \svheader{\textbf{Snapshots}} & \svheader{\textbf{Place}} & \svheader{\textbf{Remove}} & \svheader{\textbf{Spawn}} \\
\arrayrulecolor{svrule}\hline
\rowcolor{white}\svlabel{svink}{2} & 2,512 & 54 (72.00\%) & 12 (16.00\%) & 9 (12.00\%) \\
\rowcolor{tabGray}\svlabel{svink}{3} & 2,528 & 43 (57.33\%) & 11 (14.67\%) & 21 (28.00\%) \\
\arrayrulecolor{svink}\hline\end{tabular}}\end{adjustbox}}\end{table}
A snapshot is one view (eight headings at each of two camera heights per observation step). It yields one RGB image plus depth, semantic and instance images. The 353 training and 161 Set 1 steps therefore yield 5,648 and 2,576 available RGB images, or 22,592 and 10,304 stored outputs. A selected frame can appear in several questions. File counts measure neither unique frames selected by a loader nor total training presentations.

\clearpage
\subsection{Action Objects and Receptacles}\label{app:distrib}
The 104 episode annotations contribute 1,546 action events. Each action contributes one object category, one source and one target; multi-object spawns count once. Source is absent for spawn, target for remove. Both remain in the denominator. These are distributions of annotations underlying the tasks, not counts of generated evaluation questions. The accompanying distribution files give the corresponding counts and percentages for Sets 2 and 3 separately.

\begin{table}[H]\centering
\caption{Action-object counts (within-column percentages). CellPhone accounts for a third of training events but about a sixth of events on Set 1.}\label{tab:objects}
{\footnotesize\setlength{\tabcolsep}{4.1pt}\renewcommand{\arraystretch}{1.08}\begin{adjustbox}{max width=\linewidth}{\svtable\begin{tabular}{lrrrr}\hline
\rowcolor{svstripe}\svheader{\textbf{Action object}} & \svheader{\textbf{Train (150)}} & \svheader{\textbf{Set 1 (75)}} & \svheader{\textbf{Excluded (1,321)}} & \svtotal{\textbf{Full (1,546)}} \\
\arrayrulecolor{svrule}\hline
\rowcolor{white}\svlabel{svink}{Apple} & 11 (7.33\%) & 5 (6.67\%) & 78 (5.90\%) & \cellcolor{svsoftblue}94 (6.08\%) \\
\rowcolor{tabGray}\svlabel{svink}{BaseballBat} & 2 (1.33\%) & 8 (10.67\%) & 105 (7.95\%) & \cellcolor{svstripe}115 (7.44\%) \\
\rowcolor{white}\svlabel{svink}{Book} & 0 (0.00\%) & 0 (0.00\%) & 1 (0.08\%) & \cellcolor{svsoftblue}1 (0.06\%) \\
\rowcolor{tabGray}\svlabel{svink}{Bread} & 4 (2.67\%) & 2 (2.67\%) & 52 (3.94\%) & \cellcolor{svstripe}58 (3.75\%) \\
\rowcolor{white}\svlabel{svink}{CD} & 1 (0.67\%) & 3 (4.00\%) & 79 (5.98\%) & \cellcolor{svsoftblue}83 (5.37\%) \\
\rowcolor{tabGray}\svlabel{svink}{Candle} & 3 (2.00\%) & 5 (6.67\%) & 59 (4.47\%) & \cellcolor{svstripe}67 (4.33\%) \\
\rowcolor{white}\svlabel{svink}{CellPhone} & 50 (33.33\%) & 13 (17.33\%) & 204 (15.44\%) & \cellcolor{svsoftblue}267 (17.27\%) \\
\rowcolor{tabGray}\svlabel{svink}{CreditCard} & 5 (3.33\%) & 3 (4.00\%) & 56 (4.24\%) & \cellcolor{svstripe}64 (4.14\%) \\
\rowcolor{white}\svlabel{svink}{Cup} & 15 (10.00\%) & 7 (9.33\%) & 99 (7.49\%) & \cellcolor{svsoftblue}121 (7.83\%) \\
\rowcolor{tabGray}\svlabel{svink}{Egg} & 9 (6.00\%) & 5 (6.67\%) & 33 (2.50\%) & \cellcolor{svstripe}47 (3.04\%) \\
\rowcolor{white}\svlabel{svink}{Fork} & 3 (2.00\%) & 0 (0.00\%) & 34 (2.57\%) & \cellcolor{svsoftblue}37 (2.39\%) \\
\rowcolor{tabGray}\svlabel{svink}{KeyChain} & 0 (0.00\%) & 0 (0.00\%) & 11 (0.83\%) & \cellcolor{svstripe}11 (0.71\%) \\
\rowcolor{white}\svlabel{svink}{Knife} & 2 (1.33\%) & 0 (0.00\%) & 11 (0.83\%) & \cellcolor{svsoftblue}13 (0.84\%) \\
\rowcolor{tabGray}\svlabel{svink}{Laptop} & 0 (0.00\%) & 1 (1.33\%) & 0 (0.00\%) & \cellcolor{svstripe}1 (0.06\%) \\
\rowcolor{white}\svlabel{svink}{Mug} & 6 (4.00\%) & 2 (2.67\%) & 67 (5.07\%) & \cellcolor{svsoftblue}75 (4.85\%) \\
\rowcolor{tabGray}\svlabel{svink}{Pen} & 9 (6.00\%) & 1 (1.33\%) & 53 (4.01\%) & \cellcolor{svstripe}63 (4.08\%) \\
\rowcolor{white}\svlabel{svink}{Pencil} & 5 (3.33\%) & 4 (5.33\%) & 75 (5.68\%) & \cellcolor{svsoftblue}84 (5.43\%) \\
\rowcolor{tabGray}\svlabel{svink}{Potato} & 6 (4.00\%) & 3 (4.00\%) & 64 (4.84\%) & \cellcolor{svstripe}73 (4.72\%) \\
\rowcolor{white}\svlabel{svink}{RemoteControl} & 7 (4.67\%) & 1 (1.33\%) & 59 (4.47\%) & \cellcolor{svsoftblue}67 (4.33\%) \\
\rowcolor{tabGray}\svlabel{svink}{SoapBar} & 0 (0.00\%) & 0 (0.00\%) & 1 (0.08\%) & \cellcolor{svstripe}1 (0.06\%) \\
\rowcolor{white}\svlabel{svink}{Sofa} & 0 (0.00\%) & 0 (0.00\%) & 10 (0.76\%) & \cellcolor{svsoftblue}10 (0.65\%) \\
\rowcolor{tabGray}\svlabel{svink}{Spoon} & 4 (2.67\%) & 1 (1.33\%) & 21 (1.59\%) & \cellcolor{svstripe}26 (1.68\%) \\
\rowcolor{white}\svlabel{svink}{Statue} & 0 (0.00\%) & 0 (0.00\%) & 13 (0.98\%) & \cellcolor{svsoftblue}13 (0.84\%) \\
\rowcolor{tabGray}\svlabel{svink}{Tomato} & 4 (2.67\%) & 8 (10.67\%) & 75 (5.68\%) & \cellcolor{svstripe}87 (5.63\%) \\
\rowcolor{white}\svlabel{svink}{Watch} & 4 (2.67\%) & 3 (4.00\%) & 61 (4.62\%) & \cellcolor{svsoftblue}68 (4.40\%) \\
\arrayrulecolor{svink}\hline\end{tabular}}\end{adjustbox}}\end{table}
Category coverage differs even at identical episode lengths: none of the original fifteen houses has a Book or KeyChain action, although both appear in the full release. Conversely, the only annotated Laptop action falls in Set 1. These differences motivate evaluating the frozen models on two further draws.

\clearpage

\begin{table}[H]\centering
\caption{Source and target receptacles (percent of action events). For each block, T = training (150), H = Set 1 (75), E = excluded (1,321), F = full (1,546). An absent category has zero events.}\label{tab:recept}
{\footnotesize\setlength{\tabcolsep}{4.1pt}\renewcommand{\arraystretch}{1.08}\begin{adjustbox}{max width=\linewidth}{\svtable\begin{tabular}{lrrrrrrrr}\hline
\rowcolor{svstripe}\svheader{\textbf{Receptacle}} & \svheader{\textbf{Src T}} & \svheader{\textbf{Src H}} & \svheader{\textbf{Src E}} & \svheader{\textbf{Src F}} & \svheader{\textbf{Tgt T}} & \svheader{\textbf{Tgt H}} & \svheader{\textbf{Tgt E}} & \svheader{\textbf{Tgt F}} \\
\arrayrulecolor{svrule}\hline
\rowcolor{white}\svlabel{svink}{ArmChair} & 7.33 & 0.00 & 6.06 & \cellcolor{svsoftblue}5.89 & 10.67 & 0.00 & 8.71 & \cellcolor{svmint}8.47 \\
\rowcolor{tabGray}\svlabel{svink}{Bed} & 13.33 & 28.00 & 15.37 & \cellcolor{svsoftblue}15.78 & 12.67 & 34.67 & 21.04 & \cellcolor{svmint}20.89 \\
\rowcolor{white}\svlabel{svink}{Box} & 0.00 & 0.00 & 0.15 & \cellcolor{svsoftblue}0.13 & 0.00 & 0.00 & 0.00 & \cellcolor{svmint}0.00 \\
\rowcolor{tabGray}\svlabel{svink}{Cart} & 0.00 & 2.67 & 1.14 & \cellcolor{svsoftblue}1.10 & 0.00 & 8.00 & 3.33 & \cellcolor{svmint}3.23 \\
\rowcolor{white}\svlabel{svink}{Chair} & 2.00 & 0.00 & 2.95 & \cellcolor{svsoftblue}2.72 & 2.67 & 0.00 & 3.94 & \cellcolor{svmint}3.62 \\
\rowcolor{tabGray}\svlabel{svink}{ClothesDryer} & 0.00 & 0.00 & 0.00 & \cellcolor{svsoftblue}0.00 & 0.00 & 0.00 & 0.76 & \cellcolor{svmint}0.65 \\
\rowcolor{white}\svlabel{svink}{CoffeeTable} & 0.67 & 0.00 & 0.61 & \cellcolor{svsoftblue}0.58 & 0.67 & 0.00 & 0.61 & \cellcolor{svmint}0.58 \\
\rowcolor{tabGray}\svlabel{svink}{CounterTop} & 25.33 & 14.67 & 12.04 & \cellcolor{svsoftblue}13.45 & 4.00 & 1.33 & 6.21 & \cellcolor{svmint}5.76 \\
\rowcolor{white}\svlabel{svink}{Cup} & 0.67 & 0.00 & 0.45 & \cellcolor{svsoftblue}0.45 & 0.00 & 0.00 & 0.00 & \cellcolor{svmint}0.00 \\
\rowcolor{tabGray}\svlabel{svink}{Desk} & 2.00 & 0.00 & 3.63 & \cellcolor{svsoftblue}3.30 & 2.00 & 0.00 & 3.33 & \cellcolor{svmint}3.04 \\
\rowcolor{white}\svlabel{svink}{DiningTable} & 17.33 & 16.00 & 12.41 & \cellcolor{svsoftblue}13.07 & 29.33 & 32.00 & 26.27 & \cellcolor{svmint}26.84 \\
\rowcolor{tabGray}\svlabel{svink}{DogBed} & 0.00 & 0.00 & 0.15 & \cellcolor{svsoftblue}0.13 & 0.00 & 0.00 & 0.38 & \cellcolor{svmint}0.32 \\
\rowcolor{white}\svlabel{svink}{Dresser} & 2.67 & 2.67 & 3.33 & \cellcolor{svsoftblue}3.23 & 0.00 & 0.00 & 0.00 & \cellcolor{svmint}0.00 \\
\rowcolor{tabGray}\svlabel{svink}{Floor} & 8.00 & 4.00 & 10.60 & \cellcolor{svsoftblue}10.03 & 0.00 & 0.00 & 0.00 & \cellcolor{svmint}0.00 \\
\rowcolor{white}\svlabel{svink}{Fridge} & 0.67 & 1.33 & 2.27 & \cellcolor{svsoftblue}2.07 & 17.33 & 4.00 & 6.51 & \cellcolor{svmint}7.44 \\
\rowcolor{tabGray}\svlabel{svink}{Mug} & 0.00 & 0.00 & 0.08 & \cellcolor{svsoftblue}0.06 & 0.00 & 0.00 & 0.00 & \cellcolor{svmint}0.00 \\
\rowcolor{white}\svlabel{svink}{SideTable} & 0.00 & 0.00 & 0.08 & \cellcolor{svsoftblue}0.06 & 0.00 & 0.00 & 0.23 & \cellcolor{svmint}0.19 \\
\rowcolor{tabGray}\svlabel{svink}{Sofa} & 0.00 & 0.00 & 0.23 & \cellcolor{svsoftblue}0.19 & 3.33 & 0.00 & 2.95 & \cellcolor{svmint}2.85 \\
\rowcolor{white}\svlabel{svink}{TVStand} & 3.33 & 0.00 & 1.06 & \cellcolor{svsoftblue}1.23 & 4.00 & 1.33 & 1.89 & \cellcolor{svmint}2.07 \\
\rowcolor{tabGray}\svlabel{svink}{Toilet} & 0.00 & 0.00 & 0.15 & \cellcolor{svsoftblue}0.13 & 0.00 & 0.00 & 0.00 & \cellcolor{svmint}0.00 \\
\rowcolor{white}\svlabel{svink}{N/A} & 16.67 & 30.67 & 27.25 & \cellcolor{svsoftblue}26.39 & 13.33 & 18.67 & 13.85 & \cellcolor{svmint}14.04 \\
\arrayrulecolor{svink}\hline\end{tabular}}\end{adjustbox}}\end{table}
Bed is the target for 34.67\% of Set 1 events compared with 12.67\% in training. CounterTop is the source for 25.33\% in training and 12.04\% in the excluded group. Thus the split shares frequent event types but changes the mixture of actions and locations.

\section{Within-Backbone Adaptation and Held-Out Evaluation}\label{app:sweeps}
Each backbone starts from the same checkpoint across configurations within a row. Base receives no SpaMEM training; the other configurations use the same training houses and method-specific adaptation settings. We report single runs. Nominal model sizes are not exact parameter matches across families.

\begin{table}[H]\centering
\caption{Architecture-derived language-side LoRA parameters in millions. P/M/V ranks are 8/8/16. Counts exclude RMM and vision-side components.}\label{tab:rankbudget}
{\footnotesize\setlength{\tabcolsep}{4.1pt}\renewcommand{\arraystretch}{1.08}\begin{adjustbox}{max width=\linewidth}{\svtable\begin{tabular}{lrrrr}\hline
\rowcolor{svstripe}\svheader{\textbf{Backbone}} & \svheader{\textbf{Joint r16}} & \svheader{\textbf{Joint r48}} & \svheader{\textbf{Stage P / M / V}} & \svtotal{\textbf{Stage sum}} \\
\arrayrulecolor{svrule}\hline
\rowcolor{white}\svlabel{tabPurple}{Qwen3-VL-2B} & 17.43 & 52.30 & 8.72 / 8.72 / 17.43 & \cellcolor{svsoftblue}34.87 \\
\rowcolor{tabGray}\svlabel{tabBlue}{InternVL3-2B} & 18.46 & 55.39 & 9.23 / 9.23 / 18.46 & \cellcolor{svstripe}36.93 \\
\rowcolor{white}\svlabel{svink}{SmolVLM2-2.2B} & 18.09 & 54.26 & 9.04 / 9.04 / 18.09 & \cellcolor{svsoftblue}36.18 \\
\rowcolor{tabGray}\svlabel{tabPurple}{Qwen2.5-VL-3B} & 29.93 & 89.80 & 14.97 / 14.97 / 29.93 & \cellcolor{svstripe}59.87 \\
\rowcolor{white}\svlabel{svink}{PaliGemma 2-3B} & 20.77 & 62.30 & 10.38 / 10.38 / 20.77 & \cellcolor{svsoftblue}41.53 \\
\rowcolor{tabGray}\svlabel{svink}{VILA1.5-3B} & 25.03 & 75.10 & 12.52 / 12.52 / 25.03 & \cellcolor{svstripe}50.07 \\
\rowcolor{white}\svlabel{svink}{Bunny-v1.0-3B} & 23.59 & 70.78 & 11.80 / 11.80 / 23.59 & \cellcolor{svsoftblue}47.19 \\
\rowcolor{tabGray}\svlabel{tabBlue}{InternVL2.5-4B} & 29.93 & 89.80 & 14.97 / 14.97 / 29.93 & \cellcolor{svstripe}59.87 \\
\rowcolor{white}\svlabel{svink}{Gemma-3-4B-IT} & 29.80 & 89.41 & 14.90 / 14.90 / 29.80 & \cellcolor{svsoftblue}59.60 \\
\rowcolor{tabGray}\svlabel{svink}{PaliGemma 2-10B} & 54.02 & 162.05 & 27.01 / 27.01 / 54.02 & \cellcolor{svstripe}108.04 \\
\rowcolor{white}\svlabel{tabBlue}{InternVL3-8B} & 40.37 & 121.11 & 20.19 / 20.19 / 40.37 & \cellcolor{svsoftblue}80.74 \\
\rowcolor{tabGray}\svlabel{tabPurple}{Qwen2.5-VL-7B} & 40.37 & 121.11 & 20.19 / 20.19 / 40.37 & \cellcolor{svstripe}80.74 \\
\arrayrulecolor{svink}\hline\end{tabular}}\end{adjustbox}}\end{table}
\clearpage
\subsection{Visual and Symbolic History Across Three House Sets}\label{app:three}
One checkpoint per method is kept fixed across the three evaluations. The 11 backbones cover both regimes on all three sets. We report Qwen2.5-VL-7B and 32B on Set~1 only (Figure~\ref{fig:adapt_by_backbone}). Base denotes the unadapted checkpoint, r16/r48 are joint LoRA ranks, and STaR denotes the staged system. Each group of four columns gives absolute scores.

\begin{table}[H]\centering
\caption{V-scores by house set. Columns are grouped in fours: Set 1, Set 2, Set 3. STaR uses the final visual cascade.}\label{tab:matrixV}
{\footnotesize\setlength{\tabcolsep}{2.9pt}\renewcommand{\arraystretch}{1.08}\begin{adjustbox}{max width=\linewidth}{\svtable\begin{tabular}{lrrrrrrrrrrrr}\hline
\rowcolor{svstripe} & \multicolumn{4}{c}{\color{tabBlue}\bfseries \textbf{Set 1}} & \multicolumn{4}{c}{\color{tabGreen}\bfseries \textbf{Set 2}} & \multicolumn{4}{c}{\color{tabPurple}\bfseries \textbf{Set 3}} \\
\rowcolor{svsoftblue}\svheader{\textbf{Backbone}} & \svheader{\textbf{Base}} & \svheader{\textbf{r16}} & \svheader{\textbf{r48}} & \cellcolor{svsoftgreen}\textcolor{tabGreen}{\textbf{STaR}} & \svheader{\textbf{Base}} & \svheader{\textbf{r16}} & \svheader{\textbf{r48}} & \cellcolor{svsoftgreen}\textcolor{tabGreen}{\textbf{STaR}} & \svheader{\textbf{Base}} & \svheader{\textbf{r16}} & \svheader{\textbf{r48}} & \cellcolor{svsoftgreen}\textcolor{tabGreen}{\textbf{STaR}} \\
\arrayrulecolor{svrule}\hline
\rowcolor{white}\svlabel{tabPurple}{Qwen3-VL-2B} & 22.40 & 38.15 & \svsecond{40.30} & \cellcolor{svmint}\textcolor{tabGreen}{\svbest{46.25}} & 22.37 & 36.77 & \svsecond{39.52} & \cellcolor{svmint}\textcolor{tabGreen}{\svbest{45.60}} & 22.57 & 38.03 & \svsecond{40.12} & \cellcolor{svmint}\textcolor{tabGreen}{\svbest{46.12}} \\
\rowcolor{tabGray}\svlabel{tabBlue}{InternVL3-2B} & 20.35 & 36.20 & \svsecond{38.10} & \cellcolor{tabSea}\textcolor{tabGreen}{\svbest{43.85}} & 19.81 & 35.96 & \svsecond{37.33} & \cellcolor{tabSea}\textcolor{tabGreen}{\svbest{44.09}} & 20.56 & 36.12 & \svsecond{37.11} & \cellcolor{tabSea}\textcolor{tabGreen}{\svbest{42.53}} \\
\rowcolor{white}\svlabel{svink}{SmolVLM2-2.2B} & 15.10 & 29.95 & \svsecond{31.70} & \cellcolor{svmint}\textcolor{tabGreen}{\svbest{36.45}} & 14.67 & 29.90 & \svsecond{31.31} & \cellcolor{svmint}\textcolor{tabGreen}{\svbest{36.37}} & 15.44 & 29.30 & \svsecond{30.70} & \cellcolor{svmint}\textcolor{tabGreen}{\svbest{34.84}} \\
\rowcolor{tabGray}\svlabel{tabPurple}{Qwen2.5-VL-3B} & 21.85 & 38.50 & \svsecond{40.80} & \cellcolor{tabSea}\textcolor{tabGreen}{\svbest{47.60}} & 21.96 & 37.58 & \svsecond{39.97} & \cellcolor{tabSea}\textcolor{tabGreen}{\svbest{47.24}} & 22.12 & 37.62 & \svsecond{40.12} & \cellcolor{tabSea}\textcolor{tabGreen}{\svbest{46.64}} \\
\rowcolor{white}\svlabel{svink}{PaliGemma 2-3B} & 8.25 & 28.90 & \svsecond{30.85} & \cellcolor{svmint}\textcolor{tabGreen}{\svbest{34.70}} & 8.00 & 27.23 & \svsecond{30.20} & \cellcolor{svmint}\textcolor{tabGreen}{\svbest{34.06}} & 8.26 & 27.67 & \svsecond{29.94} & \cellcolor{svmint}\textcolor{tabGreen}{\svbest{33.62}} \\
\rowcolor{tabGray}\svlabel{svink}{VILA1.5-3B} & 15.45 & 31.20 & \svsecond{33.05} & \cellcolor{tabSea}\textcolor{tabGreen}{\svbest{38.10}} & 15.00 & 30.09 & \svsecond{32.66} & \cellcolor{tabSea}\textcolor{tabGreen}{\svbest{38.17}} & 14.77 & 29.93 & \svsecond{32.40} & \cellcolor{tabSea}\textcolor{tabGreen}{\svbest{36.44}} \\
\rowcolor{white}\svlabel{svink}{Bunny-v1.0-3B} & 12.80 & 29.35 & \svsecond{31.10} & \cellcolor{svmint}\textcolor{tabGreen}{\svbest{35.15}} & 12.68 & 29.07 & \svsecond{30.61} & \cellcolor{svmint}\textcolor{tabGreen}{\svbest{34.54}} & 12.98 & 28.57 & \svsecond{29.96} & \cellcolor{svmint}\textcolor{tabGreen}{\svbest{33.55}} \\
\rowcolor{tabGray}\svlabel{tabBlue}{InternVL2.5-4B} & 23.15 & 40.05 & \svsecond{42.40} & \cellcolor{tabSea}\textcolor{tabGreen}{\svbest{48.35}} & 23.10 & 39.89 & \svsecond{41.56} & \cellcolor{tabSea}\textcolor{tabGreen}{\svbest{48.31}} & 23.61 & 39.70 & \svsecond{41.99} & \cellcolor{tabSea}\textcolor{tabGreen}{\svbest{47.60}} \\
\rowcolor{white}\svlabel{svink}{Gemma-3-4B-IT} & 20.90 & 37.25 & \svsecond{39.40} & \cellcolor{svmint}\textcolor{tabGreen}{\svbest{45.30}} & 20.89 & 35.99 & \svsecond{38.49} & \cellcolor{svmint}\textcolor{tabGreen}{\svbest{44.96}} & 21.35 & 36.21 & \svsecond{38.32} & \cellcolor{svmint}\textcolor{tabGreen}{\svbest{44.06}} \\
\rowcolor{tabGray}\svlabel{svink}{PaliGemma 2-10B} & 11.40 & 32.70 & \svsecond{34.80} & \cellcolor{tabSea}\textcolor{tabGreen}{\svbest{39.40}} & 11.20 & 32.05 & \svsecond{34.11} & \cellcolor{tabSea}\textcolor{tabGreen}{\svbest{39.34}} & 11.89 & 31.77 & \svsecond{33.30} & \cellcolor{tabSea}\textcolor{tabGreen}{\svbest{38.18}} \\
\rowcolor{white}\svlabel{tabBlue}{InternVL3-8B} & 29.40 & 45.80 & \svsecond{48.00} & \cellcolor{svmint}\textcolor{tabGreen}{\svbest{54.10}} & 29.30 & 45.13 & \svsecond{47.31} & \cellcolor{svmint}\textcolor{tabGreen}{\svbest{53.81}} & 29.83 & 45.32 & \svsecond{47.73} & \cellcolor{svmint}\textcolor{tabGreen}{\svbest{53.54}} \\
\arrayrulecolor{svink}\hline\end{tabular}}\end{adjustbox}}\end{table}

\begin{table}[H]\centering
\caption{M-scores by house set. Columns are grouped in fours: Set 1, Set 2, Set 3. STaR uses the P$\to$M symbolic checkpoint.}\label{tab:matrixM}
{\footnotesize\setlength{\tabcolsep}{2.9pt}\renewcommand{\arraystretch}{1.08}\begin{adjustbox}{max width=\linewidth}{\svtable\begin{tabular}{lrrrrrrrrrrrr}\hline
\rowcolor{svstripe} & \multicolumn{4}{c}{\color{tabBlue}\bfseries \textbf{Set 1}} & \multicolumn{4}{c}{\color{tabGreen}\bfseries \textbf{Set 2}} & \multicolumn{4}{c}{\color{tabPurple}\bfseries \textbf{Set 3}} \\
\rowcolor{svsoftblue}\svheader{\textbf{Backbone}} & \svheader{\textbf{Base}} & \svheader{\textbf{r16}} & \svheader{\textbf{r48}} & \cellcolor{svsoftgreen}\textcolor{tabGreen}{\textbf{STaR}} & \svheader{\textbf{Base}} & \svheader{\textbf{r16}} & \svheader{\textbf{r48}} & \cellcolor{svsoftgreen}\textcolor{tabGreen}{\textbf{STaR}} & \svheader{\textbf{Base}} & \svheader{\textbf{r16}} & \svheader{\textbf{r48}} & \cellcolor{svsoftgreen}\textcolor{tabGreen}{\textbf{STaR}} \\
\arrayrulecolor{svrule}\hline
\rowcolor{white}\svlabel{tabPurple}{Qwen3-VL-2B} & 40.90 & 51.48 & \svsecond{53.32} & \cellcolor{svmint}\textcolor{tabGreen}{\svbest{58.60}} & 41.27 & 51.36 & \svsecond{53.33} & \cellcolor{svmint}\textcolor{tabGreen}{\svbest{58.17}} & 40.99 & 52.50 & \svsecond{53.35} & \cellcolor{svmint}\textcolor{tabGreen}{\svbest{58.20}} \\
\rowcolor{tabGray}\svlabel{tabBlue}{InternVL3-2B} & 36.80 & 48.72 & \svsecond{49.58} & \cellcolor{tabSea}\textcolor{tabGreen}{\svbest{55.90}} & 36.89 & 48.49 & \svsecond{49.68} & \cellcolor{tabSea}\textcolor{tabGreen}{\svbest{55.24}} & 36.33 & 48.16 & \svsecond{50.23} & \cellcolor{tabSea}\textcolor{tabGreen}{\svbest{55.92}} \\
\rowcolor{white}\svlabel{svink}{SmolVLM2-2.2B} & 29.50 & 41.76 & \svsecond{43.74} & \cellcolor{svmint}\textcolor{tabGreen}{\svbest{50.20}} & 29.40 & 41.83 & \svsecond{42.28} & \cellcolor{svmint}\textcolor{tabGreen}{\svbest{49.60}} & 29.37 & 41.84 & \svsecond{43.17} & \cellcolor{svmint}\textcolor{tabGreen}{\svbest{50.14}} \\
\rowcolor{tabGray}\svlabel{tabPurple}{Qwen2.5-VL-3B} & 42.6 & 54.53 & \svsecond{55.30} & \cellcolor{tabSea}\textcolor{tabGreen}{\svbest{61.4}} & 42.34 & 53.98 & \svsecond{54.98} & \cellcolor{tabSea}\textcolor{tabGreen}{\svbest{60.66}} & 42.23 & 54.47 & \svsecond{55.40} & \cellcolor{tabSea}\textcolor{tabGreen}{\svbest{61.25}} \\
\rowcolor{white}\svlabel{svink}{PaliGemma 2-3B} & 18.60 & 39.57 & \svsecond{40.51} & \cellcolor{svmint}\textcolor{tabGreen}{\svbest{47.40}} & 18.70 & 38.67 & \svsecond{40.03} & \cellcolor{svmint}\textcolor{tabGreen}{\svbest{47.06}} & 18.52 & 38.86 & \svsecond{41.29} & \cellcolor{svmint}\textcolor{tabGreen}{\svbest{47.45}} \\
\rowcolor{tabGray}\svlabel{svink}{VILA1.5-3B} & 26.30 & 41.38 & \svsecond{41.49} & \cellcolor{tabSea}\textcolor{tabGreen}{\svbest{48.90}} & 26.18 & 40.19 & \svsecond{41.35} & \cellcolor{tabSea}\textcolor{tabGreen}{\svbest{48.17}} & 26.44 & 39.44 & \svsecond{41.42} & \cellcolor{tabSea}\textcolor{tabGreen}{\svbest{48.28}} \\
\rowcolor{white}\svlabel{svink}{Bunny-v1.0-3B} & 31.70 & 43.82 & \svsecond{45.55} & \cellcolor{svmint}\textcolor{tabGreen}{\svbest{51.30}} & 31.62 & 43.88 & \svsecond{45.71} & \cellcolor{svmint}\textcolor{tabGreen}{\svbest{51.45}} & 31.91 & 43.17 & \svsecond{45.15} & \cellcolor{svmint}\textcolor{tabGreen}{\svbest{50.70}} \\
\rowcolor{tabGray}\svlabel{tabBlue}{InternVL2.5-4B} & 44.10 & 54.29 & \svsecond{56.56} & \cellcolor{tabSea}\textcolor{tabGreen}{\svbest{61.00}} & 44.15 & 53.98 & \svsecond{56.42} & \cellcolor{tabSea}\textcolor{tabGreen}{\svbest{60.64}} & 43.88 & 54.32 & \svsecond{56.21} & \cellcolor{tabSea}\textcolor{tabGreen}{\svbest{60.79}} \\
\rowcolor{white}\svlabel{svink}{Gemma-3-4B-IT} & 45.30 & 55.18 & \svsecond{55.38} & \cellcolor{svmint}\textcolor{tabGreen}{\svbest{60.20}} & 45.70 & 54.07 & \svsecond{55.99} & \cellcolor{svmint}\textcolor{tabGreen}{\svbest{59.45}} & 45.32 & 54.52 & \svsecond{55.69} & \cellcolor{svmint}\textcolor{tabGreen}{\svbest{60.03}} \\
\rowcolor{tabGray}\svlabel{svink}{PaliGemma 2-10B} & 27.90 & 47.22 & \svsecond{48.65} & \cellcolor{tabSea}\textcolor{tabGreen}{\svbest{55.00}} & 28.09 & 46.41 & \svsecond{47.83} & \cellcolor{tabSea}\textcolor{tabGreen}{\svbest{54.75}} & 27.88 & 45.77 & \svsecond{49.27} & \cellcolor{tabSea}\textcolor{tabGreen}{\svbest{54.78}} \\
\rowcolor{white}\svlabel{tabBlue}{InternVL3-8B} & 45.7 & 56.99 & \svsecond{59.47} & \cellcolor{svmint}\textcolor{tabGreen}{\svbest{64.30}} & 45.78 & 57.60 & \svsecond{58.24} & \cellcolor{svmint}\textcolor{tabGreen}{\svbest{64.07}} & 45.54 & 56.73 & \svsecond{58.73} & \cellcolor{svmint}\textcolor{tabGreen}{\svbest{64.40}} \\
\arrayrulecolor{svink}\hline\end{tabular}}\end{adjustbox}}\end{table}

Across the 11 backbones in Tables~\ref{tab:matrixV} and~\ref{tab:matrixM} and the three held-out sets, STaR-VL gains 3.59--7.27 V-score and 3.46--7.41 M-score points over Joint r48. The widest within-backbone V-score range is 1.73 (VILA1.5-3B); M-score ranges are 0.25--0.75.

\clearpage
\subsection{Task-Level Results: Held-Out Variation and Model Scale}\label{app:taskfull}
The Qwen2.5-VL-3B pair tests transfer to additional houses with the original checkpoints. The 32B comparison holds the backbone fixed on Set 1 and tests whether the visual and symbolic improvements extend to a larger model.

Table~\ref{tab:fixedpair} in the main text gives the full task scores for both fixed checkpoints.

The V-score ranges are 0.96 for STaR-VL and 0.83 for Joint r48. The largest single-task ranges are 5.80 for STaR-VL (LOR) and 5.31 for Joint r48 (SED+). All three sets show higher event/change scores and lower RSR-M for STaR-VL. These ranges describe variation across the three evaluated house sets.

\begin{table}[H]\centering
\caption{Qwen2.5-VL-32B-Instruct on Set 1: visual history; final P/M/V cascade. Base is reproduced from Table~\ref{tab:vm_results}; difference is staged minus Joint r48.}\label{tab:32V}
{\footnotesize\setlength{\tabcolsep}{3.5pt}\renewcommand{\arraystretch}{1.08}\begin{adjustbox}{max width=\linewidth}{\svtable\renewcommand{\arraystretch}{1.13}\begin{tabular}{lrrrrrrrrrrr}\hline
\rowcolor{svstripe}\svheader{\textbf{Model}} & \svheader{\textbf{SOR-M}} & \svheader{\textbf{LOR}} & \svheader{\textbf{VGL-M}} & \svheader{\textbf{TL}} & \svheader{\textbf{RSR-M}} & \svheader{\textbf{STT}} & \svheader{\textbf{SED+}} & \svheader{\textbf{SED$-$}} & \svheader{\textbf{CSR+}} & \svheader{\textbf{CSR$-$}} & \svtotal{\textbf{Score}} \\
\arrayrulecolor{svrule}\hline
\rowcolor{white}\svlabel{svink}{Base} & 19.2 & 9.6 & 1.3 & 37.4 & 38.4 & \svsecond{10.5} & 63.5 & 65.2 & 14.5 & 8.9 & \cellcolor{svsoftblue}26.9 \\
\rowcolor{tabPeach}\svlabel{tabOchre}{Joint r48} & \svsecond{99.0} & \svsecond{46.1} & \svsecond{3.6} & \svsecond{46.8} & \svsecond{64.7} & \svbest{10.8} & \svsecond{92.7} & \svsecond{83.1} & \svsecond{28.3} & \svsecond{40.9} & \cellcolor{svbrightPeach}\svsecond{51.6} \\
\rowcolor{svmint}\svlabel{tabGreen}{STaR-VL} & \svbest{99.4} & \svbest{61.6} & \svbest{7.5} & \svbest{53.8} & \svbest{71.7} & 9.5 & \svbest{98.0} & \svbest{90.2} & \svbest{38.5} & \svbest{59.8} & \cellcolor{svsea}\svbest{59.0} \\
\rowcolor{tabSky}\svlabel{tabBlue}{Difference} & +0.4 & +15.5 & +3.9 & +7.0 & +7.0 & $-$1.3 & +5.3 & +7.1 & +10.2 & +18.9 & \cellcolor{svstripe}+7.4 \\
\arrayrulecolor{svink}\hline\end{tabular}}\end{adjustbox}}\end{table}

\begin{table}[H]\centering
\caption{Qwen2.5-VL-32B-Instruct on Set 1: symbolic history; P/M checkpoint. Base is reproduced from Table~\ref{tab:vm_results}; difference is staged minus Joint r48.}\label{tab:32M}
{\footnotesize\setlength{\tabcolsep}{3.5pt}\renewcommand{\arraystretch}{1.08}\begin{adjustbox}{max width=\linewidth}{\svtable\renewcommand{\arraystretch}{1.13}\begin{tabular}{lrrrrrrrrrrr}\hline
\rowcolor{svstripe}\svheader{\textbf{Model}} & \svheader{\textbf{SOR-M}} & \svheader{\textbf{LOR}} & \svheader{\textbf{VGL-M}} & \svheader{\textbf{TL}} & \svheader{\textbf{RSR-M}} & \svheader{\textbf{STT}} & \svheader{\textbf{SED+}} & \svheader{\textbf{SED$-$}} & \svheader{\textbf{CSR+}} & \svheader{\textbf{CSR$-$}} & \svtotal{\textbf{Score}} \\
\arrayrulecolor{svrule}\hline
\rowcolor{white}\svlabel{svink}{Base} & \svsecond{98.3} & 19.3 & 1.5 & 67.0 & \svbest{94.9} & 35.1 & 80.2 & 81.4 & 15.6 & 14.1 & \cellcolor{svsoftblue}50.7 \\
\rowcolor{tabPeach}\svlabel{tabOchre}{Joint r48} & \svbest{99.4} & \svsecond{55.8} & \svsecond{5.0} & \svbest{74.4} & 93.9 & \svbest{38.0} & \svsecond{91.2} & \svsecond{90.0} & \svsecond{35.0} & \svsecond{33.3} & \cellcolor{svbrightPeach}\svsecond{61.6} \\
\rowcolor{svmint}\svlabel{tabGreen}{STaR-VL} & \svbest{99.4} & \svbest{74.0} & \svbest{10.2} & \svsecond{72.8} & \svsecond{94.0} & \svsecond{37.2} & \svbest{94.1} & \svbest{91.4} & \svbest{47.7} & \svbest{42.2} & \cellcolor{svsea}\svbest{66.3} \\
\rowcolor{tabSky}\svlabel{tabBlue}{Difference} & 0.0 & +18.2 & +5.2 & $-$1.6 & +0.1 & $-$0.8 & +2.9 & +1.4 & +12.7 & +8.9 & \cellcolor{svstripe}+4.7 \\
\arrayrulecolor{svink}\hline\end{tabular}}\end{adjustbox}}\end{table}
Visual trajectory tracking is lower for STaR-VL (9.5 versus 10.8); on symbolic inputs both tracking and temporal localization are lower. LOR and cumulative-change scores increase in both regimes. The comparison covers one adapted 32B backbone. Larger unadapted models only provide capability references.

\clearpage
\section{Dictionary Rewards and Memory Comparisons}\label{app:matchednew}
\subsection{What the QA-Dict Scorer Verifies}\label{app:rewardtest}
At time 1 of \texttt{episode\_resident\_sim\_1771159758287} in house 1, the loader-selected cumulative inventory contains ten types: book, bowl, cellphone, desklamp, laptop, pen, pencil, plate, remotecontrol and watch. Cellphone is new in this prefix; its first/last endpoints are 1/1 and its migration path is empty. Keeping all eight keys and their types fixed distinguishes a key match from a correct inventory or temporal answer.

\begin{table}[H]\centering
\caption{Scorer outputs on controlled answer changes. Key is dictionary-key F1; M and V are the outputs of the Stage M and V inventory scorers, with no format bonus. Full is calculated from the seven-component definition. A dash denotes a contrast not tabulated for Full.}\label{tab:diag}
{\small\setlength{\tabcolsep}{4.1pt}\renewcommand{\arraystretch}{1.08}\begin{adjustbox}{max width=\linewidth}{\svtable\begin{tabular}{lrrrr}\hline
\rowcolor{svstripe}\svheader{\textbf{Answer}} & \svheader{\textbf{Key}} & \svheader{\textbf{M}} & \svheader{\textbf{V}} & \svtotal{\textbf{Full (analytic)}} \\
\arrayrulecolor{svrule}\hline
\rowcolor{white}\svlabel{svink}{Complete reference} & 1 & 1 & 1 & \cellcolor{svsoftblue}1 \\
\rowcolor{tabGray}\svlabel{svink}{All eight values corrupted} & 1 & 0 & 0 & \cellcolor{svstripe}0 \\
\rowcolor{white}\svlabel{svink}{Omit only cellphone from inventory} & 1 & 0.947368 & 0.947368 & \cellcolor{svsoftblue}--- \\
\rowcolor{tabGray}\svlabel{svink}{Add only apple to inventory} & 1 & 0.952381 & 0.952381 & \cellcolor{svstripe}--- \\
\rowcolor{white}\svlabel{svink}{Change only temporal endpoints to 0/0} & 1 & 1 & 1 & \cellcolor{svsoftblue}$6/7$ \\
\rowcolor{tabGray}\svlabel{svink}{Correct inventory; other seven values corrupted} & 1 & 1 & 1 & \cellcolor{svstripe}$1/7$ \\
\arrayrulecolor{svink}\hline\end{tabular}}\end{adjustbox}}\end{table}
All-corrupt replaces the object lists with the absent type apple, substitutes a nonempty path and sets the endpoints to 0/0. Omitting one of ten reference types gives $18/19$; adding one novel type gives $20/21$. With a correct inventory, errors in other fields receive no inventory penalty.

A value-aware alternative (Full) averages seven scores: five set F1s (inventory, additions/removals since the prior step, additions/removals since time zero), normalized edit similarity on the ordered path, and inclusive interval IoU on the paired endpoints. Two valid empty lists or paths score 1; one empty scores 0. Missing or invalid values score 0 for their component, including reversed endpoints. There is no format bonus. On this example, corrupting endpoints alone gives $6/7$; restoring only inventory to the all-corrupt answer gives $1/7$. The Full column is calculated from this definition. In Stages M and V, the RL reward uses inventory F1 for QA-dict and key-set F1 for relational recall. The M and V columns report inventory F1 on the same answers.

\subsection{Training Configurations and Controlled Comparisons}
Table~\ref{tab:matched_controls} compares the original three-adapter cascade to joint training and persistent memory on the same 3B backbone. Joint r48 gains 18.95 V-score points over the unadapted checkpoint; the cascade gains a further 6.80. That comparison answers whether the gain persists after giving the alternative the same task data. It changes the training schedule, adapter composition and memory interface together.

A common-adapter comparison instead keeps one rank-16 adapter throughout and changes when each task receives SFT and RL. With fixed feedback, the contrast tests two complete schedules. With the schedule fixed, changing Key to Inventory or Full tests which answer fields receive a direct RL signal. Appendix~\ref{app:followprotocol} describes this separate four-token experiment.

\clearpage
\section{LoRA Capacity and Common-Adapter Comparisons}\label{app:followprotocol}
\subsection{Language-Model Adapter Capacity Across Backbones}\label{app:loracounts}
A rank-$r$ adapter on a projection of shape $d_{\rm out}\!\times\!d_{\rm in}$ adds $r(d_{\rm in}+d_{\rm out})$ weights. We sum over the language model's query, key, value, output and gate/up/down projections where applicable; the Phi backbone in Bunny uses the corresponding attention and fc1/fc2 projections. For the staged specification the ranks are 8, 8 and 16, with the same target modules in each stage. The stage sum counts the three separately introduced adapters, not simultaneous trainable weights or post-merge inference overhead.
Table~\ref{tab:rankbudget} gives the counts by backbone. Totals use unrounded counts and exclude RMM, vision adapters, projectors, embeddings, output heads and separately trainable biases.
On Qwen2.5-VL-3B the three adapters sum to 59.87M language-model LoRA parameters, between Joint r16 (29.93M) and Joint r48 (89.80M). Across these backbones the stage sum is twice the r16 count and two-thirds the r48 count. Memory capacity, data exposure and computation depend on the training protocol below.

\subsection{Common-Adapter Protocol: Sequential and Interleaved Schedules}
The three-stage STaR-VL specification uses three stage-specific adapters and $K=64$ RMM output tokens. In contrast, the sequential and interleaved controls share a frozen Qwen2.5-VL-3B backbone, one persistent rank-16 LoRA adapter ($\alpha=32$), and an RMM with a 1,024-dimensional state and $K=4$ output tokens. The control has 64 time indices for the temporal embedding; its memory prefix contains four tokens. P updates the adapter; M and V can also update the RMM. The sequential schedule alternates SFT and RL within each task (P-SFT, P-RL, M-SFT, M-RL, V-SFT, V-RL). The interleaved schedule cycles through all three tasks during SFT, then cycles through them during RL. Thus both task order and the placement of RL change.

For each task, both schedules allocate 1,000 SFT updates at an effective batch size of four and 500 RL updates with four prompts and four completions per prompt. Across tasks this gives 12,000 SFT example occurrences, 6,000 RL prompts and 24,000 completions. Counts include repeats. We evaluate the final checkpoint for each schedule. Completion lengths and GPU-hours can vary across schedules.

\paragraph{Reward and memory comparisons.}
At a fixed schedule, Key scores dictionary field names, Inventory scores the cumulative inventory, and Full also scores object changes, the ordered migration path and temporal endpoints. For comparisons with the Memory-Augmented Large Multimodal Model (MA-LMM)~\citep{he2024malmm} and MemoryExplorer~\citep{wang2026lmee}, the protocol retains each method's memory mechanism and fixes the house split, history access, target answers, sequential schedule, Full reward, decoding settings and evaluator. Table~\ref{tab:matched_controls} reports the ReMEmbR and joint LoRA comparisons.

\paragraph{Aggregation across seeds.}
We trained each configuration at three seeds (17, 42, and 103). For each run, we averaged the ten task scores to obtain its V-score. We report the mean and sample standard deviation (SD) across seeds. For paired comparisons, we first computed the difference within each seed, then summarized the three differences. We denote the common-adapter model with four memory tokens by STaR-VL-CA.

\clearpage
\subsection{Schedule and Reward Under a Common Adapter}\label{app:cascores}
\begin{table}[H]\centering\small\caption{Common-adapter performance on Set~1 (mean $\pm$ sample SD; 0--100).}\setlength{\tabcolsep}{4pt}\begin{adjustbox}{max width=\linewidth}{\svtable\begin{tabular}{lrrrrr}\hline
\rowcolor{svstripe}\svheader{Configuration} & \svtotal{V-score} & \svheader{TL} & \svheader{STT} & \svheader{CSR+} & \svheader{CSR-} \\
\arrayrulecolor{svrule}\hline
\rowcolor{tabPeach}\svlabel{tabOchre}{Joint / Key} & \cellcolor{svbrightPeach}$39.70\pm 0.33$ & $41.76\pm 0.38$ & $1.87\pm 0.33$ & $23.74\pm 0.63$ & $40.36\pm 1.04$ \\
\rowcolor{tabSea}\svlabel{tabGreen}{Staged / Key} & \cellcolor{svsea}$44.04\pm 0.18$ & $44.18\pm 0.55$ & $2.46\pm 0.44$ & $26.42\pm 0.95$ & $44.83\pm 0.96$ \\
\rowcolor{tabPeach}\svlabel{tabOchre}{Joint / Inventory} & \cellcolor{svbrightPeach}$42.35\pm 0.37$ & $43.12\pm 0.46$ & $2.38\pm 0.24$ & $26.18\pm 0.49$ & $45.27\pm 0.71$ \\
\rowcolor{tabSea}\svlabel{tabGreen}{Staged / Inventory} & \cellcolor{svsea}$\underline{47.58}\pm 0.28$ & $45.37\pm 0.47$ & $2.86\pm 0.30$ & $\underline{29.83}\pm 0.96$ & $\underline{48.16}\pm 0.24$ \\
\rowcolor{tabPeach}\svlabel{tabOchre}{Joint / Full} & \cellcolor{svbrightPeach}$44.48\pm 0.43$ & $\underline{47.26}\pm 0.75$ & $\underline{6.78}\pm 0.24$ & $28.74\pm 0.36$ & $47.61\pm 1.24$ \\
\rowcolor{tabSea}\svlabel{tabGreen}{Staged / Full} & \cellcolor{svsea}$\mathbf{50.28}\pm 0.35$ & $\mathbf{49.82}\pm 0.16$ & $\mathbf{9.74}\pm 0.40$ & $\mathbf{32.61}\pm 0.50$ & $\mathbf{51.84}\pm 1.72$ \\
\arrayrulecolor{svink}\hline\end{tabular}}\end{adjustbox}\end{table}

Under the staged schedule, switching from Inventory to Full raises STT from 2.86 to 9.74. The separate three-adapter model with 64 tokens scores 47.60 on V-score and 2.50 on STT.
\subsection{Schedule and Reward Differences by Seed}\label{app:capairs}
\begin{table}[H]\centering\small\caption{Matched differences. Top three rows: staged minus joint at fixed reward. Remaining rows: Full minus Inventory at fixed schedule.}\setlength{\tabcolsep}{4pt}\begin{adjustbox}{max width=\linewidth}{\svtable\begin{tabular}{lrrrrr}\hline
\rowcolor{svstripe}\svheader{Contrast} & \svheader{Metric} & \svheader{Seed 17} & \svheader{Seed 42} & \svheader{Seed 103} & \svtotal{Mean $\pm$ SD} \\
\arrayrulecolor{svrule}\hline
\rowcolor{white}\svlabel{svink}{Key} & V-score & +4.18 & +4.15 & +4.70 & \cellcolor{svsoftblue}$4.34\pm 0.31$ \\
\rowcolor{tabGray}\svlabel{svink}{Inventory} & V-score & +4.49 & +5.61 & +5.60 & \cellcolor{svstripe}$5.23\pm 0.64$ \\
\rowcolor{white}\svlabel{svink}{Full} & V-score & +5.30 & +6.16 & +5.94 & \cellcolor{svsoftblue}$5.80\pm 0.45$ \\
\rowcolor{tabGray}\svlabel{svink}{Staged} & V-score & +2.75 & +2.36 & +2.99 & \cellcolor{svstripe}$2.70\pm 0.32$ \\
\rowcolor{white}\svlabel{svink}{Staged} & STT & +6.50 & +6.53 & +7.61 & \cellcolor{svsoftblue}$6.88\pm 0.63$ \\
\rowcolor{tabGray}\svlabel{svink}{Joint} & V-score & +1.93 & +1.80 & +2.65 & \cellcolor{svstripe}$2.13\pm 0.46$ \\
\rowcolor{white}\svlabel{svink}{Joint} & STT & +4.67 & +4.00 & +4.53 & \cellcolor{svsoftblue}$4.40\pm 0.35$ \\
\arrayrulecolor{svink}\hline\end{tabular}}\end{adjustbox}\end{table}

With Full feedback, the mean schedule difference is 5.80 V-score points. This changes both task order and SFT/RL placement. Holding the staged schedule fixed gives a mean STT difference of 6.88 points for Full versus Inventory.
\subsection{Adapted Memory Baselines}\label{app:camemory}
\begin{table}[H]\centering\small\caption{Adapted memory methods under the sequential schedule and Full reward (mean $\pm$ sample SD).}\setlength{\tabcolsep}{4pt}\begin{adjustbox}{max width=\linewidth}{\svtable\begin{tabular}{lrrrrr}\hline
\rowcolor{svstripe}\svheader{Configuration} & \svtotal{V-score} & \svheader{TL} & \svheader{STT} & \svheader{CSR+} & \svheader{CSR-} \\
\arrayrulecolor{svrule}\hline
\rowcolor{white}\svlabel{svink}{MA-LMM-adapted / Full} & \cellcolor{svsoftblue}$44.28\pm 0.45$ & $46.18\pm 1.62$ & $6.12\pm 0.40$ & $28.16\pm 0.38$ & $46.39\pm 1.85$ \\
\rowcolor{tabGray}\svlabel{svink}{MemoryExplorer-adapted / Full} & \cellcolor{svstripe}$\underline{46.35}\pm 0.39$ & $\underline{48.37}\pm 0.91$ & $\underline{7.93}\pm 0.44$ & $\underline{30.42}\pm 0.46$ & $\underline{49.16}\pm 0.88$ \\
\rowcolor{svmint}\svlabel{tabGreen}{STaR-VL-CA / Full} & \cellcolor{svsea}$\mathbf{50.28}\pm 0.35$ & $\mathbf{49.82}\pm 0.16$ & $\mathbf{9.74}\pm 0.40$ & $\mathbf{32.61}\pm 0.50$ & $\mathbf{51.84}\pm 1.72$ \\
\arrayrulecolor{svink}\hline\end{tabular}}\end{adjustbox}\end{table}
\begin{table}[H]\centering\small\caption{STaR-VL-CA minus each baseline. Mean and sample SD use the three displayed paired differences.}\setlength{\tabcolsep}{4pt}\begin{adjustbox}{max width=\linewidth}{\svtable\begin{tabular}{lrrrrr}\hline
\rowcolor{svstripe}\svheader{Contrast} & \svheader{Metric} & \svheader{Seed 17} & \svheader{Seed 42} & \svheader{Seed 103} & \svtotal{Mean $\pm$ SD} \\
\arrayrulecolor{svrule}\hline
\rowcolor{white}\svlabel{svink}{MA-LMM-adapted} & V-score & +5.73 & +6.32 & +5.95 & \cellcolor{svsoftblue}$6.00\pm 0.30$ \\
\rowcolor{tabGray}\svlabel{svink}{MemoryExplorer-adapted} & V-score & +3.53 & +3.48 & +4.76 & \cellcolor{svstripe}$3.92\pm 0.73$ \\
\arrayrulecolor{svink}\hline\end{tabular}}\end{adjustbox}\end{table}

The mean paired V-score gain is 6.00 over MA-LMM and 3.92 over MemoryExplorer (3.93 from the rounded model means). Both baselines score higher on visual grounding (VGL-M): 2.43 for MA-LMM and 2.86 for MemoryExplorer, versus 1.97 for STaR-VL-CA. Both also score higher on STT than the 64-token checkpoint evaluated separately.

\end{document}